\documentclass[10pt,twocolumn,letterpaper]{article}
\usepackage[pagenumbers]{author-kit-CVPR2027-v1-latex/cvpr}

\usepackage{amsmath,amsfonts,bm}

\def\eqref#1{equation~\ref{#1}}

\def\1{\bm{1}}

\DeclareMathAlphabet{\mathsfit}{\encodingdefault}{\sfdefault}{m}{sl}
\SetMathAlphabet{\mathsfit}{bold}{\encodingdefault}{\sfdefault}{bx}{n}

\usepackage{array}
\usepackage{float}
\usepackage{microtype}
\usepackage{multirow}
\usepackage{needspace}
\usepackage{tabularx}
\graphicspath{{../figure/}{figures/}}

\newcommand{\cbramod}{\textsc{CBraMod}}
\newcommand{\reve}{\textsc{REVE}}
\newcommand{\labram}{\textsc{LaBraM}}
\newcommand{\biot}{\textsc{BIOT}}
\makeatletter
\newcommand{\bestcell}[1]{\bestcell@split#1\@nil}
\def\bestcell@split#1\pm#2\@nil{\textbf{#1 \(\pm\) #2}}
\newcommand{\secondcell}[1]{\secondcell@split#1\@nil}
\def\secondcell@split#1\pm#2\@nil{\underline{#1 \(\pm\) #2}}
\makeatother
\newcommand{\tablenote}[1]{%
  \parbox{\linewidth}{\footnotesize\textit{Note.}~#1}}
\newcolumntype{Y}{>{\centering\arraybackslash}X}

\definecolor{cvprblue}{rgb}{0.21,0.49,0.74}
\usepackage[pagebackref,breaklinks,colorlinks,allcolors=cvprblue]{hyperref}

\def\confName{CVPR}
\def\confYear{2027}

\title{Strong EEG Decoding without EEG-Specific Pretraining: A Simple Reversible Interface for Vision Backbones}

\author{%
Zi Liang\textsuperscript{2}, Haibo He\textsuperscript{1}, Peng Hu\textsuperscript{2},
Lian Li\textsuperscript{2}, Yisu Dong\textsuperscript{2}\\
Zebang Cheng\textsuperscript{3}, Qiang Lu\textsuperscript{4},
Biqing Huang\textsuperscript{1}, Nan Lin\textsuperscript{4}\\
\textsuperscript{1}Tsinghua University (tsinghua.edu.cn)\\
\textsuperscript{2}NetEase, Inc. (netease.com)\\
\textsuperscript{3}Shenzhen University (szu.edu.cn)\\
\textsuperscript{4}Peking Union Medical College Hospital (pumch.cn)}
\begin{document}
\maketitle

\begin{abstract}
EEG foundation models have shown strong transfer performance, but the added
value of EEG-specific pretraining relative to readily available cross-modal
pretrained models remains insufficiently characterized. We ask whether a
structured visual expression of EEG can enable strong decoding without
EEG-specific pretraining. We introduce exactly invertible
phase-interleaved temporal folding, a parameter-free interface that rearranges a
channel--time EEG segment into a two-dimensional tensor without discarding
samples. Temporal morphology becomes visible as local amplitude contrasts and
repeated bands, with an explicit mapping from visual neighborhoods to temporal
offsets. Across 12 downstream benchmarks, ImageNet- and DINOv3-initialized
EfficientNet-B0, ConvNeXt-Tiny, and ViT-Small models provide a strong
full-fine-tuning baseline without EEG-specific pretraining. The same
ConvNeXt-Tiny architecture, fine-tuned separately for each task, exceeds the
strongest available published EEG foundation-model reference on both primary
metrics for 8 of 12 datasets. Matched
random-initialization and layout controls show that both visual initialization
and sample ordering at fixed input shape contribute to the result. These results establish vision pretraining with a reversible EEG interface as
a strong cross-modal baseline for full-fine-tuning EEG decoding.
\end{abstract}

\section{Introduction}

Electroencephalography (EEG) datasets vary in montage, sampling rate,
recording length, population, and label space.
EEG foundation models address this heterogeneity with large-scale
self-supervised pretraining and specialized tokenization or attention
mechanisms \citep{yang2023biot,jiang2024labram,wang2025cbramod,elouahidi2025reve}, often borrowing
masked-reconstruction and contrastive objectives from vision. Their success
has made ``more EEG pretraining'' a natural explanation for improved transfer,
yet the downstream architecture and the input geometry are usually changed at
the same time, making it hard to separate domain pretraining from a better
representation interface.

Can EEG temporal structure be expressed in a visual form that enables transfer
from pretrained vision backbones? We study this question by reusing public
visual weights without an EEG self-supervised stage and fine-tuning the
resulting models on each downstream task.

We compare EEG-pretrained foundation models with vision-pretrained CNNs and
Transformers. A raw EEG segment is naturally a matrix with
electrodes as rows and time samples as columns. Passing it directly to a 2D
CNN is unattractive: the input is extremely wide and only 6--64 rows high;
repeated spatial downsampling can collapse the electrode dimension.
Resizing would change values, and a
spectrogram magnitude would discard phase and introduce analysis choices. Sparse
montages with only 4--16 channels are especially vulnerable to channel-dimension
collapse under repeated spatial downsampling. Temporal folding increases the
effective height of these inputs and exposes structured temporal neighborhoods
to local 2D operators, whereas sufficiently dense montages may already provide
enough height to use the unfolded layout.

Our alternative is an exactly invertible index transformation.  For fold factor $P$, we
reshape each channel into groups of $P$ consecutive samples and transpose the
within-group phase into the row axis, mapping $C\times T$ to
$(CP)\times(T/P)$.  We call this operation \emph{temporal folding}.  It has no
learned parameters and is exactly invertible.  However, it changes what a
local convolution means: a vertical step within an electrode advances by one
sample, whereas a horizontal step advances by $P$ samples.  A small 2D kernel
therefore combines fine temporal differences with $P$-spaced context, while
the taller representation carries more nonzero rows through the height
hierarchy. The phase index denotes sampling position within a group, not the
physiological phase of a brain oscillation.

Appendix Fig.~\ref{fig:folding-examples} makes this visual expression tangible:
transients form local contrasts, rhythms form repeated bands, and envelopes
change their contrast. Paired simulations and real EEG show the same values
under new coordinates. EEG need not share natural-image semantics; matched
initialization and fixed-shape layout controls test this interface's value.

We evaluate this interface across heterogeneous EEG tasks and analyze when it
helps or fails, using EfficientNet-B0, ConvNeXt-Tiny, and ViT-Small
across 12 downstream benchmarks, keeping conventional supervised models and
the BIOT, LaBraM, CBraMod, and REVE foundation models as contextual baselines.
A single ConvNeXt-Tiny backbone, fine-tuned independently for each task,
exceeds the strongest available published EEG foundation-model reference on
both primary metrics for 8 of 12 datasets.

Our contributions are:

\begin{itemize}
    \item \textbf{A strong visual-to-EEG baseline.} We show that off-the-shelf
    vision-pretrained backbones provide competitive EEG decoding performance
    across 12 heterogeneous benchmarks without EEG-specific pretraining.
    \item \textbf{A lossless EEG--vision interface.} Temporal folding is a
    parameter-free, bijective channel--time reindexing that preserves every
    sample and exposes interpretable local temporal offsets.
    \item \textbf{Controlled analysis of transfer gains.} Matched-initialization
    and layout controls examine the contributions of visual pretraining and
    sample ordering, while adapted-front-end, frozen-transfer, and fold-factor
    studies characterize the scope and limitations of the transfer.
\end{itemize}

Overall, our results suggest that vision-pretrained models remain an
underexplored source of transfer for EEG decoding. They also highlight the
importance of including strong cross-modal pretrained baselines when evaluating
the incremental value of EEG-specific pretraining.

\section{Related work}

\subsection{Task-specific decoders and EEG foundation models}

Early EEG decoders established convolution as an effective inductive bias for
task-specific analysis. EEGNet combines compact temporal filtering with
depthwise spatial convolution \citep{lawhern2018eegnet}, while DeepConvNet and
ShallowConvNet use stacked temporal and spatial filters with pooling
\citep{schirrmeister2017deep}. However, these models are typically trained from
scratch on task-specific datasets, which can limit their performance in
data-scarce settings.

EEG foundation models have evolved from contrastive representation learning
toward increasingly large-scale masked, generative, and autoregressive
pretraining. BENDR demonstrated transformer-based representation learning from
raw EEG with a contrastive self-supervised objective
\citep{kostas2021bendr}. BIOT extended large-scale pretraining to heterogeneous
biosignals through frequency-domain tokens \citep{yang2023biot}, while LaBraM
applied masked EEG modeling at scale \citep{jiang2024labram}. Recent
generative and autoregressive efforts, including BrainGPT and Neuro-GPT,
further broadened the design space of EEG foundation models
\citep{yue2025braingpt,cui2024neurogpt}. CBraMod combines time-domain patches,
Fourier magnitude, and criss--cross attention in a compact encoder
\citep{wang2025cbramod}, whereas REVE incorporates physical electrode
coordinates to support large-scale pretraining and unseen montages
\citep{elouahidi2025reve}.

However, EEG foundation models typically require large pretraining corpora and
substantial computational resources. Their architectures and self-supervised
objectives are also often inspired by successful approaches in vision, while
the pretraining data, backbone, tokenization, and input geometry change
simultaneously. This makes it difficult to determine how much of the
downstream gain comes from EEG-specific pretraining itself. Recent work raises
a related concern by showing that carefully tuned conventional decoders remain
competitive across diverse BCI tasks \citep{yang2026are}. We take a
complementary perspective: instead of introducing another large EEG
pretraining pipeline, we retain a pretrained visual backbone, provide EEG with a
lossless geometry adapter, and test whether visual representations learned
without EEG data can transfer to downstream EEG tasks.

\subsection{Vision transfer and lossless rearrangement}

ImageNet pretraining provides transferable low- and mid-level filters
\citep{deng2009imagenet}. EfficientNet jointly scales width, depth, and
resolution \citep{tan2019efficientnet}, and vision transformers offer a
patch-token alternative \citep{dosovitskiy2021vit}. Prior work already
transfers visual priors to EEG. ViT2EEG uses a hybrid EEGViT with a two-step
temporal--spatial convolutional tokenizer and an ImageNet-pretrained ViT
encoder for gaze regression; its results demonstrate that visual
initialization remains beneficial with this learned frontend
\citep{yang2023vit2eeg}. EEGiT groups electrodes into anatomical regions,
applies spatial interpolation and temporal resampling, and fine-tunes a
pretrained ViT for EEG-to-image retrieval and visual classification
\citep{zhou2026eegit}.

These approaches demonstrate that visual representations can transfer to EEG,
but they modify the input interface through learned tokenization,
interpolation, or resampling. We instead introduce a parameter-free,
invertible rearrangement that preserves every input sample before the visual
backbone. We evaluate this interface across CNN and Transformer backbones and
12 EEG tasks, and compare it with adapted alternatives within a shared
ViT-Small pipeline (Section~\ref{sec:interface-controls}).

Pixel shuffle and space-to-depth operations show that a tensor reindexing can
substantially alter the computation of a fixed convolutional architecture
\citep{shi2016realtime}. Temporal folding is related in spirit but asymmetric:
it trades temporal width for a joint electrode--phase height, with each folded
column holding $P$ consecutive samples and each row following one phase at
stride $P$. This explicit signal meaning lets us analyze the original temporal
offsets seen by local 2D neighbors.

\section{Method}
\label{sec:method}

\subsection{Overview and problem setting}

An EEG segment is naturally represented as a channel--time tensor
$\mathbf{X}\in\mathbb{R}^{B\times C\times T}$, where $B$ is the batch size,
$C$ is the number of channels, and $T$ is the number of time samples. Our goal
is to reuse an off-the-shelf vision encoder without converting the waveform to
a spectrogram or interpolating it into a conventional image. We therefore
introduce a parameter-free folding operator $F_P$ between the EEG input and
the visual backbone:

\begin{center}
\fbox{%
\begin{minipage}{0.91\linewidth}
\centering
\[
\begin{gathered}[c]
[B,C,T]
\xrightarrow{\;F_P\;}
[B,1,CP,T/P]\\
\xrightarrow{\;\text{zero padding}\;}
\text{vision backbone}\\
\xrightarrow{\;\text{task head}\;}
\text{logits}.
\end{gathered}
\]
\end{minipage}}
\end{center}

Temporal folding is the only method-specific component in this pipeline. It
changes the two-dimensional layout presented to the visual encoder while
preserving every preprocessed EEG sample exactly. Here, \emph{lossless} refers
to the folding of the supplied preprocessed tensor: every input value is
preserved and only its index changes. After folding, zero padding is applied
only as needed to satisfy the spatial stride requirements of the vision
backbone.

\subsection{Lossless phase-interleaved temporal folding}

Choose an integer fold factor $P$ such that $P\mid T$ and define
$W=T/P$.  The folding operator $F_P$ maps the waveform to a single-channel
image $\mathbf{I}\in\mathbb{R}^{1\times(CP)\times W}$:

\begin{equation}
\label{eq:fold}
\begin{gathered}
  \mathbf{I}_{1,cP+p,w} = \mathbf{X}_{c,wP+p},\\
  0\leq c<C,\ 0\leq p<P,\ 0\leq w<W.
\end{gathered}
\end{equation}

Rows are ordered by electrode and then by within-group temporal phase.  Thus
all $P$ phase rows from the same electrode remain adjacent.  For example, one
channel with $T=16$ and $P=4$ becomes (phase denotes the sample index modulo $P$)

\begin{center}
\small
$\begin{bmatrix}
x_0&x_4&x_8&x_{12}\\
x_1&x_5&x_9&x_{13}\\
x_2&x_6&x_{10}&x_{14}\\
x_3&x_7&x_{11}&x_{15}
\end{bmatrix}$.
\end{center}

The inverse map is
$\mathbf{X}_{c,wP+p}=\mathbf{I}_{1,cP+p,w}$, establishing that $F_P$ is a
bijective reindexing that preserves every input sample. It differs from a
contiguous-chunk reshape, which produces the same output shape but assigns
consecutive blocks of the waveform to rows. Figure~\ref{fig:folding-overview} illustrates the proposed
reindexing on a real 16-channel TUEV segment; additional visualizations are
provided in Appendix Fig.~\ref{fig:folding-examples}.
These paired examples illustrate how temporal morphology appears as local
contrasts and repeated structures in the amplitude grid.

\subsection{Geometry and induced locality}

Folding changes the computation of a local 2D operator even though it preserves
the input values. It increases the signal-bearing height from $C$ to $CP$ and
reduces the width from $T$ to $T/P$. This is useful for sparse EEG montages,
whose channel dimension can otherwise collapse early in a hierarchical vision
backbone with repeated spatial downsampling.

\begin{figure*}[t]
\centering
\includegraphics[width=\textwidth]{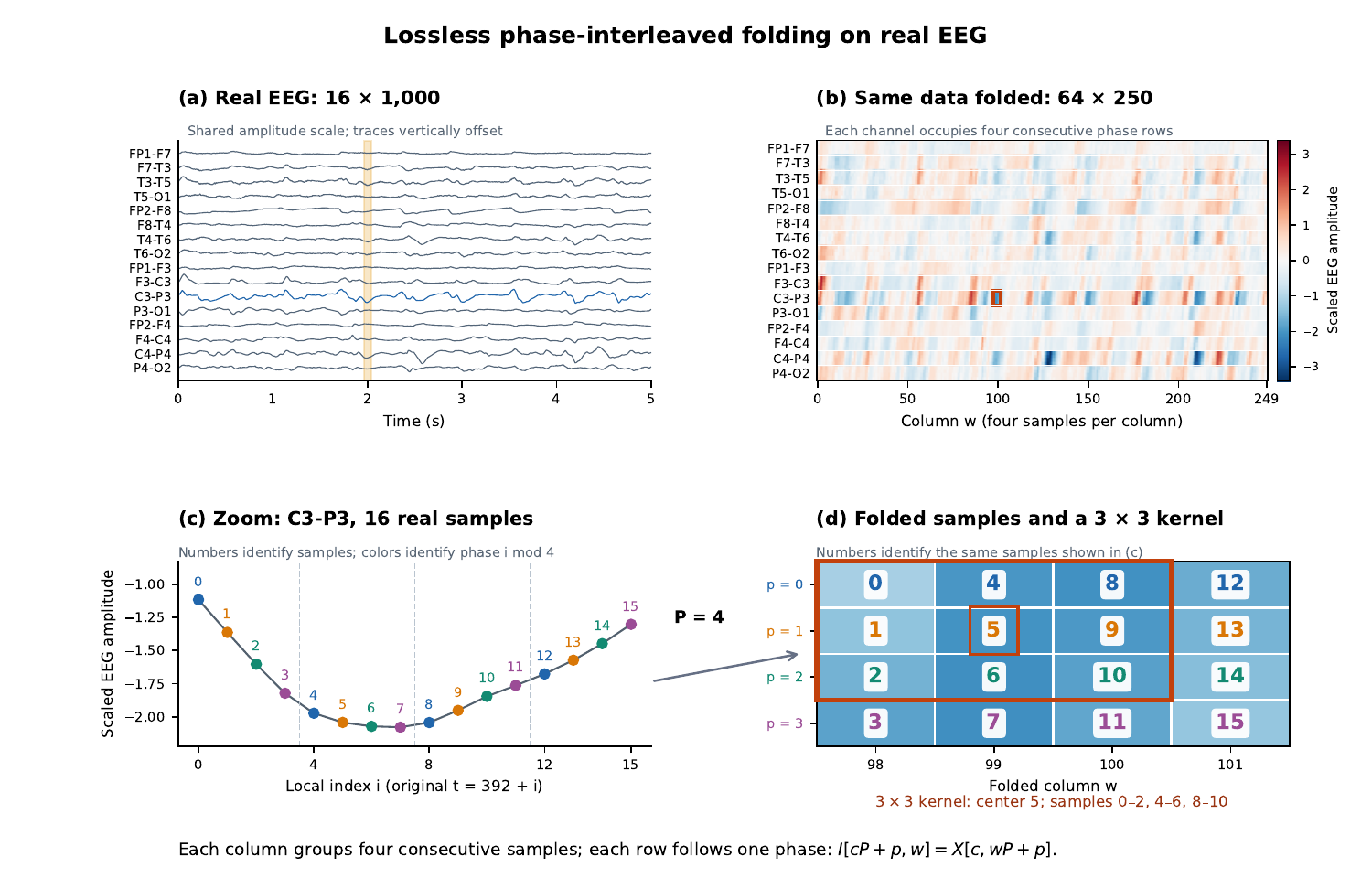}
\caption{Lossless folding of a real TUEV segment ($P=4$). (a) Sixteen
channels before folding, sharing an amplitude scale and vertically offset;
the highlighted channel and window are zoomed below. (b) The same samples
rearranged from $16\times1000$ to $64\times250$; white separators delimit
four phase rows per channel. (c) Sixteen consecutive C3--P3 samples,
numbered 0--15 and colored by phase. (d) The same samples in four phase
rows, retaining those indices; the outline marks a $3\times3$ kernel
centered on sample 5 (samples 0--2, 4--6, 8--10). Heatmaps share a color
scale; the encoder receives numeric amplitudes, not the color rendering.}
\label{fig:folding-overview}
\end{figure*}

For two folded samples from the same electrode, we compare their Manhattan
distance in the folded grid with their separation along the original time axis:
\begin{equation}
\begin{aligned}
d_{\mathrm{img}} &= |p-p'|+|w-w'|,\\
d_{\mathrm{time}} &= \left|(w-w')P+(p-p')\right|.
\end{aligned}
\label{eq:distance}
\end{equation}
Here, $d_{\mathrm{img}}$ is measured in folded-grid steps, whereas
$d_{\mathrm{time}}$ is measured in original sampling steps.
Within an electrode block, a vertical step connects consecutive samples, whereas a horizontal step connects
samples $P$ time points apart. Therefore, a local $k\times k$ convolution
captures temporal offsets of the form $\Delta t=P\Delta w+\Delta p$; for
$P=4$, a $3\times3$ kernel combines the offsets
$\{-5,-4,-3,-1,0,1,3,4,5\}$ around its center. Figure~\ref{fig:folding-overview}
visualizes how this kernel captures both adjacent-sample structure and
$P$-spaced temporal context after folding. Folding therefore combines two
effects: it preserves more signal-bearing height through the backbone and
exposes short- and medium-range temporal relations to local 2D operators.

The induced neighborhood is not universally favorable. Consecutive samples across a phase wrap
are separated across folded columns, and transitions between electrode blocks
depend on channel order rather than physical proximity; Appendix~\ref{app:convolution}
analyzes what a local window reads inside one electrode block and across such
a boundary, where the vertical neighbor is a different electrode rather than an
adjacent sample. Larger $P$ increases
height and temporal-offset diversity but can make these boundaries less local.

\subsection{Geometry-guided default fold factor}
\label{sec:p-selection}

The fold factor controls this trade-off. For the evaluated sequence lengths, we define a reproducible default from
the input shape and the stride of a standard hierarchical vision backbone:

\begin{equation}
\label{eq:p-geometry-rule}
 P_{\mathrm{geo}}=
 \begin{cases}
  1, & C\geq62,\\
  \min\{P\in\mathbb{N}: P\mid T,\ CP\geq64\}, & C<62.
 \end{cases}
\end{equation}

The target of 64 folded rows retains at least two signal-bearing cells after a
total spatial stride of 32. The 62-row threshold affects only SEED-V, which
stays unfolded (a strict 64-row target would give $P=2$, tested in the appendix sweep). The
rule uses only $(C,T)$, and the smallest valid factor preserves horizontal
resolution. ViT-Small has no hierarchical stride, but shares the same $P$ so
that all backbones receive one input tensor.

Equation~\ref{eq:p-geometry-rule} is a reproducible geometric prior rather
than a claim that 64 rows or the selected $P$ is universally optimal. The
preferred temporal scale may depend on the task and backbone; we evaluate this
sensitivity with validation-controlled fold-factor sweeps in
Appendix~\ref{app:p-ablation}.

\section{Experimental setup}
\label{sec:experiments}

\subsection{Datasets and splits}

We evaluate on 12 public datasets spanning clinical detection, sleep staging,
affective computing, motor imagery, imagined speech, depression detection,
and mental workload. The suite comprises CHB-MIT, TUAB, and TUEV
\citep{shoeb2009application,obeid2016temple}; ISRUC-Sleep and HMC
\citep{khalighi2016isruc,alvarez2022hmc}; FACED and SEED-V
\citep{chen2023large,liu2022comparing}; PhysioNet-MI, SHU-MI, and
BCIC2020-3 \citep{schalk2004bci2000,ma2022large,jeong20222020}; and
Mumtaz2016 and MentalArithmetic \citep{mumtaz2016mdd,zyma2019mental}.
Table~\ref{tab:datasets} summarizes their task families, input shapes, and
numbers of classes. All inputs are resampled to 200\,Hz before model processing, and the model
processes epochs as $[B,C,T]$.

\begin{table*}[t]
\centering
\caption{Evaluation datasets and input shapes.}
\label{tab:datasets}
\footnotesize
\setlength{\tabcolsep}{3pt}
\begin{tabular*}{\textwidth}{@{\extracolsep{\fill}}llcc@{}}
\toprule
Dataset & Task family & Input shape & Classes \\
\midrule
CHB-MIT & Clinical detection & $16\times2000$ & 2 \\
TUAB & Clinical detection & $16\times2000$ & 2 \\
TUEV & Clinical detection & $16\times1000$ & 6 \\
ISRUC & Sleep staging & $6\times6000$ & 5 \\
HMC & Sleep staging & $4\times6000$ & 5 \\
FACED & Affective computing & $32\times2000$ & 9 \\
SEED-V & Affective computing & $62\times200$ & 5 \\
PhysioNet-MI & BCI & $64\times800$ & 4 \\
SHU-MI & BCI & $32\times800$ & 2 \\
BCIC2020-3 & BCI & $64\times600$ & 5 \\
Mumtaz2016 & Clinical/cognitive & $19\times1000$ & 2 \\
MentalArithmetic & Clinical/cognitive & $20\times1000$ & 2 \\
\bottomrule
\end{tabular*}
\end{table*}

For all datasets, we inherit the record construction, preprocessing order, and
public train/validation/test partitions used by the CBraMod and REVE benchmarks
\citep{wang2025cbramod,elouahidi2025reve}. For TUEV, we use version v2.0.1.
Its held-out test partition is the same 29,421-segment evaluation set as in
v2.0.0; only the training and validation partitions differ. Exact split counts
and partition rules for all 12 datasets are reported in
Table~\ref{tab:splits} (Appendix~\ref{app:detailed-results}).

\subsection{Metrics and model selection}

Binary tasks report balanced accuracy (BA), PR-AUC, and ROC-AUC; multiclass
tasks report BA, Cohen's kappa ($\kappa$), and weighted F1. Validation PR-AUC (binary)
or validation $\kappa$ (multiclass) selects the checkpoint and is called the
\emph{selection metric}; with ROC-AUC or weighted F1 (the \emph{secondary
metric}) it forms the two \emph{primary metrics}. BA is
additionally reported as a common metric in the ablations, and
Appendix~\ref{app:detailed-results} reports all three metrics per dataset. All
datasets use seeds 42--46; the main MentalArithmetic benchmark uses ten seeds
(42--51) because of its smaller sample size and higher seed variance. For each
seed, we select one checkpoint on validation and evaluate it once on test,
reporting the mean and population standard deviation.

We compare against published task-specific models and EEG foundation models
under the inherited benchmark partitions. For CBraMod on TUAB and TUEV, we
use variants whose pretraining excludes the target corpus. The main-text
comparison uses these published reference values. As a robustness check, we
report two additional protocols in the appendix. Table~\ref{tab:foundation-reruns}
contains our own reruns of the foundation models under the shared matched
pipeline on all twelve datasets. Table~\ref{tab:official-reproductions} contains
our reproductions using the models' released code and corresponding published
protocols, for the runs that were available.
REVE covers seven datasets; CBraMod covers eleven, adding CHB-MIT, TUAB, TUEV,
SEED-V, and SHU-MI, while HMC appears only for REVE. The matched-pipeline
and released-code tables serve as robustness and fidelity checks, respectively
(Appendix~\ref{app:foundation-rerun}).

\subsection{Models and training}

We use ImageNet-pretrained EfficientNet-B0~\citep{tan2019efficientnet} and DINOv3-pretrained
ConvNeXt-Tiny and ViT-Small~\citep{simeoni2025dinov3} with one-channel inputs. Their standard
architectures and pretrained-weight loading are provided through the
PyTorch Image Models library (timm)~\citep{rw2019timm}. The original
classification layers are replaced by task-specific prediction heads, and the
encoder and head are fine-tuned jointly. Frozen-transfer experiments keep the
encoder fixed and train only the prediction head. Backbone-specific feature aggregation and head definitions follow the
input-compatible design choices used by the CBraMod and REVE reference
protocols; some folded geometries require flattening followed by a
fully connected head rather than GAP or a CLS token for stable convergence.
The complete assignments are reported in Appendix~\ref{app:recipes};
encoder size and forward compute are compared with the EEG foundation encoders
in Appendix~\ref{app:model-families}. EfficientNet-B0 uses 4.01M parameters
and 0.247 GFLOPs, compared with 4.92M and 0.79 GFLOPs for \cbramod{} and
69.19M and 11.07 GFLOPs for \reve{}-Base, while ConvNeXt-Tiny and ViT-Small
require 2.903 and 3.000 GFLOPs.

All models use AdamW \citep{loshchilov2019decoupled} with cosine decay and
cross-entropy with label smoothing $0.1$,
bfloat16 mixed precision, and dropout 0.1. Signals are clipped and scaled
before folding, and the fold factor is fixed using
Eq.~\ref{eq:p-geometry-rule}. Dataset-specific optimization settings and
preprocessing details are provided in Appendix~\ref{app:recipes}.

\subsection{Ablation and control design}

Our controls characterize how the interface behaves across backbones,
initializations, and input layouts. \textbf{Cross-backbone evaluation} tests
transfer across convolutional and Transformer encoders.
\textbf{Matched-initialization controls} compare pretrained and randomly
initialized versions of the same model under an otherwise identical recipe,
while \textbf{frozen linear probing} measures transfer without updating the
encoder. \textbf{Input-interface controls} compare temporal folding with a
contiguous reshape at fixed output geometry, and compare the same ViT-Small
backbone with EEGiT-style interpolation and EEGViT-style tokenization under
shared recipes. Finally, \textbf{fold-factor sweeps} over
$P\in\{1,2,4,8\}$ measure sensitivity to the induced geometry.
Complete settings and results are reported in Section~\ref{sec:results} and
Appendix~\ref{app:ablations}.

\section{Results}
\label{sec:results}

\subsection{Unified benchmark and cross-backbone comparison}

\begin{table*}[!t]
\centering
\caption{Benchmark comparison across 12 datasets (PR-AUC / ROC-AUC or $\kappa$ / weighted F1).}
\label{tab:unified-results}
\small
\begin{tabularx}{\textwidth}{@{}p{1.98cm}*{7}{Y}@{}}
\toprule
Dataset & \multicolumn{4}{c}{\textit{EEG foundation models}} & \multicolumn{3}{c}{\textit{Vision models}} \\
\cmidrule(lr){2-5}\cmidrule(l){6-8}
 & BIOT & LaBraM & \cbramod{} & \reve{} & EffNet-B0 & ConvNeXt-T & ViT-S \\
\midrule
\mbox{CHB-MIT$^*$} & .3277/.8761 & .3287/.8679 & .3689/.8892 & -- & .4297/.8860 & \underline{.4940}/\textbf{.9189} & \textbf{.4987}/\underline{.9161} \\
\mbox{TUAB} & .8792/.8815 & .8965/.9022 & \underline{.9221}/\underline{.9156} & \textbf{.9281}/\textbf{.9245} & .9053/.8991 & .9043/.8973 & .9051/.8962 \\
\mbox{TUEV$^*$} & .5273/.7492 & .6637/.8312 & .6744/.8331 & .6783/.8451 & .7307/.8536 & \textbf{.7665}/\textbf{.8755} & \underline{.7552}/\underline{.8710} \\
\mbox{ISRUC$^*$} & .7192/.7790 & .7231/.7810 & .7442/.8011 & .7500/.8005 & .7699/.8187 & \underline{.7853}/\underline{.8323} & \textbf{.7866}/\textbf{.8347} \\
\mbox{HMC$^*$} & .6295/.7091 & .6812/.7554 & -- & .6982/.7638 & \underline{.7009}/\underline{.7651} & \textbf{.7055}/\textbf{.7691} & .6982/.7631 \\
\mbox{FACED$^*$} & .4476/.5136 & .4698/.5288 & .5041/.5618 & \underline{.5080}/\underline{.5659} & .4941/.5573 & \textbf{.6038}/\textbf{.6504} & .4878/.5458 \\
\mbox{SEED-V} & .2261/.3856 & .2386/.3974 & \textbf{.2569}/\textbf{.4101} & -- & .2258/.3825 & .2304/.3901 & \underline{.2424}/\underline{.3999} \\
\mbox{PhysioNet-MI$^*$} & .4875/.6158 & .4912/.6177 & .5222/.6427 & .5306/.6484 & \underline{.5370}/\underline{.6518} & \textbf{.5393}/\textbf{.6551} & .5143/.6369 \\
\mbox{SHU-MI} & .6770/.6609 & .6761/.6604 & \textbf{.7139}/\underline{.6988} & -- & .6898/.6880 & .6886/.6976 & \underline{.7078}/\textbf{.7016} \\
\mbox{BCIC2020-3$^*$} & .3650/.4917 & .3800/.5054 & .4216/.5383 & .4543/.5633 & \textbf{.5740}/\textbf{.6594} & .5273/.6221 & \underline{.5677}/\underline{.6541} \\
\mbox{Mumtaz2016} & .9736/.9758 & .9798/.9782 & \underline{.9923}/\underline{.9921} & \textbf{.9961}/\textbf{.9957} & .9807/.9768 & .9874/.9841 & .9871/.9855 \\
\mbox{Mental-Arith.$^*$} & .6004/.7536 & .5999/.7721 & .6267/.7905 & .7470/.8450 & \textbf{.7878}/\textbf{.8683} & \underline{.7480}/\underline{.8668} & .7476/.8577 \\
\bottomrule
\end{tabularx}
\tablenote{Bold and underlined values indicate the best and second-best results, respectively; missing entries are excluded from ranking. A superscript $^*$ marks datasets where at least one visual backbone exceeds all available EEG foundation-model references on both primary metrics. Published baselines are transcribed from \cbramod{} and \reve{} under the shared benchmark splits.}
\end{table*}

Table~\ref{tab:unified-results} gives a unified
comparison between the three visual backbones and the available EEG
foundation-model references (BIOT, LaBraM-Base, CBraMod, and REVE) on each
task's two primary metrics. Appendix~\ref{app:detailed-results} provides
per-dataset results for all three metrics and compares the proposed models
with supervised EEG baselines, including EEGNet, EEGConformer, SPaRCNet,
ContraWR, CNN-Transformer, FFCL, and ST-Transformer where available.

The unified table shows a heterogeneous but systematic pattern. Under the reported full-fine-tuning comparisons, ConvNeXt-Tiny exceeds the strongest available published EEG foundation-model reference on both reported primary metrics—PR-AUC and ROC-AUC for binary tasks, or $\kappa$ and weighted F1 for multiclass tasks—on 8 of 12 datasets.
The 8/12 count aggregates five clear wins (CHB-MIT, TUEV, ISRUC, FACED,
BCIC2020-3) and three narrow wins (HMC, PhysioNet-MI, MentalArithmetic); on the
remaining four datasets, the strongest published foundation reference remains
ahead on at least one primary metric.
The strongest visual backbone depends on the dataset and metric:
ViT-Small achieves the highest PR-AUC on CHB-MIT and leads both primary
metrics on ISRUC; ConvNeXt-Tiny leads on TUEV, HMC, FACED, and
PhysioNet-MI; and EfficientNet-B0 leads on BCIC2020-3 and
MentalArithmetic.
These results show that the interface transfers across both CNN and Transformer
backbones, while backbone choice remains task-dependent.

The comparison also defines clear limits. Among the published references, REVE remains strongest on TUAB and
Mumtaz2016, while CBraMod leads on SEED-V and on the SHU-MI PR-AUC. Visual
transfer is therefore a strong alternative, but not a universal replacement. PhysioNet-MI further
shows that competitive transfer can occur at $P=1$, without folding. As a
robustness check, we report our own matched-pipeline reruns of CBraMod and REVE
on all twelve datasets. Under this matched protocol, ConvNeXt-Tiny matches or
exceeds both foundation-model reruns on balanced accuracy and the selection
metric in nine of the twelve datasets. The three exceptions are SHU-MI,
PhysioNet-MI, and SEED-V, where a foundation-model rerun remains stronger on
at least one metric. Complete matched-pipeline results are reported in
Appendix Table~\ref{tab:foundation-reruns}. Separately, Table~\ref{tab:official-reproductions}
reports reproductions using the models' released code and corresponding
published protocols for the available runs.

\subsection{Matched initialization ablation}
\label{sec:pretraining-ablation}

We compare each pretrained backbone with the same architecture trained from
random initialization, keeping the folding operator, optimization recipe,
checkpoint-selection policy fixed. Table~\ref{tab:vision-pretraining-ablation}
shows representative balanced-accuracy results, while the complete comparison
across 12 datasets and three backbones is reported in Appendix~\ref{app:complete-ablations}.

\begin{table*}[!t]
\centering\small
\setlength{\tabcolsep}{2pt}
\caption{Visual-pretraining ablation (balanced accuracy, mean $\pm$ SD; first/second value in each cell: pretrained/random).}
\label{tab:vision-pretraining-ablation}
\begin{tabular*}{\textwidth}{@{\extracolsep{\fill}}l*{3}{cr}@{}}
\toprule
 & \multicolumn{2}{c}{EffNet-B0} & \multicolumn{2}{c}{ConvNeXt-T} & \multicolumn{2}{c}{ViT-S} \\
\cmidrule(lr){2-3}\cmidrule(lr){4-5}\cmidrule(l){6-7}
Dataset & Pretr. / Random & $\Delta$ (pp) & Pretr. / Random & $\Delta$ (pp) & Pretr. / Random & $\Delta$ (pp) \\
\midrule
TUEV & \shortstack{0.6330 \(\pm\) 0.0158\\0.4909 \(\pm\) 0.0155} & $+14.21$ & \shortstack{0.7279 \(\pm\) 0.0104\\0.4124 \(\pm\) 0.0105} & $+31.56$ & \shortstack{0.7176 \(\pm\) 0.0093\\0.4962 \(\pm\) 0.0220} & $+22.14$ \\
ISRUC & \shortstack{0.8018 \(\pm\) 0.0021\\0.7984 \(\pm\) 0.0023} & $+0.34$ & \shortstack{0.8092 \(\pm\) 0.0021\\0.6746 \(\pm\) 0.0251} & $+13.46$ & \shortstack{0.8140 \(\pm\) 0.0026\\0.7663 \(\pm\) 0.0039} & $+4.77$ \\
PhysioNet-MI & \shortstack{0.6528 \(\pm\) 0.0095\\0.5602 \(\pm\) 0.0296} & $+9.25$ & \shortstack{0.6545 \(\pm\) 0.0025\\0.5330 \(\pm\) 0.0066} & $+12.14$ & \shortstack{0.6357 \(\pm\) 0.0037\\0.5739 \(\pm\) 0.0087} & $+6.19$ \\
SHU-MI & \shortstack{0.6213 \(\pm\) 0.0069\\0.4991 \(\pm\) 0.0018} & $+12.22$ & \shortstack{0.6315 \(\pm\) 0.0069\\0.6185 \(\pm\) 0.0024} & $+1.31$ & \shortstack{0.6261 \(\pm\) 0.0137\\0.5749 \(\pm\) 0.0132} & $+5.12$ \\
\bottomrule
\end{tabular*}

\end{table*}

Visual pretraining improves the selection metric in 33 of the 36
matched backbone--dataset comparisons and improves balanced accuracy in 32.
Averaged equally across the 36 matched backbone--dataset comparisons, the gains are 15.90 percentage points for
the selection metric and 11.38 percentage points for balanced accuracy.
The magnitude varies substantially across tasks and backbones, and a small
number of comparisons are negative. Overall, the matched
controls show that visual pretraining provides a
reusable initialization for EEG fine-tuning after geometry alignment, while
its benefit remains task- and backbone-dependent.

\subsection{Frozen transfer and linear probing}
\label{sec:linear-probe}

\begin{table*}[!t]
\centering\small
\setlength{\tabcolsep}{4pt}
\caption{Frozen linear-probe results (balanced accuracy).}
\label{tab:linear-probe-representative}
\begin{tabular*}{\textwidth}{@{\extracolsep{\fill}}lcccc@{}}\toprule
Dataset & CBraMod$^\dagger$ & REVE-Base$^\dagger$ & ConvNeXt-Tiny & ViT-Small \\ \midrule
TUAB & 0.5000 \(\pm\) 0.0000 & 0.8090 \(\pm\) 0.0040 & 0.7907 \(\pm\) 0.0028 & 0.7727 \(\pm\) 0.0014 \\
ISRUC & 0.4300 \(\pm\) 0.0430 & 0.6620 \(\pm\) 0.0300 & 0.6454 \(\pm\) 0.0009 & 0.6394 \(\pm\) 0.0007 \\
FACED & 0.2610 \(\pm\) 0.0130 & 0.4220 \(\pm\) 0.0280 & 0.2807 \(\pm\) 0.0037 & 0.3478 \(\pm\) 0.0043 \\
SEED-V & -- & -- & 0.2815 \(\pm\) 0.0031 & 0.3017 \(\pm\) 0.0011 \\
BCIC2020-3 & 0.3740 \(\pm\) 0.0070 & 0.3900 \(\pm\) 0.0170 & 0.2325 \(\pm\) 0.0048 & 0.3144 \(\pm\) 0.0109 \\
MentalArithmetic & 0.6050 \(\pm\) 0.0200 & 0.7400 \(\pm\) 0.0730 & 0.7604 \(\pm\) 0.0275 & 0.6132 \(\pm\) 0.0526 \\
\bottomrule\end{tabular*}
\tablenote{$^\dagger$Published non-pooling linear-probe columns from Table 4 of \citet{elouahidi2025reve}, including their CBraMod reproduction. Values are means $\pm$ population standard deviations. Missing entries are unreported.}
\end{table*}

We freeze the DINOv3-initialized ConvNeXt-Tiny and ViT-Small encoders and
train only a dataset-specific linear head. EfficientNet-B0 is excluded because
its BatchNorm running statistics introduce an additional freezing choice.
Table~\ref{tab:linear-probe-representative} shows representative balanced
accuracy results; the complete 12-dataset comparison is reported in
Appendix~\ref{app:linear-probe}.

Frozen transfer is task- and backbone-dependent. ConvNeXt-Tiny exceeds CBraMod
on TUAB, TUEV, ISRUC, HMC, FACED, and MentalArithmetic, and exceeds REVE-Base on
TUEV, HMC, and MentalArithmetic. ViT-Small is stronger on FACED, SEED-V, and BCIC2020-3. Both probes trail
the available published probes on FACED and BCIC2020-3.
These results show that visual features retain
transferable information without encoder updates, while the matched
initialization experiments in Section~\ref{sec:pretraining-ablation} provide
the direct pretrained-versus-random comparison.

\subsection{Input-interface controls}
\label{sec:fold-reshape}
\label{sec:interface-controls}

\paragraph{Fixed-geometry layout control.}
To isolate the effect of sample ordering at fixed input geometry, we compare
temporal folding with a contiguous-chunk reshape. Both retain the same
samples and produce a $CP\times(T/P)$ tensor; only the arrangement of
temporal samples differs. All other experimental settings remain fixed.
The comparison covers the nine datasets with $P>1$, yielding 27
backbone--dataset pairs. Datasets with $P=1$ are excluded because both
controls reduce to the original channel--time ordering and therefore produce
the same input.
Table~\ref{tab:fold-representative} shows representative balanced-accuracy
results for all three backbones, with complete results in
Appendix~\ref{app:fold-reshape}.

Temporal folding improves the selection metric in all 27 dataset--backbone comparisons and balanced accuracy in 24 of the 27 comparisons,
with the largest gains on FACED and MentalArithmetic. The three
balanced-accuracy exceptions are EfficientNet-B0 on CHB-MIT and ConvNeXt-Tiny
and ViT-Small on Mumtaz2016; in each case
folding still has higher PR-AUC and ROC-AUC.
Both layouts preserve sample values, so this control tests ordering rather
than lossless versus lossy processing. These comparisons show that the
phase-interleaved ordering can contribute beyond the shared increase in input
height, with effects that depend on dataset and backbone.

\begin{table*}[!t]
\centering\small
\setlength{\tabcolsep}{2pt}
\caption{Folding-layout ablation (balanced accuracy, mean $\pm$ SD; first/second value: fold/contiguous).}
\label{tab:fold-representative}
\begin{tabular*}{\textwidth}{@{\extracolsep{\fill}}l*{3}{cr}@{}}
\toprule
 & \multicolumn{2}{c}{EffNet-B0} & \multicolumn{2}{c}{ConvNeXt-T} & \multicolumn{2}{c}{ViT-S} \\
\cmidrule(lr){2-3}\cmidrule(lr){4-5}\cmidrule(l){6-7}
Dataset & Fold / Contig. & $\Delta$ (pp) & Fold / Contig. & $\Delta$ (pp) & Fold / Contig. & $\Delta$ (pp) \\
\midrule
HMC & \shortstack{0.7539 \(\pm\) 0.0058\\0.7053 \(\pm\) 0.0036} & $+4.86$ & \shortstack{0.7536 \(\pm\) 0.0022\\0.7220 \(\pm\) 0.0047} & $+3.16$ & \shortstack{0.7452 \(\pm\) 0.0035\\0.6721 \(\pm\) 0.0046} & $+7.31$ \\
FACED & \shortstack{0.5494 \(\pm\) 0.0106\\0.4517 \(\pm\) 0.0218} & $+9.76$ & \shortstack{0.6491 \(\pm\) 0.0179\\0.3138 \(\pm\) 0.1667} & $+33.53$ & \shortstack{0.5474 \(\pm\) 0.0124\\0.4963 \(\pm\) 0.0041} & $+5.11$ \\
SHU-MI & \shortstack{0.6213 \(\pm\) 0.0069\\0.5760 \(\pm\) 0.0464} & $+4.53$ & \shortstack{0.6315 \(\pm\) 0.0069\\0.5804 \(\pm\) 0.0659} & $+5.11$ & \shortstack{0.6261 \(\pm\) 0.0137\\0.5800 \(\pm\) 0.0581} & $+4.61$ \\
MentalArithmetic & \shortstack{0.7507 \(\pm\) 0.0777\\0.6090 \(\pm\) 0.0813} & $+14.17$ & \shortstack{0.7635 \(\pm\) 0.0446\\0.6667 \(\pm\) 0.0346} & $+9.69$ & \shortstack{0.7594 \(\pm\) 0.0402\\0.6920 \(\pm\) 0.0287} & $+6.74$ \\
\bottomrule
\end{tabular*}

\end{table*}

\paragraph{Adapted frontend comparison.}
Under shared ViT-Small recipes, our interface has a higher mean
selection metric than the EEGiT-style adaptation on 11 of 12 datasets and than
the EEGViT-style adaptation on 10 of 12; it exceeds both on 9 of 12.
Table~\ref{tab:frontend-controls-main} shows
representative datasets where the relative ranking varies.
With the ViT-Small backbone, optimization recipe, and seed set held fixed, the
consistent advantage suggests that the proposed layout provides an effective
interface for transferring visual features to EEG.

\begin{table*}[!t]
\centering\small
\setlength{\tabcolsep}{5pt}
\caption{Adapted EEG-to-vision frontends on representative datasets
(selection metric; mean $\pm$ population SD).}
\label{tab:frontend-controls-main}
\begin{tabular*}{\textwidth}{@{\extracolsep{\fill}}lccc@{}}
\toprule
Dataset (selection metric) & Ours (ViT-S) & EEGiT-style & EEGViT-style \\
\midrule
CHB-MIT (PR-AUC) & 0.4987 \(\pm\) 0.0086 & \bestcell{0.5160\pm0.0128} & 0.4406 \(\pm\) 0.0127 \\
TUEV ($\kappa$) & \bestcell{0.7552\pm0.0139} & 0.7239 \(\pm\) 0.0076 & 0.6589 \(\pm\) 0.0154 \\
FACED ($\kappa$) & \bestcell{0.4878\pm0.0141} & 0.4581 \(\pm\) 0.0114 & 0.3779 \(\pm\) 0.0221 \\
ISRUC ($\kappa$) & \bestcell{0.7866\pm0.0029} & 0.6894 \(\pm\) 0.0048 & 0.7771 \(\pm\) 0.0030 \\
SEED-V ($\kappa$) & \bestcell{0.2424\pm0.0041} & 0.2219 \(\pm\) 0.0046 & 0.1287 \(\pm\) 0.0241 \\
HMC ($\kappa$) & 0.6982 \(\pm\) 0.0030 & 0.5587 \(\pm\) 0.0037 & \bestcell{0.7063\pm0.0055} \\
\bottomrule
\end{tabular*}
\end{table*}

Full adapted-frontend results are reported in Appendix~\ref{app:interface-controls}.

\subsection{Fold-factor sensitivity}
\label{sec:fold-factor-sensitivity}

The fold factor is tunable. We sweep $P\in\{1,2,4,8\}$ on CHB-MIT, TUEV,
and MentalArithmetic, plus feasible factors on ISRUC, SEED-V, and
PhysioNet-MI. In the original four-factor sweeps, the rule's $P=4$ is top-two
on the selection metric in six of nine sweeps and on all metrics in 20/27 cells.
Expanded sweeps remain task- and backbone-dependent: tested $P=8$ beats
ISRUC's default $P=12$, SEED-V favors $P=4$ for CNNs but not ViT-Small, and
PhysioNet-MI favors $P=1$. The rule provides a reproducible default, while the
preferred fold factor remains task- and backbone-dependent. This suggests that
validation-based selection of $P$ may further improve performance for individual
tasks. Full sweep results are reported in Appendix~\ref{app:p-ablation}.

\needspace{12\baselineskip}
\section{Discussion and limitations}

The central finding is that a structured expression of temporal morphology
allows vision-pretrained backbones to provide competitive EEG decoding baselines
without an EEG-specific pretraining stage. The folding-layout control shows
that phase-interleaved sample ordering contributes beyond the shared increase
in input height, while matched initialization shows that visual pretraining
contributes under the same downstream training protocol. These effects transfer
across CNN and Transformer backbones, although their magnitude and the
strongest-performing backbone remain task-dependent.

The adapted-frontend controls further show that interpolation and learned EEG
tokenization are not consistently necessary under the shared ViT-Small recipe.
Together with the folding-layout results, this suggests that the proposed
interface benefits from presenting EEG geometry in a form that standard visual
operators can exploit. The fold-factor experiments qualify this interpretation:
the preferred temporal geometry depends on both the dataset and the backbone.
The proposed rule is therefore a reproducible default, while validation-based
selection of $P$ may further improve performance when additional computation is
available.

Performance varies across datasets, and foundation models remain stronger on
several tasks. The results establish visual pretraining with geometry alignment
as a strong and reproducible downstream baseline. They also motivate evaluating
the incremental value of EEG-specific pretraining against strong cross-modal
alternatives. The experiments focus on supervised downstream transfer; frozen
transfer, few-shot learning, and cross-montage generalization remain open
directions.

The adapter preserves the channel order supplied by each dataset, but does not
explicitly encode electrode coordinates or anatomical distances. The induced
cross-channel neighborhoods therefore depend on the dataset-specific ordering
and may capture anatomical structure when that ordering is meaningful. Their
robustness under channel permutations, missing electrodes, montage changes,
and unseen recording setups remains to be evaluated. These limitations define
the scope of the present study and suggest directions for future work.

\section{Conclusion}

Temporal folding expresses EEG morphology in a reversible two-dimensional
amplitude grid. Across 12 benchmarks, vision-pretrained models provide a strong
downstream baseline: the same ConvNeXt-Tiny architecture, fine-tuned
independently for each task, exceeds the strongest available published EEG
foundation-model reference on both primary metrics for 8 of 12 datasets.
Matched controls show
contributions from visual initialization and sample ordering, while fold-factor
results highlight the task dependence of the induced geometry. These findings
position vision-pretrained models as important cross-modal references for
evaluating EEG-specific pretraining and provide a simple direction for
developing stronger and more reproducible EEG decoding systems.

\label{cvpr:main-content-end}
\clearpage
\section*{LLM Usage Statement}
\label{cvpr:excluded-material-start}
OpenAI GPT models and DeepSeek models were used during this work. Their use
included refining research ideas; developing and improving training code;
analyzing and organizing experimental results; preparing figure and
visualization code; and editing the manuscript and LaTeX layout. The tools
were used as assistants rather than as authors, and the authors reviewed all
generated or modified content, verified the reported results and citations,
and remain fully responsible for the scientific claims, analyses, code,
figures, and conclusions.

{\small
\bibliographystyle{author-kit-CVPR2027-v1-latex/ieeenat_fullname}
\bibliography{references}

@misc{simeoni2025dinov3,
      title={DINOv3},
      author={Oriane Siméoni and Huy V. Vo and Maximilian Seitzer and Federico Baldassarre and Maxime Oquab and Cijo Jose and Vasil Khalidov and Marc Szafraniec and Seungeun Yi and Michaël Ramamonjisoa and Francisco Massa and Daniel Haziza and Luca Wehrstedt and Jianyuan Wang and Timothée Darcet and Théo Moutakanni and Leonel Sentana and Claire Roberts and Andrea Vedaldi and Jamie Tolan and John Brandt and Camille Couprie and Julien Mairal and Hervé Jégou and Patrick Labatut and Piotr Bojanowski},
      year={2025},
      eprint={2508.10104},
      archivePrefix={arXiv},
      primaryClass={cs.CV},
      url={https://arxiv.org/abs/2508.10104}
}

@INPROCEEDINGS{deng2009imagenet,
  author={Deng, Jia and Dong, Wei and Socher, Richard and Li, Li-Jia and Kai Li and Li Fei-Fei},
  booktitle={2009 IEEE Conference on Computer Vision and Pattern Recognition}, 
  title={ImageNet: A large-scale hierarchical image database}, 
  year={2009},
  volume={},
  number={},
  pages={248-255},
  doi={10.1109/CVPR.2009.5206848}}

@inproceedings{tan2019efficientnet,
  author       = {Mingxing Tan and
                  Quoc V. Le},
  editor       = {Kamalika Chaudhuri and
                  Ruslan Salakhutdinov},
  title        = {EfficientNet: Rethinking Model Scaling for Convolutional Neural Networks},
  booktitle    = {Proceedings of the 36th International Conference on Machine Learning,
                  {ICML} 2019, 9-15 June 2019, Long Beach, California, {USA}},
  series       = {Proceedings of Machine Learning Research},
  volume       = {97},
  pages        = {6105--6114},
  publisher    = {{PMLR}},
  year         = {2019},
  url          = {http://proceedings.mlr.press/v97/tan19a.html},
  bibsource    = {dblp computer science bibliography, https://dblp.org}
}

@article{dosovitskiy2021vit,
  author       = {Alexey Dosovitskiy and
                  Lucas Beyer and
                  Alexander Kolesnikov and
                  Dirk Weissenborn and
                  Xiaohua Zhai and
                  Thomas Unterthiner and
                  Mostafa Dehghani and
                  Matthias Minderer and
                  Georg Heigold and
                  Sylvain Gelly and
                  Jakob Uszkoreit and
                  Neil Houlsby},
  title        = {An Image is Worth 16x16 Words: Transformers for Image Recognition
                  at Scale},
  journal      = {CoRR},
  volume       = {abs/2010.11929},
  year         = {2020},
  url          = {https://doi.org/10.48550/arXiv.2010.11929},
  doi          = {10.48550/ARXIV.2010.11929},
  eprinttype   = {arXiv},
  eprint       = {2010.11929},
  bibsource    = {dblp computer science bibliography, https://dblp.org}
}

@article{lawhern2018eegnet,
  author       = {Vernon J. Lawhern and
                  Amelia J. Solon and
                  Nicholas R. Waytowich and
                  Stephen M. Gordon and
                  Chou P. Hung and
                  Brent J. Lance},
  title        = {EEGNet: {A} Compact Convolutional Network for EEG-based Brain-Computer
                  Interfaces},
  journal      = {CoRR},
  volume       = {abs/1611.08024},
  year         = {2016},
  url          = {https://doi.org/10.48550/arXiv.1611.08024},
  doi          = {10.48550/ARXIV.1611.08024},
  eprinttype   = {arXiv},
  eprint       = {1611.08024},
  bibsource    = {dblp computer science bibliography, https://dblp.org}
}

@inproceedings{yang2023biot,
  author       = {Chaoqi Yang and
                  M. Brandon Westover and
                  Jimeng Sun},
  editor       = {Alice Oh and
                  Tristan Naumann and
                  Amir Globerson and
                  Kate Saenko and
                  Moritz Hardt and
                  Sergey Levine},
  title        = {{BIOT:} Biosignal Transformer for Cross-data Learning in the Wild},
  booktitle    = {Advances in Neural Information Processing Systems 36: Annual Conference
                  on Neural Information Processing Systems 2023, NeurIPS 2023, New Orleans,
                  LA, USA, December 10 - 16, 2023},
  year         = {2023},
  url          = {http://papers.nips.cc/paper\_files/paper/2023/hash/f6b30f3e2dd9cb53bbf2024402d02295-Abstract-Conference.html},
  bibsource    = {dblp computer science bibliography, https://dblp.org}
}

@inproceedings{jiang2024labram,
  author       = {Wei{-}Bang Jiang and
                  Li{-}Ming Zhao and
                  Bao{-}Liang Lu},
  title        = {Large Brain Model for Learning Generic Representations with Tremendous
                  {EEG} Data in {BCI}},
  booktitle    = {The Twelfth International Conference on Learning Representations,
                  {ICLR} 2024, Vienna, Austria, May 7-11, 2024},
  publisher    = {OpenReview.net},
  year         = {2024},
  url          = {https://openreview.net/forum?id=QzTpTRVtrP},
  bibsource    = {dblp computer science bibliography, https://dblp.org}
}

@inproceedings{wang2025cbramod,
  author       = {Jiquan Wang and
                  Sha Zhao and
                  Zhiling Luo and
                  Yangxuan Zhou and
                  Haiteng Jiang and
                  Shijian Li and
                  Tao Li and
                  Gang Pan},
  title        = {CBraMod: {A} Criss-Cross Brain Foundation Model for {EEG} Decoding},
  booktitle    = {The Thirteenth International Conference on Learning Representations,
                  {ICLR} 2025, Singapore, April 24-28, 2025},
  publisher    = {OpenReview.net},
  year         = {2025},
  url          = {https://openreview.net/forum?id=NPNUHgHF2w},
  bibsource    = {dblp computer science bibliography, https://dblp.org}
}

@inproceedings{elouahidi2025reve,
  author       = {Yassine El Ouahidi and
                  Jonathan Lys and
                  Philipp Th{\"{o}}lke and
                  Nicolas Farrugia and
                  Bastien Pasdeloup and
                  Vincent Gripon and
                  Karim Jerbi and
                  Giulia Lioi},
  editor       = {Danielle Belgrave and
                  Cheng Zhang and
                  Laura N. Montoya and
                  Hsuan{-}Tien Lin and
                  Razvan Pascanu and
                  Piotr Koniusz and
                  Marzyeh Ghassemi and
                  Nancy Chen and
                  Iv{\'{a}}n Vladimir Meza Ru{\'{\i}}z and
                  Arturo Loaiza{-}Bonilla},
  title        = {{REVE:} {A} Foundation Model for {EEG} - Adapting to Any Setup with
                  Large-Scale Pretraining on 25, 000 Subjects},
  booktitle    = {Advances in Neural Information Processing Systems 38: Annual Conference
                  on Neural Information Processing Systems 2025, NeurIPS 2025, San Diego,
                  CA, USA, December 2-7, 2025 / Mexico City, Mexico, November 30 - December
                  5, 2025},
  year         = {2025},
  url          = {http://papers.nips.cc/paper\_files/paper/2025/hash/20a917f77773ac0fa8bea2bdd6606b66-Abstract-Conference.html},
  bibsource    = {dblp computer science bibliography, https://dblp.org}
}

@article{alvarez2022hmc,
  author = {Alvarez-Estevez, Diego and Rijsman, Roselyne},
  title = {{Haaglanden Medisch Centrum sleep staging database}},
  journal = {{PhysioNet}},
  year = {2022},
  month = mar,
  note = {Version 1.1},
  doi = {10.13026/t79q-fr32},
  url = {https://doi.org/10.13026/t79q-fr32}
}

@ARTICLE{obeid2016temple,
AUTHOR={Obeid, Iyad  and Picone, Joseph },
TITLE={The Temple University Hospital EEG Data Corpus},
JOURNAL={Frontiers in Neuroscience},
VOLUME={Volume 10 - 2016},
YEAR={2016},
URL={https://www.frontiersin.org/journals/neuroscience/articles/10.3389/fnins.2016.00196},
DOI={10.3389/fnins.2016.00196},
ISSN={1662-453X},
}

@article{chen2023large,
  title={A Large Finer-grained Affective Computing EEG Dataset},
  author={Jingjing Chen and Xiao-Bin Wang and Chengyu Huang and Xin Hu and Xin-Ke Shen and Dan Zhang},
  journal={Scientific Data},
  year={2023},
  volume={10},
  url={https://api.semanticscholar.org/CorpusID:264488256}
}

@article{khalighi2016isruc,
title = {ISRUC-Sleep: A comprehensive public dataset for sleep researchers},
journal = {Computer Methods and Programs in Biomedicine},
volume = {124},
pages = {180-192},
year = {2016},
issn = {0169-2607},
doi = {https://doi.org/10.1016/j.cmpb.2015.10.013},
url = {https://www.sciencedirect.com/science/article/pii/S0169260715002734},
author = {Sirvan Khalighi and Teresa Sousa and José Moutinho Santos and Urbano Nunes},
}

@Article{zyma2019mental,
AUTHOR = {Zyma, Igor and Tukaev, Sergii and Seleznov, Ivan and Kiyono, Ken and Popov, Anton and Chernykh, Mariia and Shpenkov, Oleksii},
TITLE = {Electroencephalograms during Mental Arithmetic Task Performance},
JOURNAL = {Data},
VOLUME = {4},
YEAR = {2019},
NUMBER = {1},
ARTICLE-NUMBER = {14},
URL = {https://www.mdpi.com/2306-5729/4/1/14},
ISSN = {2306-5729},
DOI = {10.3390/data4010014}
}

@misc{mumtaz2016mdd,
  title={MDD Patients and Healthy Controls EEG Data (New)},
  author={Mumtaz, Wajid},
  year={2016},
  publisher={figshare},
  doi={10.6084/m9.figshare.4244171.v2},
  url={https://figshare.com/articles/dataset/EEG_Data_New/4244171}
}

@article{schirrmeister2017deep,
  author       = {Robin Tibor Schirrmeister and
                  Lukas Gemein and
                  Katharina Eggensperger and
                  Frank Hutter and
                  Tonio Ball},
  title        = {Deep learning with convolutional neural networks for decoding and
                  visualization of {EEG} pathology},
  journal      = {CoRR},
  volume       = {abs/1708.08012},
  year         = {2017},
  url          = {https://doi.org/10.48550/arXiv.1708.08012},
  doi          = {10.48550/ARXIV.1708.08012},
  eprinttype   = {arXiv},
  eprint       = {1708.08012},
  bibsource    = {dblp computer science bibliography, https://dblp.org}
}

@inproceedings{shi2016realtime,
  author       = {Wenzhe Shi and
                  Jose Caballero and
                  Ferenc Huszar and
                  Johannes Totz and
                  Andrew P. Aitken and
                  Rob Bishop and
                  Daniel Rueckert and
                  Zehan Wang},
  title        = {Real-Time Single Image and Video Super-Resolution Using an Efficient
                  Sub-Pixel Convolutional Neural Network},
  booktitle    = {2016 {IEEE} Conference on Computer Vision and Pattern Recognition,
                  {CVPR} 2016, Las Vegas, NV, USA, June 27-30, 2016},
  pages        = {1874--1883},
  publisher    = {{IEEE} Computer Society},
  year         = {2016},
  url          = {https://doi.org/10.1109/CVPR.2016.207},
  doi          = {10.1109/CVPR.2016.207},
  bibsource    = {dblp computer science bibliography, https://dblp.org}
}

@misc{rw2019timm,
  author = {Ross Wightman},
  title = {PyTorch Image Models},
  year = {2019},
  publisher = {GitHub},
  journal = {GitHub repository},
  doi = {10.5281/zenodo.4414861},
  url = "https://github.com/huggingface/pytorch-image-models"
}

@inproceedings{loshchilov2019decoupled,
  author       = {Ilya Loshchilov and
                  Frank Hutter},
  title        = {Decoupled Weight Decay Regularization},
  booktitle    = {7th International Conference on Learning Representations, {ICLR} 2019,
                  New Orleans, LA, USA, May 6-9, 2019},
  publisher    = {OpenReview.net},
  year         = {2019},
  url          = {https://openreview.net/forum?id=Bkg6RiCqY7},
  bibsource    = {dblp computer science bibliography, https://dblp.org}
}

@phdthesis{shoeb2009application,
  title={Application of Machine Learning to Epileptic Seizure Onset Detection and Treatment},
  author={Shoeb, Ali Hossam},
  school={Massachusetts Institute of Technology},
  year={2009}
}

@ARTICLE{schalk2004bci2000,
  author={Schalk, G. and McFarland, D.J. and Hinterberger, T. and Birbaumer, N. and Wolpaw, J.R.},
  journal={IEEE Transactions on Biomedical Engineering}, 
  title={BCI2000: a general-purpose brain-computer interface (BCI) system}, 
  year={2004},
  volume={51},
  number={6},
  pages={1034-1043},
  doi={10.1109/TBME.2004.827072}}

@ARTICLE{song2023eeg,
  author={Song, Yonghao and Zheng, Qingqing and Liu, Bingchuan and Gao, Xiaorong},
  journal={IEEE Transactions on Neural Systems and Rehabilitation Engineering}, 
  title={EEG Conformer: Convolutional Transformer for EEG Decoding and Visualization}, 
  year={2023},
  volume={31},
  number={},
  pages={710-719},
  doi={10.1109/TNSRE.2022.3230250}}

@article{jing2023development,
  title={Development of Expert-Level Classification of Seizures and Rhythmic and Periodic Patterns During EEG Interpretation},
  author={Jing, Jin and Ge, Wendong and Hong, Shenda and Fernandes, Marta Bento and Lin, Zhen and Yang, Chaoqi and An, Sungtae and Struck, Aaron F. and Herlopian, Aline and Karakis, Ioannis and others},
  journal={Neurology},
  volume={100},
  number={17},
  pages={e1750--e1762},
  year={2023},
  publisher={AAN Enterprises}
}

@misc{yang2021self,
      title={Self-supervised EEG Representation Learning for Automatic Sleep Staging}, 
      author={Chaoqi Yang and Danica Xiao and M. Brandon Westover and Jimeng Sun},
      year={2023},
      eprint={2110.15278},
      archivePrefix={arXiv},
      primaryClass={eess.SP},
      url={https://arxiv.org/abs/2110.15278}, 
}

@INPROCEEDINGS{peh2022transformer,
  author={Peh, Wei Yan and Yao, Yuanyuan and Dauwels, Justin},
  booktitle={2022 44th Annual International Conference of the IEEE Engineering in Medicine \& Biology Society (EMBC)}, 
  title={Transformer Convolutional Neural Networks for Automated Artifact Detection in Scalp EEG}, 
  year={2022},
  volume={},
  number={},
  pages={3599-3602},
  doi={10.1109/EMBC48229.2022.9871916}}

@article{li2022motor,
title = {Motor imagery EEG classification algorithm based on CNN-LSTM feature fusion network},
journal = {Biomedical Signal Processing and Control},
volume = {72},
pages = {103342},
year = {2022},
issn = {1746-8094},
doi = {https://doi.org/10.1016/j.bspc.2021.103342},
url = {https://www.sciencedirect.com/science/article/pii/S1746809421009393},
author = {Hongli Li and Man Ding and Ronghua Zhang and Chunbo Xiu},
}

@article{song2021transformer,
  author       = {Yonghao Song and
                  Xueyu Jia and
                  Lie Yang and
                  Longhan Xie},
  title        = {Transformer-based Spatial-Temporal Feature Learning for {EEG} Decoding},
  journal      = {CoRR},
  volume       = {abs/2106.11170},
  year         = {2021},
  url          = {https://doi.org/10.48550/arXiv.2106.11170},
  doi          = {10.48550/ARXIV.2106.11170},
  eprinttype   = {arXiv},
  eprint       = {2106.11170},
  bibsource    = {dblp computer science bibliography, https://dblp.org}
}

@article{liu2022comparing,
  author       = {Wei Liu and
                  Jie{-}Lin Qiu and
                  Wei{-}Long Zheng and
                  Bao{-}Liang Lu},
  title        = {Comparing Recognition Performance and Robustness of Multimodal Deep
                  Learning Models for Multimodal Emotion Recognition},
  journal      = {{IEEE} Trans. Cogn. Dev. Syst.},
  volume       = {14},
  number       = {2},
  pages        = {715--729},
  year         = {2022},
  url          = {https://doi.org/10.1109/TCDS.2021.3071170},
  doi          = {10.1109/TCDS.2021.3071170},
  bibsource    = {dblp computer science bibliography, https://dblp.org}
}

@article{ma2022large,
  title={A large EEG dataset for studying cross-session variability in motor imagery brain-computer interface},
  author={Jun Ma and Banghua Yang and Wenzheng Qiu and Yun-Zhe Li and Shou-Wei Gao and Xinxing Xia},
  journal={Scientific Data},
  year={2022},
  volume={9},
  url={https://api.semanticscholar.org/CorpusID:251958177}
}

@ARTICLE{jeong20222020,
    
AUTHOR={Jeong, Ji-Hoon  and Cho, Jeong-Hyun  and Lee, Young-Eun  and Lee, Seo-Hyun  and Shin, Gi-Hwan  and Kweon, Young-Seok  and Millán, José del R.  and Müller, Klaus-Robert  and Lee, Seong-Whan },
           
TITLE={2020 International brain–computer interface competition: A review},
          
JOURNAL={Frontiers in Human Neuroscience},
          
VOLUME={Volume 16 - 2022},
  
YEAR={2022},
  
URL={https://www.frontiersin.org/journals/human-neuroscience/articles/10.3389/fnhum.2022.898300},
  
DOI={10.3389/fnhum.2022.898300},
  
ISSN={1662-5161}
}

@inproceedings{yang2026are,
title={Are {EEG} Foundation Models Worth It? Comparative Evaluation with Traditional Decoders in Diverse {BCI} Tasks},
author={Liuyin Yang and Qiang Sun and Ang Li and Marc M. Van Hulle},
booktitle={The Fourteenth International Conference on Learning Representations},
year={2026},
url={https://openreview.net/forum?id=5Xwm8e6vbh}
}

@article{kostas2021bendr,
  author       = {Demetres Kostas and
                  Stephane Aroca{-}Ouellette and
                  Frank Rudzicz},
  title        = {{BENDR:} using transformers and a contrastive self-supervised learning
                  task to learn from massive amounts of {EEG} data},
  journal      = {CoRR},
  volume       = {abs/2101.12037},
  year         = {2021},
  url          = {https://doi.org/10.48550/arXiv.2101.12037},
  doi          = {10.48550/ARXIV.2101.12037},
  eprinttype   = {arXiv},
  eprint       = {2101.12037},
  bibsource    = {dblp computer science bibliography, https://dblp.org}
}

@misc{yue2025braingpt,
      title={BrainGPT: Unleashing the Potential of EEG Generalist Foundation Model by Autoregressive Pre-training}, 
      author={Tongtian Yue and Xuange Gao and Shuning Xue and Yepeng Tang and Longteng Guo and Jie Jiang and Jing Liu},
      year={2025},
      eprint={2410.19779},
      archivePrefix={arXiv},
      primaryClass={eess.SP},
      url={https://arxiv.org/abs/2410.19779}, 
}

@misc{cui2024neurogpt,
      title={Neuro-GPT: Towards A Foundation Model for EEG}, 
      author={Wenhui Cui and Woojae Jeong and Philipp Thölke and Takfarinas Medani and Karim Jerbi and Anand A. Joshi and Richard M. Leahy},
      year={2024},
      eprint={2311.03764},
      archivePrefix={arXiv},
      primaryClass={cs.LG},
      url={https://arxiv.org/abs/2311.03764}, 
}

@article{yang2023vit2eeg,
  author       = {Ruiqi Yang and
                  Eric Modesitt},
  title        = {ViT2EEG: Leveraging Hybrid Pretrained Vision Transformers for {EEG}
                  Data},
  journal      = {CoRR},
  volume       = {abs/2308.00454},
  year         = {2023},
  url          = {https://doi.org/10.48550/arXiv.2308.00454},
  doi          = {10.48550/ARXIV.2308.00454},
  eprinttype   = {arXiv},
  eprint       = {2308.00454},
  bibsource    = {dblp computer science bibliography, https://dblp.org}
}

@inproceedings{zhou2026eegit,
  author       = {Jiahao Zhou and
                  Chenghao Xu and
                  Wei Wang and
                  Erkun Yang and
                  Cheng Deng},
  title        = {EEGiT: Teaching Vision Transformers to Understand the {EEG} signal},
  booktitle    = {{IEEE/CVF} Conference on Computer Vision and Pattern Recognition,
                  {CVPR} 2026, Denver, CO, USA, June 3-7, 2026},
  pages        = {40438--40447},
  publisher    = {Computer Vision Foundation},
  year         = {2026},
  url          = {https://openaccess.thecvf.com/content/CVPR2026/html/Zhou\_EEGiT\_Teaching\_Vision\_Transformers\_to\_Understand\_the\_EEG\_signal\_CVPR\_2026\_paper.html},
  bibsource    = {dblp computer science bibliography, https://dblp.org}
}
}

\clearpage
\setcounter{page}{1}
\maketitlesupplementary
\appendix
\section*{Appendix}

Unless noted otherwise, all local results below use a checkpoint selected on
the validation split, followed by one final evaluation on the test split for
each seed. Reported values are means $\pm$ population standard deviations.
The standard protocol uses seeds 42--46; MentalArithmetic uses seeds 42--51
because of its larger seed variance. Selection uses validation PR-AUC for
binary tasks and validation $\kappa$ for multiclass tasks.

\section{Temporal folding and geometry}
\label{app:folding}

\subsection{Definition and padding}
\label{app:folding-definition}

For an input $X\in\mathbb{R}^{C\times T}$ and a divisor $P$ of $T$, the
phase-interleaved adapter produces $F_P(X)\in\mathbb{R}^{CP\times T/P}$
according to
\begin{equation}
F_P(X)_{cP+p,w}=X_{c,wP+p},\qquad 0\le p<P.
\end{equation}
This is a bijective permutation of the $CT$ samples: for every original
sample index $t=wP+p$, the inverse is
$X_{c,t}=F_P(X)_{cP+(t\bmod P),\lfloor t/P\rfloor}$. No interpolation,
averaging, or frequency-domain operation is introduced, so folding changes only
the neighborhoods presented to the backbone. In contrast, a contiguous reshape
assigns each row a consecutive time chunk; both layouts have identical
dimensions and values but different local neighborhoods. The adapter pads only the bottom and right
edges to satisfy the backbone stride. For stride $s$, the padded dimensions
and non-padding height occupancy are
\begin{equation}
\begin{aligned}
H_{\rm pad} &= s\left\lceil\frac{CP}{s}\right\rceil,\\
W_{\rm pad} &= s\left\lceil\frac{T/P}{s}\right\rceil,\\
\rho_H &= \frac{CP}{H_{\rm pad}}.
\end{aligned}
\end{equation}
Increasing $P$ raises signal-bearing height and reduces horizontal width;
the padding occupancy $\rho_H$ need not increase monotonically. It also
lengthens the phase wrap: consecutive samples $t=wP+P-1$ and $t+1$ lie $P-1$
rows apart in adjacent columns. The geometry rule therefore
selects the smallest valid $P$ reaching the target folded height of 64 rows
(Eq.~\ref{eq:p-geometry-rule}); the complete
fold-factor sweeps are reported in Appendix~\ref{app:p-ablation}.

\paragraph{Implicit electrode-position information.}
Folding does not provide physical electrode coordinates or learn a separate
electrode embedding. It does, however, preserve the dataset's channel order:
electrode $c$ occupies the row block $[cP,(c+1)P)$, so its block location is
available to the vision backbone through the folded tensor geometry. Convolution
can use this information through boundary effects and progressively larger
receptive fields, while Transformer backbones can additionally use their
standard spatial positional mechanism after patchification. Thus electrode
position is encoded implicitly by ordered channel blocks and backbone
position-sensitive computation, rather than by explicit montage coordinates.
Changing the channel order changes these induced neighborhoods. Robustness to
channel permutations and missing channels remains an open direction.

\paragraph{Patch geometry for Vision Transformers.}
The same folded coordinates determine the input patches of ViT-Small. With
the $16\times16$ patch projection used here, a patch covers 16 consecutive
folded rows and 16 consecutive folded columns before tokenization. For example,
when $P=4$ and the patch rows are aligned with electrode blocks, those rows span
four complete electrodes and the columns span 16 groups of four samples,
corresponding to 64 original time steps per electrode. If a patch crosses a
channel-block boundary, it contains samples from adjacent electrodes in the
preserved dataset order. Thus the patch embedding is also a deterministic
function of the folding index map; it does not require a separate EEG-specific
positional encoding.

\subsection{Visual interpretation and examples}
\label{app:folding-visuals}

\begin{figure*}[t]
\centering
\includegraphics[width=0.80\textwidth]{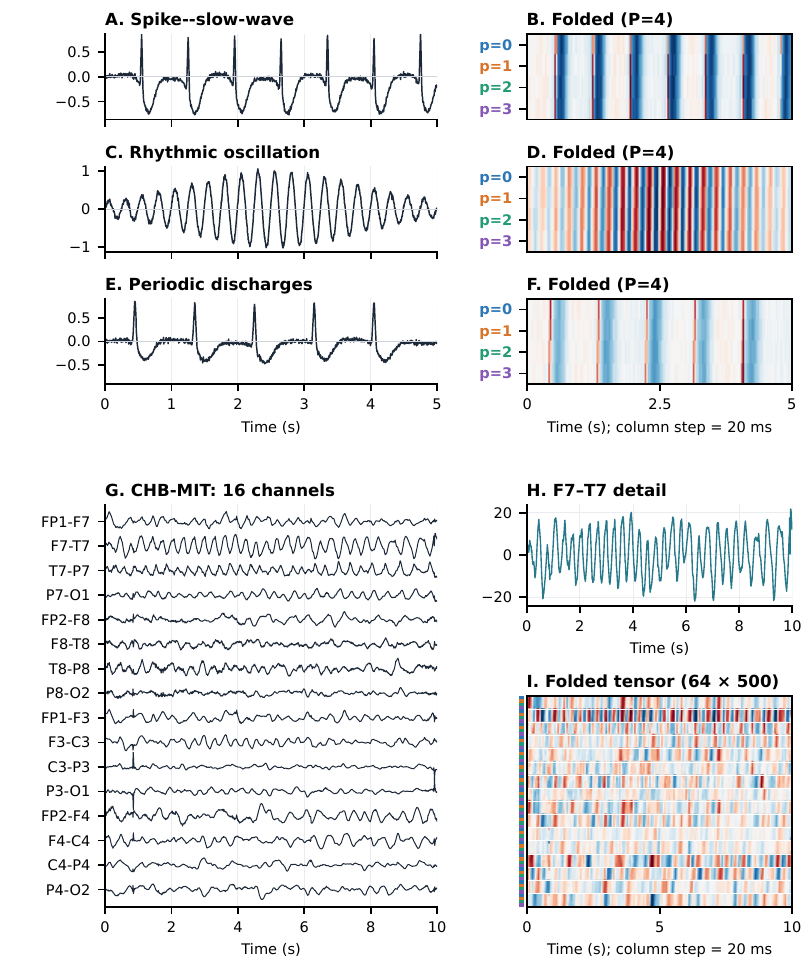}
\caption{Controlled and real examples under lossless $P=4$ temporal folding.
Panels A--F pair three simulated EEG morphologies with the phase--time tensors
formed from the same 1,000 samples. Panels G--I show a labeled ictal CHB-MIT
segment after the downstream preprocessing: all 16 bipolar channels, an
enlarged F7--T7 trace, and the exact $64\times500$ folded tensor. Folding
retains every sample and changes only its two-dimensional neighborhood.
Panel H corresponds to the second 4-row block in I. Colors display
amplitude, not the encoder's input channels. The simulations illustrate
temporal morphology and coordinate geometry.}
\label{fig:folding-examples}
\end{figure*}

Figure~\ref{fig:folding-examples} visualizes the index map on simulated
morphologies and on a real CHB-MIT segment. Sharp transients produce localized
contrasts, rhythmic activity produces repeated bands, and amplitude modulation
changes their contrast over time; in the real segment, the repeated excursions
of F7--T7 appear as alternating amplitude bands while other electrode blocks
retain distinct channel-specific patterns. The color map is used only for
inspection; the encoder receives a single-channel numeric tensor, not RGB
pixels. This visual structure motivates standard visual operators, while the
matched initialization and layout experiments test its decoding value.

\subsection{What a convolution sees}
\label{app:convolution}
\begin{figure*}[t]
\centering
\includegraphics[width=0.94\textwidth]{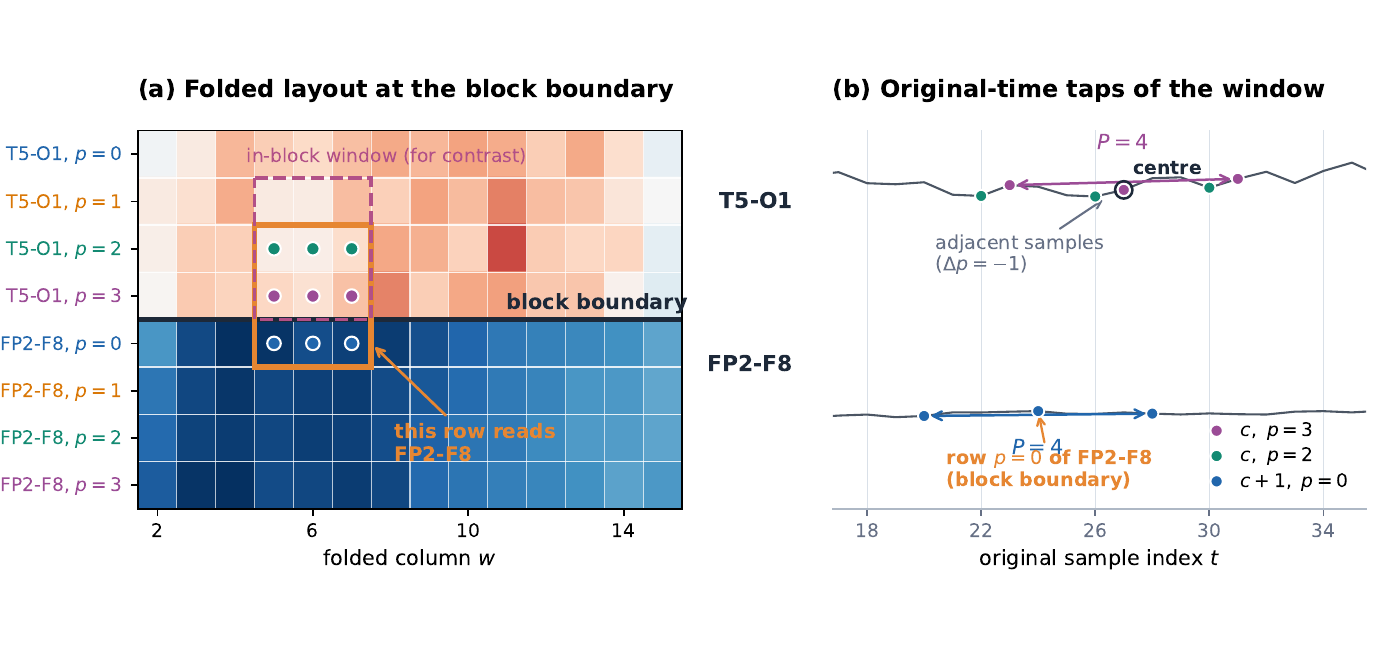}
\caption{A $3\times3$ window at a phase-block boundary ($P=4$, real TUEV
segment; channels T5--O1 and FP2--F8). (a) Each electrode occupies $P$
consecutive phase rows, separated by the bold boundary line. The dashed
window is an in-block reference window, whereas the solid window straddles
the boundary and therefore contains two rows from T5--O1 and one row from
FP2--F8. (b) The corresponding samples on the original traces. Both $P=4$
annotations denote the same horizontal folded stride; the upper markers show
the within-electrode dilated taps and the lower blue markers show the boundary
row read from the next electrode.}
\label{fig:channel-crossing}
\end{figure*}
The folding operation changes the two-dimensional coordinates seen by the
vision backbone, but it does not change the underlying EEG samples. Let
$(w,p)$ denote a folded coordinate, where $w$ is the horizontal position and
$p\in\{0,\ldots,P-1\}$ is the phase index within an electrode. Moving one
position horizontally keeps the electrode and phase fixed while advancing by
$P$ samples in the original temporal sequence. Moving one position vertically
changes the phase index by one.

Consequently, a kernel offset $(\Delta w,\Delta p)$ corresponds to the
original-time offset
\[
\Delta t=P\Delta w+\Delta p.
\]
For a $k\times k$ kernel, the local patch is flattened and combined with the
kernel weights, followed by the usual bias and nonlinearity. No additional
EEG-specific operation is introduced by the convolution. For $P=4$ and
$k=3$, the nine offsets are
$\{-5,-4,-3,-1,0,1,3,4,5\}$.

Equivalently, the three columns of the window are centered at $t-P$, $t$,
and $t+P$, and each column contains three consecutive phase offsets. Thus,
within one electrode block, the window behaves like a temporally dilated
pattern with dilation rate $P=4$.

This interpretation holds only while the vertical extent of the window
remains inside one electrode's phase block. At a block boundary, the row
following phase $P-1$ is the first phase of the next electrode. Therefore, a
vertical step with $\Delta p=+1$ does not always correspond to the next sample
of the same waveform; it can instead change the electrode index from $c$ to
$c+1$.

Figure~\ref{fig:channel-crossing} illustrates these two cases. In panel (a),
the dashed window is an in-block reference window and remains entirely within
the T5--O1 phase block. The solid window straddles the boundary between T5--O1
and FP2--F8: two rows come from T5--O1, while the boundary row comes from
FP2--F8. In panel (b), the two $P=4$ annotations refer to the same horizontal
folded stride; they are repeated on the two traces only to show where the
corresponding samples lie in original time. The upper markers illustrate the
within-electrode dilated pattern, whereas the lower blue markers identify the
boundary row read from the next electrode. Hence, cross-electrode mixing occurs
only when the receptive field reaches a phase-block boundary, and the resulting
neighborhood depends on the chosen channel ordering.

\begin{table*}[t]
\centering\footnotesize
\caption{Dataset split sizes and partition rules.}
\label{tab:splits}
\scriptsize
\setlength{\tabcolsep}{4pt}
\renewcommand{\arraystretch}{1.06}
\begin{tabularx}{\textwidth}{@{}l l r r r X@{}}
\toprule
\textbf{Dataset} & \textbf{Unit} & \textbf{Train} & \textbf{Validation} & \textbf{Test} & \textbf{Partition (inherited)} \\
\midrule
CHB-MIT & segments & 286{,}961 & 23{,}064 & 16{,}963 & subjects CHB01--20 / CHB21--22 / CHB23--24 \\
TUAB & segments & 297{,}103 & 75{,}407 & 36{,}945 & published train/test subjects; training subjects split 80:20 \\
TUEV & segments & 68{,}445 & 15{,}487 & 29{,}421 & same subject protocol; published test set \\
ISRUC & records & 3{,}559 & 468 & 435 & subjects 1--80 / 81--90 / 91--100 \\
HMC & epochs & 91{,}248 & 22{,}124 & 23{,}871 & recordings 1--100 / 101--125 / 126--151 (sorted) \\
FACED & segments & 6{,}720 & 1{,}680 & 1{,}932 & subjects 1--80 / 81--100 / 101--123 \\
SEED-V & 1-s segments & 34{,}432 & 42{,}960 & 40{,}352 & per session, trials 1--5 / 6--10 / 11--15 \\
PhysioNet-MI & segments & 6{,}300 & 1{,}734 & 1{,}803 & subjects 1--70 / 71--89 / 90--109 \\
SHU-MI & segments & 7{,}210 & 2{,}431 & 2{,}347 & subjects 1--15 / 16--20 / 21--25 \\
BCIC2020-3 & trials & 4{,}500 & 750 & 750 & published 60/10/10 trials per class \\
Mumtaz2016 & segments & 4{,}891 & 1{,}041 & 1{,}211 & 22/5/6 MDD and 21/4/5 control subjects \\
MentalArithmetic & segments & 1{,}343 & 172 & 192 & subjects 1--28 / 29--32 / 33--36 \\

\bottomrule
\end{tabularx}
\tablenote{ISRUC records contain 20 consecutive 30-second epochs, and metrics are computed
over epochs.}
\end{table*}
\newpage
\section{Detailed results}
\label{app:detailed-results}

This appendix follows the per-dataset comparison style of the CBraMod and
REVE benchmark tables. Local runs use the same subject- or trial-level train,
validation, and test partitions as the corresponding reference rows;
the remaining published rows are transcribed from these benchmark tables as
contextual references.

\paragraph{Channel ordering.}
All local vision models receive channels in the order produced by the
dataset-specific preprocessing pipeline. We do not reorder channels at runtime
by 10--20 position, Euclidean electrode distance, or any other
physical-coordinate rule, and the folding adapter does not insert or remove
channels. Consequently, the row-block order in Eq.~\ref{eq:fold} is exactly
the stored array order for each dataset. This convention makes the induced
cross-channel neighborhoods reproducible, although their physical
interpretation remains dataset-dependent. The channel lists and preprocessing
choices are included in the code package (Appendix~\ref{app:data}).

\paragraph{Table conventions.}
Binary tasks report BA / PR-AUC / ROC-AUC;
multiclass tasks report BA / Cohen's $\kappa$ / F1, where F1 denotes the
support-weighted F1 score throughout the appendix. Published values
are transcribed from the CBraMod and REVE tables, whereas local vision rows follow the evaluation protocol stated at the beginning of the appendix.
EfficientNet-B0 uses its ImageNet initialization; ConvNeXt-Tiny and ViT-Small
use DINOv3 pretrained weights.
Vision rows are labeled by backbone name; all use the EEG-Vision interface.
Supervised EEG models, EEG foundation models, and vision models are separated
into groups; the supervised rows reference EEGNet \citep{lawhern2018eegnet},
EEGConformer \citep{song2023eeg}, SPaRCNet \citep{jing2023development},
ContraWR \citep{yang2021self}, CNN-Transformer \citep{peh2022transformer},
FFCL \citep{li2022motor}, and ST-Transformer \citep{song2021transformer}.
The highest value in each metric column is bold and the
second-highest is underlined. A double dash denotes an unreported
result. All metrics are higher-is-better; local results use the dataset-specific seed sets.
Table~\ref{tab:splits} lists
the resulting split sizes and partition rules for all 12 datasets.

\newenvironment{detailresultscompact}{%
  \fontsize{7}{8.4}\selectfont
  \setlength{\tabcolsep}{1.5pt}%
  \renewcommand{\arraystretch}{1.08}%
  \begin{tabular*}{\linewidth}{@{\extracolsep{\fill}}p{0.85in}ccc@{}}%
}{\end{tabular*}}
\newcommand{\detailhead}[3]{\begin{detailresultscompact}\toprule \textbf{Method} & \textbf{#1} & \textbf{#2} & \textbf{#3} \\
\midrule}
\newcommand{\detailend}{\bottomrule\end{detailresultscompact}}

\subsection{CHB-MIT: Seizure detection}
CHB-MIT evaluates binary seizure detection in clinical EEG recordings \citep{shoeb2009application}. Each local input contains 16 channels and 2,000 time samples. PR-AUC complements balanced accuracy and ROC-AUC by emphasizing detection of the positive seizure class.
CHB-MIT uses the CBraMod subject split CHB01--20/CHB21--22/CHB23--24. The local row
uses the five-seed recipe. Table~\ref{tab:detail-chb} reports the complete
comparison.
\begin{table}[H]\centering\scriptsize\setlength{\tabcolsep}{3pt}\caption{CHB-MIT detection results.}\label{tab:detail-chb}
\detailhead{BA}{PR-AUC}{ROC-AUC}
\multicolumn{4}{@{}l}{\textit{Supervised EEG models}} \\
EEGNet&0.5658 \(\pm\) 0.0106&0.1914 \(\pm\) 0.0182&0.8048 \(\pm\) 0.0136 \\
EEGConformer&0.5976 \(\pm\) 0.0141&0.2209 \(\pm\) 0.0215&0.8226 \(\pm\) 0.0170 \\
SPaRCNet&0.5876 \(\pm\) 0.0191&0.1247 \(\pm\) 0.0119&0.8143 \(\pm\) 0.0148 \\
ContraWR&0.6344 \(\pm\) 0.0002&0.2264 \(\pm\) 0.0174&0.8097 \(\pm\) 0.0114 \\
CNN-Transformer&0.6389 \(\pm\) 0.0067&0.2479 \(\pm\) 0.0227&0.8662 \(\pm\) 0.0082 \\
FFCL&0.6262 \(\pm\) 0.0104&0.2049 \(\pm\) 0.0346&0.8271 \(\pm\) 0.0051 \\
ST-Transformer&0.5915 \(\pm\) 0.0195&0.1422 \(\pm\) 0.0094&0.8237 \(\pm\) 0.0491 \\
\midrule
\multicolumn{4}{@{}l}{\textit{EEG foundation models}} \\
\biot{}&0.7068 \(\pm\) 0.0457&0.3277 \(\pm\) 0.0460&0.8761 \(\pm\) 0.0284 \\
\labram{}-Base&0.7075 \(\pm\) 0.0358&0.3287 \(\pm\) 0.0402&0.8679 \(\pm\) 0.0199 \\
\cbramod{}&\secondcell{0.7398\pm0.0284}&0.3689 \(\pm\) 0.0382&0.8892 \(\pm\) 0.0154 \\
\reve{}-Base& -- & -- & --  \\
\midrule
\multicolumn{4}{@{}l}{\textit{Vision models}} \\
EfficientNet-B0&0.6796 \(\pm\) 0.0218&0.4297 \(\pm\) 0.0127&0.8860 \(\pm\) 0.0136 \\
ConvNeXt-Tiny&\bestcell{0.7705\pm0.0196}&\secondcell{0.4940\pm0.0089}&\bestcell{0.9189\pm0.0080} \\
ViT-Small&0.7243 \(\pm\) 0.0257&\bestcell{0.4987\pm0.0086}&\secondcell{0.9161\pm0.0087} \\
\detailend\end{table}

\subsection{TUAB: Abnormal EEG detection}
TUAB evaluates binary classification of normal and abnormal clinical EEG \citep{obeid2016temple}. The local pipeline represents each segment by 16 channels and 2,000 time samples. We report balanced accuracy, PR-AUC, and ROC-AUC; the local split contains 297,103 training, 75,407 validation, and 36,945 test segments.
Table~\ref{tab:detail-tuab} reports the complete comparison.
\begin{table}[H]\centering\scriptsize\setlength{\tabcolsep}{3pt}\caption{TUAB detection results.}\label{tab:detail-tuab}
\detailhead{BA}{PR-AUC}{ROC-AUC}
\multicolumn{4}{@{}l}{\textit{Supervised EEG models}} \\
EEGNet&0.7642 \(\pm\) 0.0036&0.8299 \(\pm\) 0.0043&0.8412 \(\pm\) 0.0031 \\
EEGConformer&0.7758 \(\pm\) 0.0049&0.8427 \(\pm\) 0.0054&0.8445 \(\pm\) 0.0038 \\
SPaRCNet&0.7896 \(\pm\) 0.0018&0.8414 \(\pm\) 0.0018&0.8676 \(\pm\) 0.0012 \\
ContraWR&0.7746 \(\pm\) 0.0041&0.8421 \(\pm\) 0.0104&0.8456 \(\pm\) 0.0074 \\
CNN-Transformer&0.7777 \(\pm\) 0.0022&0.8433 \(\pm\) 0.0039&0.8461 \(\pm\) 0.0013 \\
FFCL&0.7848 \(\pm\) 0.0038&0.8448 \(\pm\) 0.0065&0.8569 \(\pm\) 0.0051 \\
ST-Transformer&0.7966 \(\pm\) 0.0023&0.8521 \(\pm\) 0.0026&0.8707 \(\pm\) 0.0019 \\
\midrule
\multicolumn{4}{@{}l}{\textit{EEG foundation models}} \\
\biot{}&0.7959 \(\pm\) 0.0057&0.8792 \(\pm\) 0.0023&0.8815 \(\pm\) 0.0043 \\
\labram{}-Base&0.8140 \(\pm\) 0.0019&0.8965 \(\pm\) 0.0016&0.9022 \(\pm\) 0.0009 \\
\cbramod{}&\secondcell{0.8249\pm0.0025}&\secondcell{0.9221\pm0.0015}&\secondcell{0.9156\pm0.0017} \\
\reve{}-Base&\bestcell{0.8315\pm0.0014}&\bestcell{0.9281\pm0.0009}&\bestcell{0.9245\pm0.0013} \\
\midrule
\multicolumn{4}{@{}l}{\textit{Vision models}} \\
EfficientNet-B0&0.8244 \(\pm\) 0.0068&0.9053 \(\pm\) 0.0021&0.8991 \(\pm\) 0.0029 \\
ConvNeXt-Tiny&0.8237 \(\pm\) 0.0043&0.9043 \(\pm\) 0.0040&0.8973 \(\pm\) 0.0037 \\
ViT-Small&0.8201 \(\pm\) 0.0026&0.9051 \(\pm\) 0.0016&0.8962 \(\pm\) 0.0025 \\
\detailend\end{table}

\subsection{TUEV: Event type classification}
TUEV evaluates 6-class EEG event classification \citep{obeid2016temple}. Local inputs contain 16 channels and 1,000 time samples, corresponding to 5 seconds at 200\,Hz. We report balanced accuracy, Cohen's $\kappa$, and weighted F1 over 68,445 training, 15,487 validation, and 29,421 test segments.
We use TUEV v2.0.1, whose held-out test partition is the published evaluation set.
Table~\ref{tab:detail-tuev} reports the complete comparison.
\begin{table}[H]\centering\scriptsize\setlength{\tabcolsep}{3pt}\caption{TUEV event-classification results.}\label{tab:detail-tuev}
\detailhead{BA}{Cohen's $\kappa$}{F1}
\multicolumn{4}{@{}l}{\textit{Supervised EEG models}} \\
EEGNet&0.3876 \(\pm\) 0.0143&0.3577 \(\pm\) 0.0155&0.6539 \(\pm\) 0.0120 \\
EEGConformer&0.4074 \(\pm\) 0.0164&0.3967 \(\pm\) 0.0195&0.6983 \(\pm\) 0.0152 \\
SPaRCNet&0.4161 \(\pm\) 0.0262&0.4233 \(\pm\) 0.0181&0.7024 \(\pm\) 0.0104 \\
ContraWR&0.4384 \(\pm\) 0.0349&0.3912 \(\pm\) 0.0237&0.6893 \(\pm\) 0.0136 \\
CNN-Transformer&0.4087 \(\pm\) 0.0161&0.3815 \(\pm\) 0.0134&0.6854 \(\pm\) 0.0293 \\
FFCL&0.3979 \(\pm\) 0.0104&0.3732 \(\pm\) 0.0188&0.6783 \(\pm\) 0.0120 \\
ST-Transformer&0.3984 \(\pm\) 0.0228&0.3765 \(\pm\) 0.0306&0.6823 \(\pm\) 0.0190 \\
\midrule
\multicolumn{4}{@{}l}{\textit{EEG foundation models}} \\
\biot{}&0.5281 \(\pm\) 0.0225&0.5273 \(\pm\) 0.0249&0.7492 \(\pm\) 0.0082 \\
\labram{}-Base&0.6409 \(\pm\) 0.0065&0.6637 \(\pm\) 0.0093&0.8312 \(\pm\) 0.0052 \\
\cbramod{}&0.6659 \(\pm\) 0.0124&0.6744 \(\pm\) 0.0121&0.8331 \(\pm\) 0.0071 \\
\reve{}-Base&0.6759 \(\pm\) 0.0229&0.6783 \(\pm\) 0.0199&0.8451 \(\pm\) 0.0129 \\
\midrule
\multicolumn{4}{@{}l}{\textit{Vision models}} \\
EfficientNet-B0&0.6330 \(\pm\) 0.0158&0.7307 \(\pm\) 0.0136&0.8536 \(\pm\) 0.0059 \\
ConvNeXt-Tiny&\bestcell{0.7279\pm0.0104}&\bestcell{0.7665\pm0.0110}&\bestcell{0.8755\pm0.0053} \\
ViT-Small&\secondcell{0.7176\pm0.0093}&\secondcell{0.7552\pm0.0139}&\secondcell{0.8710\pm0.0069} \\
\detailend\end{table}

\subsection{ISRUC: Sleep staging}
ISRUC-Sleep provides overnight polysomnography for 5-stage sleep classification \citep{khalighi2016isruc}. Each local epoch contains 6 channels and 6,000 time samples (30 seconds at 200\,Hz). Balanced accuracy, Cohen's $\kappa$, and weighted F1 are computed over epoch labels.
ISRUC uses the published benchmark split (subjects 1--80/81--90/91--100 for
train/validation/test), identical to the \reve{} protocol. The local loader
retains 20 consecutive 30-second epochs per record, but the vision path
reshapes each $[20,C,T]$ sequence into 20 independent samples before folding.
The backbone therefore sees one 30-second epoch at a time and does not
aggregate features or predictions across the 20-epoch context window. Its
outputs are reshaped back to $[20,K]$ so that the loss and reported metrics are
computed against all 20 epoch labels. Thus the 20-epoch storage format does not
give the visual models an additional temporal-context input. The ISRUC batch
size refers to the number of records, while the encoder processes the resulting
20 epoch-level samples per record independently with shared parameters.
Table~\ref{tab:detail-isruc} reports the complete comparison.
\begin{table}[H]\centering\scriptsize\setlength{\tabcolsep}{3pt}\caption{ISRUC sleep-staging results.}\label{tab:detail-isruc}
\detailhead{BA}{Cohen's $\kappa$}{F1}
\multicolumn{4}{@{}l}{\textit{Supervised EEG models}} \\
EEGNet&0.7154 \(\pm\) 0.0121&0.7040 \(\pm\) 0.0173&0.7513 \(\pm\) 0.0124 \\
EEGConformer&0.7400 \(\pm\) 0.0133&0.7143 \(\pm\) 0.0162&0.7634 \(\pm\) 0.0151 \\
SPaRCNet&0.7487 \(\pm\) 0.0075&0.7097 \(\pm\) 0.0132&0.7624 \(\pm\) 0.0092 \\
ContraWR&0.7402 \(\pm\) 0.0126&0.7178 \(\pm\) 0.0156&0.7610 \(\pm\) 0.0137 \\
CNN-Transformer&0.7363 \(\pm\) 0.0087&0.7129 \(\pm\) 0.0121&0.7719 \(\pm\) 0.0105 \\
FFCL&0.7277 \(\pm\) 0.0182&0.7016 \(\pm\) 0.0291&0.7614 \(\pm\) 0.0197 \\
ST-Transformer&0.7381 \(\pm\) 0.0205&0.7013 \(\pm\) 0.0352&0.7681 \(\pm\) 0.0175 \\
\midrule
\multicolumn{4}{@{}l}{\textit{EEG foundation models}} \\
\biot{}&0.7527 \(\pm\) 0.0121&0.7192 \(\pm\) 0.0231&0.7790 \(\pm\) 0.0146 \\
\labram{}-Base&0.7633 \(\pm\) 0.0102&0.7231 \(\pm\) 0.0182&0.7810 \(\pm\) 0.0133 \\
\cbramod{}&0.7865 \(\pm\) 0.0110&0.7442 \(\pm\) 0.0152&0.8011 \(\pm\) 0.0099 \\
\reve{}-Base&0.7819 \(\pm\) 0.0078&0.7500 \(\pm\) 0.0156&0.8005 \(\pm\) 0.0135 \\
\midrule
\multicolumn{4}{@{}l}{\textit{Vision models}} \\
EfficientNet-B0&0.8018 \(\pm\) 0.0021&0.7699 \(\pm\) 0.0009&0.8187 \(\pm\) 0.0007 \\
ConvNeXt-Tiny&\secondcell{0.8092\pm0.0021}&\secondcell{0.7853\pm0.0015}&\secondcell{0.8323\pm0.0017} \\
ViT-Small&\bestcell{0.8140\pm0.0026}&\bestcell{0.7866\pm0.0029}&\bestcell{0.8347\pm0.0022} \\
\detailend\end{table}

\clearpage
\subsection{FACED: Emotion recognition}
FACED evaluates 9-class emotion recognition using recordings from 123 participants \citep{chen2023large}. The local inputs contain 32 channels and 2,000 time samples, corresponding to 10-second segments at 200\,Hz. The split contains 6,720 training, 1,680 validation, and 1,932 test segments; evaluation uses balanced accuracy, Cohen's $\kappa$, and weighted F1.
FACED uses the CBraMod partition of subjects 1--80/81--100/101--123 for
train/validation/test.
Table~\ref{tab:detail-faced} reports the complete comparison.
\begin{table}[H]\centering\scriptsize\setlength{\tabcolsep}{3pt}\caption{FACED emotion-recognition results.}\label{tab:detail-faced}
\detailhead{BA}{Cohen's $\kappa$}{F1}
\multicolumn{4}{@{}l}{\textit{Supervised EEG models}} \\
EEGNet&0.4090 \(\pm\) 0.0122&0.3342 \(\pm\) 0.0251&0.4124 \(\pm\) 0.0141 \\
EEGConformer&0.4559 \(\pm\) 0.0125&0.3858 \(\pm\) 0.0186&0.4514 \(\pm\) 0.0107 \\
SPaRCNet&0.4673 \(\pm\) 0.0155&0.3978 \(\pm\) 0.0289&0.4729 \(\pm\) 0.0133 \\
ContraWR&0.4887 \(\pm\) 0.0078&0.4231 \(\pm\) 0.0151&0.4884 \(\pm\) 0.0074 \\
CNN-Transformer&0.4697 \(\pm\) 0.0132&0.4017 \(\pm\) 0.0168&0.4720 \(\pm\) 0.0125 \\
FFCL&0.4673 \(\pm\) 0.0158&0.3987 \(\pm\) 0.0383&0.4699 \(\pm\) 0.0145 \\
ST-Transformer&0.4810 \(\pm\) 0.0079&0.4137 \(\pm\) 0.0133&0.4795 \(\pm\) 0.0096 \\
\midrule
\multicolumn{4}{@{}l}{\textit{EEG foundation models}} \\
\biot{}&0.5118 \(\pm\) 0.0118&0.4476 \(\pm\) 0.0254&0.5136 \(\pm\) 0.0112 \\
\labram{}-Base&0.5273 \(\pm\) 0.0107&0.4698 \(\pm\) 0.0188&0.5288 \(\pm\) 0.0102 \\
\cbramod{}&0.5509 \(\pm\) 0.0089&0.5041 \(\pm\) 0.0122&0.5618 \(\pm\) 0.0093 \\
\reve{}-Base&\secondcell{0.5646\pm0.0164}&\secondcell{0.5080\pm0.0191}&\secondcell{0.5659\pm0.0172} \\
\midrule
\multicolumn{4}{@{}l}{\textit{Vision models}} \\
EfficientNet-B0&0.5494 \(\pm\) 0.0106&0.4941 \(\pm\) 0.0115&0.5573 \(\pm\) 0.0092 \\
ConvNeXt-Tiny&\bestcell{0.6491\pm0.0179}&\bestcell{0.6038\pm0.0199}&\bestcell{0.6504\pm0.0174} \\
ViT-Small&0.5474 \(\pm\) 0.0124&0.4878 \(\pm\) 0.0141&0.5458 \(\pm\) 0.0122 \\
\detailend\end{table}

\subsection{SEED-V: Emotion recognition}
SEED-V evaluates 5-class emotion recognition \citep{liu2022comparing}. Each local sample contains 62 channels and 200 time samples. The trial-based protocol yields 34,432 training, 42,960 validation, and 40,352 test samples. We report balanced accuracy, Cohen's $\kappa$, and weighted F1.
SEED-V follows the CBraMod trial-level split: for each session, the first five
trials form training, the middle five validation, and the last five test.
\reve{} does not report this dataset.
Table~\ref{tab:detail-seedv} reports the complete comparison.
\begin{table}[H]\centering\scriptsize\setlength{\tabcolsep}{3pt}\caption{SEED-V emotion-recognition results.}\label{tab:detail-seedv}
\detailhead{BA}{Cohen's $\kappa$}{F1}
\multicolumn{4}{@{}l}{\textit{Supervised EEG models}} \\
EEGNet&0.2961 \(\pm\) 0.0102&0.1006 \(\pm\) 0.0143&0.2749 \(\pm\) 0.0098 \\
EEGConformer&0.3537 \(\pm\) 0.0112&0.1772 \(\pm\) 0.0174&0.3487 \(\pm\) 0.0136 \\
SPaRCNet&0.2949 \(\pm\) 0.0078&0.1121 \(\pm\) 0.0139&0.2979 \(\pm\) 0.0083 \\
ContraWR&0.3546 \(\pm\) 0.0105&0.1905 \(\pm\) 0.0188&0.3544 \(\pm\) 0.0121 \\
CNN-Transformer&0.3678 \(\pm\) 0.0078&0.2072 \(\pm\) 0.0183&0.3642 \(\pm\) 0.0088 \\
FFCL&0.3641 \(\pm\) 0.0092&0.2078 \(\pm\) 0.0201&0.3645 \(\pm\) 0.0132 \\
ST-Transformer&0.3052 \(\pm\) 0.0072&0.1083 \(\pm\) 0.0121&0.2833 \(\pm\) 0.0105 \\
\midrule
\multicolumn{4}{@{}l}{\textit{EEG foundation models}} \\
\biot{}&0.3837 \(\pm\) 0.0187&0.2261 \(\pm\) 0.0262&0.3856 \(\pm\) 0.0203 \\
\labram{}-Base&\secondcell{0.3976\pm0.0138}&0.2386 \(\pm\) 0.0209&0.3974 \(\pm\) 0.0111 \\
\cbramod{}&\bestcell{0.4091\pm0.0097}&\bestcell{0.2569\pm0.0143}&\bestcell{0.4101\pm0.0108} \\
\reve{}-Base& -- & -- & --  \\
\midrule
\multicolumn{4}{@{}l}{\textit{Vision models}} \\
EfficientNet-B0&0.3823 \(\pm\) 0.0097&0.2258 \(\pm\) 0.0129&0.3825 \(\pm\) 0.0108 \\
ConvNeXt-Tiny&0.3804 \(\pm\) 0.0050&0.2304 \(\pm\) 0.0068&0.3901 \(\pm\) 0.0052 \\
ViT-Small&0.3917 \(\pm\) 0.0036&\secondcell{0.2424\pm0.0041}&\secondcell{0.3999\pm0.0031} \\
\detailend\end{table}

\subsection{PhysioNet-MI: Motor imagery}
PhysioNet-MI evaluates 4-class motor decoding using the PhysioNet motor movement/imagery recordings \citep{schalk2004bci2000}. Local segments contain 64 channels and 800 time samples. The split yields 6,300 training, 1,734 validation, and 1,803 test samples; evaluation uses balanced accuracy, Cohen's $\kappa$, and weighted F1.
PhysioNet-MI uses the shared CBraMod/REVE subject split 1--70/71--89/90--109
and $P=1$ in the local model.
Table~\ref{tab:detail-physio} reports the complete comparison.
\begin{table}[H]\centering\scriptsize\setlength{\tabcolsep}{3pt}\caption{PhysioNet-MI motor-imagery results.}\label{tab:detail-physio}
\detailhead{BA}{Cohen's $\kappa$}{F1}
\multicolumn{4}{@{}l}{\textit{Supervised EEG models}} \\
EEGNet&0.5814 \(\pm\) 0.0125&0.4468 \(\pm\) 0.0199&0.5796 \(\pm\) 0.0115 \\
EEGConformer&0.6049 \(\pm\) 0.0104&0.4736 \(\pm\) 0.0171&0.6062 \(\pm\) 0.0095 \\
SPaRCNet&0.5932 \(\pm\) 0.0152&0.4564 \(\pm\) 0.0234&0.5937 \(\pm\) 0.0147 \\
ContraWR&0.5892 \(\pm\) 0.0133&0.4527 \(\pm\) 0.0248&0.5918 \(\pm\) 0.0116 \\
CNN-Transformer&0.6053 \(\pm\) 0.0118&0.4725 \(\pm\) 0.0223&0.6041 \(\pm\) 0.0105 \\
FFCL&0.5726 \(\pm\) 0.0092&0.4323 \(\pm\) 0.0182&0.5701 \(\pm\) 0.0079 \\
ST-Transformer&0.6035 \(\pm\) 0.0081&0.4712 \(\pm\) 0.0199&0.6053 \(\pm\) 0.0075 \\
\midrule
\multicolumn{4}{@{}l}{\textit{EEG foundation models}} \\
\biot{}&0.6153 \(\pm\) 0.0154&0.4875 \(\pm\) 0.0272&0.6158 \(\pm\) 0.0197 \\
\labram{}-Base&0.6173 \(\pm\) 0.0122&0.4912 \(\pm\) 0.0192&0.6177 \(\pm\) 0.0141 \\
\cbramod{}&0.6417 \(\pm\) 0.0091&0.5222 \(\pm\) 0.0169&0.6427 \(\pm\) 0.0100 \\
\reve{}-Base&0.6480 \(\pm\) 0.0140&0.5306 \(\pm\) 0.0187&0.6484 \(\pm\) 0.0170 \\
\midrule
\multicolumn{4}{@{}l}{\textit{Vision models}} \\
EfficientNet-B0&\secondcell{0.6528\pm0.0095}&\secondcell{0.5370\pm0.0126}&\secondcell{0.6518\pm0.0090} \\
ConvNeXt-Tiny&\bestcell{0.6545\pm0.0025}&\bestcell{0.5393\pm0.0033}&\bestcell{0.6551\pm0.0026} \\
ViT-Small&0.6357 \(\pm\) 0.0037&0.5143 \(\pm\) 0.0050&0.6369 \(\pm\) 0.0038 \\
\detailend\end{table}

\clearpage
\subsection{SHU-MI: Motor imagery}
SHU-MI evaluates binary motor-imagery classification \citep{ma2022large}. Local segments contain 32 channels and 800 time samples. Subject-disjoint evaluation uses 7,210 training, 2,431 validation, and 2,347 test segments, with balanced accuracy, PR-AUC, and ROC-AUC as metrics.
SHU-MI uses the CBraMod subject split 1--15/16--20/21--25; \reve{} does not
report this dataset.
Table~\ref{tab:detail-shu} reports the complete comparison.
\begin{table}[H]\centering\scriptsize\setlength{\tabcolsep}{3pt}\caption{SHU-MI motor-imagery results.}\label{tab:detail-shu}
\detailhead{BA}{PR-AUC}{ROC-AUC}
\multicolumn{4}{@{}l}{\textit{Supervised EEG models}} \\
EEGNet&0.5889 \(\pm\) 0.0177&0.6311 \(\pm\) 0.0142&0.6283 \(\pm\) 0.0152 \\
EEGConformer&0.5900 \(\pm\) 0.0107&0.6370 \(\pm\) 0.0093&0.6351 \(\pm\) 0.0101 \\
SPaRCNet&0.5978 \(\pm\) 0.0097&0.6510 \(\pm\) 0.0062&0.6431 \(\pm\) 0.0082 \\
ContraWR&0.5873 \(\pm\) 0.0128&0.6315 \(\pm\) 0.0105&0.6273 \(\pm\) 0.0113 \\
CNN-Transformer&0.5975 \(\pm\) 0.0169&0.6412 \(\pm\) 0.0076&0.6323 \(\pm\) 0.0082 \\
FFCL&0.5692 \(\pm\) 0.0252&0.5943 \(\pm\) 0.0172&0.6014 \(\pm\) 0.0168 \\
ST-Transformer&0.5992 \(\pm\) 0.0206&0.6394 \(\pm\) 0.0122&0.6431 \(\pm\) 0.0111 \\
\midrule
\multicolumn{4}{@{}l}{\textit{EEG foundation models}} \\
\biot{}&0.6179 \(\pm\) 0.0183&0.6770 \(\pm\) 0.0119&0.6609 \(\pm\) 0.0127 \\
\labram{}-Base&0.6166 \(\pm\) 0.0192&0.6761 \(\pm\) 0.0083&0.6604 \(\pm\) 0.0091 \\
\cbramod{}&\bestcell{0.6370\pm0.0151}&\bestcell{0.7139\pm0.0088}&\secondcell{0.6988\pm0.0068} \\
\reve{}-Base& -- & -- & --  \\
\midrule
\multicolumn{4}{@{}l}{\textit{Vision models}} \\
EfficientNet-B0&0.6213 \(\pm\) 0.0069&0.6898 \(\pm\) 0.0111&0.6880 \(\pm\) 0.0095 \\
ConvNeXt-Tiny&\secondcell{0.6315\pm0.0069}&0.6886 \(\pm\) 0.0135&0.6976 \(\pm\) 0.0079 \\
ViT-Small&0.6261 \(\pm\) 0.0137&\secondcell{0.7078\pm0.0126}&\bestcell{0.7016\pm0.0220} \\
\detailend\end{table}

\subsection{BCIC2020-3: Imagined speech}
BCIC2020-3 evaluates 5-class imagined-speech decoding \citep{jeong20222020}. Each local input contains 64 channels and 600 time samples. The benchmark contains 4,500 training, 750 validation, and 750 test segments. We report balanced accuracy, Cohen's $\kappa$, and weighted F1.
BCIC2020-3 uses the published 60/10/10 trials-per-class split, the same
partition used by the CBraMod and REVE benchmarks.
Table~\ref{tab:detail-bcic} reports the complete comparison.
\begin{table}[H]\centering\scriptsize\setlength{\tabcolsep}{3pt}\caption{BCIC2020-3 imagined-speech results.}\label{tab:detail-bcic}
\detailhead{BA}{Cohen's $\kappa$}{F1}
\multicolumn{4}{@{}l}{\textit{Supervised EEG models}} \\
EEGNet&0.4413 \(\pm\) 0.0096&0.3016 \(\pm\) 0.0123&0.4413 \(\pm\) 0.0102 \\
EEGConformer&0.4506 \(\pm\) 0.0133&0.3133 \(\pm\) 0.0183&0.4488 \(\pm\) 0.0154 \\
SPaRCNet&0.4426 \(\pm\) 0.0156&0.3033 \(\pm\) 0.0233&0.4420 \(\pm\) 0.0108 \\
ContraWR&0.4257 \(\pm\) 0.0162&0.3078 \(\pm\) 0.0218&0.4407 \(\pm\) 0.0182 \\
CNN-Transformer&0.4533 \(\pm\) 0.0092&0.3166 \(\pm\) 0.0118&0.4506 \(\pm\) 0.0127 \\
FFCL&0.4678 \(\pm\) 0.0197&0.3301 \(\pm\) 0.0359&0.4689 \(\pm\) 0.0205 \\
ST-Transformer&0.4126 \(\pm\) 0.0122&0.2941 \(\pm\) 0.0159&0.4247 \(\pm\) 0.0138 \\
\midrule
\multicolumn{4}{@{}l}{\textit{EEG foundation models}} \\
\biot{}&0.4920 \(\pm\) 0.0086&0.3650 \(\pm\) 0.0176&0.4917 \(\pm\) 0.0079 \\
\labram{}-Base&0.5060 \(\pm\) 0.0155&0.3800 \(\pm\) 0.0242&0.5054 \(\pm\) 0.0205 \\
\cbramod{}&0.5373 \(\pm\) 0.0108&0.4216 \(\pm\) 0.0163&0.5383 \(\pm\) 0.0096 \\
\reve{}-Base&0.5635 \(\pm\) 0.0123&0.4543 \(\pm\) 0.0154&0.5633 \(\pm\) 0.0124 \\
\midrule
\multicolumn{4}{@{}l}{\textit{Vision models}} \\
EfficientNet-B0&\bestcell{0.6592\pm0.0102}&\bestcell{0.5740\pm0.0127}&\bestcell{0.6594\pm0.0104} \\
ConvNeXt-Tiny&0.6219 \(\pm\) 0.0047&0.5273 \(\pm\) 0.0058&0.6221 \(\pm\) 0.0047 \\
ViT-Small&\secondcell{0.6541\pm0.0122}&\secondcell{0.5677\pm0.0152}&\secondcell{0.6541\pm0.0122} \\
\detailend\end{table}

\subsection{Mumtaz2016: Depression detection}
Mumtaz2016 evaluates binary discrimination between major depressive disorder (MDD) and healthy controls \citep{mumtaz2016mdd}. Each local input contains 19 channels and 1,000 time samples. The local pipeline retains the 200\,Hz sample grid and the inherited subject-disjoint keys. The fixed partition yields 4,891 training, 1,041 validation, and 1,211 test segments; evaluation uses balanced accuracy, PR-AUC, and ROC-AUC.
The partition assigns 22/5/6 MDD and 21/4/5 control subjects to
train/validation/test (63 subjects; both eyes-open and eyes-closed recordings),
matching the shared CBraMod/REVE preprocessing convention.
Table~\ref{tab:detail-mumtaz} reports the complete comparison.
\begin{table}[H]\centering\scriptsize\setlength{\tabcolsep}{3pt}\caption{Mumtaz2016 depression-detection results.}\label{tab:detail-mumtaz}
\detailhead{BA}{PR-AUC}{ROC-AUC}
\multicolumn{4}{@{}l}{\textit{Supervised EEG models}} \\
EEGNet&0.9232 \(\pm\) 0.0104&0.9626 \(\pm\) 0.0095&0.9639 \(\pm\) 0.0093 \\
EEGConformer&0.9308 \(\pm\) 0.0117&0.9684 \(\pm\) 0.0105&0.9702 \(\pm\) 0.0101 \\
SPaRCNet&0.9316 \(\pm\) 0.0095&0.9754 \(\pm\) 0.0065&0.9781 \(\pm\) 0.0083 \\
ContraWR&0.9195 \(\pm\) 0.0115&0.9589 \(\pm\) 0.0102&0.9621 \(\pm\) 0.0092 \\
CNN-Transformer&0.9305 \(\pm\) 0.0068&0.9757 \(\pm\) 0.0074&0.9742 \(\pm\) 0.0059 \\
FFCL&0.9314 \(\pm\) 0.0038&0.9717 \(\pm\) 0.0021&0.9753 \(\pm\) 0.0033 \\
ST-Transformer&0.9135 \(\pm\) 0.0103&0.9578 \(\pm\) 0.0086&0.9594 \(\pm\) 0.0059 \\
\midrule
\multicolumn{4}{@{}l}{\textit{EEG foundation models}} \\
\biot{}&0.9358 \(\pm\) 0.0052&0.9736 \(\pm\) 0.0034&0.9758 \(\pm\) 0.0042 \\
\labram{}-Base&0.9409 \(\pm\) 0.0079&0.9798 \(\pm\) 0.0093&0.9782 \(\pm\) 0.0057 \\
\cbramod{}&\secondcell{0.9560\pm0.0056}&\secondcell{0.9923\pm0.0032}&\secondcell{0.9921\pm0.0025} \\
\reve{}-Base&\bestcell{0.9644\pm0.0097}&\bestcell{0.9961\pm0.0013}&\bestcell{0.9957\pm0.0015} \\
\midrule
\multicolumn{4}{@{}l}{\textit{Vision models}} \\
EfficientNet-B0&0.9208 \(\pm\) 0.0099&0.9807 \(\pm\) 0.0115&0.9768 \(\pm\) 0.0214 \\
ConvNeXt-Tiny&0.9089 \(\pm\) 0.0063&0.9874 \(\pm\) 0.0076&0.9841 \(\pm\) 0.0115 \\
ViT-Small&0.9062 \(\pm\) 0.0109&0.9871 \(\pm\) 0.0030&0.9855 \(\pm\) 0.0038 \\
\detailend\end{table}

\clearpage
\subsection{MentalArithmetic: Mental workload}
MentalArithmetic evaluates binary workload classification from EEG recorded before and during mental arithmetic \citep{zyma2019mental}. Local inputs contain 20 channels and 1,000 time samples. The subject-disjoint split yields 1,343 training, 172 validation, and 192 test segments. We report balanced accuracy, PR-AUC, and ROC-AUC.
MentalArithmetic uses the shared CBraMod/REVE subject split
1--28/29--32/33--36 for train/validation/test. Because this dataset has a
smaller subject-disjoint evaluation set and comparatively high seed-to-seed
variation, the main benchmark and initialization/folding ablations use ten
seeds (42--51); the adapted-frontend comparison
(Table~\ref{tab:interface-controls-full}) uses the five-seed subset 42--46.
Table~\ref{tab:detail-mental} reports the complete comparison.
\begin{table}[H]\centering\scriptsize\setlength{\tabcolsep}{3pt}\caption{MentalArithmetic workload-classification results.}\label{tab:detail-mental}
\detailhead{BA}{PR-AUC}{ROC-AUC}
\multicolumn{4}{@{}l}{\textit{Supervised EEG models}} \\
EEGNet&0.6770 \(\pm\) 0.0116&0.5763 \(\pm\) 0.0102&0.7321 \(\pm\) 0.0108 \\
EEGConformer&0.6805 \(\pm\) 0.0123&0.5829 \(\pm\) 0.0134&0.7424 \(\pm\) 0.0128 \\
SPaRCNet&0.6879 \(\pm\) 0.0107&0.5825 \(\pm\) 0.0193&0.7418 \(\pm\) 0.0132 \\
ContraWR&0.6631 \(\pm\) 0.0097&0.5787 \(\pm\) 0.0164&0.7332 \(\pm\) 0.0082 \\
CNN-Transformer&0.6779 \(\pm\) 0.0268&0.5777 \(\pm\) 0.0285&0.7258 \(\pm\) 0.0336 \\
FFCL&0.6798 \(\pm\) 0.0142&0.5786 \(\pm\) 0.0266&0.7330 \(\pm\) 0.0198 \\
ST-Transformer&0.6631 \(\pm\) 0.0173&0.5672 \(\pm\) 0.0259&0.7132 \(\pm\) 0.0174 \\
\midrule
\multicolumn{4}{@{}l}{\textit{EEG foundation models}} \\
\biot{}&0.6875 \(\pm\) 0.0186&0.6004 \(\pm\) 0.0195&0.7536 \(\pm\) 0.0144 \\
\labram{}-Base&0.6909 \(\pm\) 0.0125&0.5999 \(\pm\) 0.0155&0.7721 \(\pm\) 0.0093 \\
\cbramod{}&0.7256 \(\pm\) 0.0132&0.6267 \(\pm\) 0.0099&0.7905 \(\pm\) 0.0073 \\
\reve{}-Base&\bestcell{0.7660\pm0.0355}&0.7470 \(\pm\) 0.0807&0.8450 \(\pm\) 0.0514 \\
\midrule
\multicolumn{4}{@{}l}{\textit{Vision models}} \\
EfficientNet-B0&0.7507 \(\pm\) 0.0777&\bestcell{0.7878\pm0.0584}&\bestcell{0.8683\pm0.0511} \\
ConvNeXt-Tiny&\secondcell{0.7635\pm0.0446}&\secondcell{0.7480\pm0.0270}&\secondcell{0.8668\pm0.0223} \\
ViT-Small&0.7594 \(\pm\) 0.0402&0.7476 \(\pm\) 0.0330&0.8577 \(\pm\) 0.0251 \\
\detailend\end{table}

\subsection{HMC: Sleep staging}
HMC evaluates 5-stage sleep classification from polysomnography \citep{alvarez2022hmc}. Each local epoch contains 4 channels and 6,000 time samples. The split yields 91,248 training, 22,124 validation, and 23,871 test epochs (137,243 in total); evaluation uses balanced accuracy, Cohen's $\kappa$, and weighted F1.
HMC follows the \reve{} benchmark preprocessing and partition, itself adapted
from NeuroLM: the 151 recordings are sorted by filename and assigned 100/25/26
to train, validation, and test, yielding 4-channel, 30-second PSG epochs.
The local recipe uses $P=16$ temporal folding.
Published rows are transcribed from \reve{}'s sleep-staging table, which uses
the same held-out recordings; \cbramod{} does not report this corpus.
Table~\ref{tab:detail-hmc} reports the complete comparison.
\begin{table}[H]\centering\scriptsize\setlength{\tabcolsep}{3pt}\caption{HMC sleep-staging results.}\label{tab:detail-hmc}
\detailhead{BA}{Cohen's $\kappa$}{F1}
\multicolumn{4}{@{}l}{\textit{Supervised EEG models}} \\
SPaRCNet&0.4756 \(\pm\) 0.1109&0.3147 \(\pm\) 0.1315&0.4108 \(\pm\) 0.1310 \\
ContraWR&0.4242 \(\pm\) 0.0541&0.2340 \(\pm\) 0.0554&0.2987 \(\pm\) 0.0288 \\
CNN-Transformer&0.6573 \(\pm\) 0.0141&0.5961 \(\pm\) 0.0105&0.6896 \(\pm\) 0.0065 \\
FFCL&0.4427 \(\pm\) 0.0702&0.2542 \(\pm\) 0.0654&0.2902 \(\pm\) 0.0485 \\
ST-Transformer&0.2559 \(\pm\) 0.0141&0.0503 \(\pm\) 0.0183&0.1428 \(\pm\) 0.0122 \\
\midrule
\multicolumn{4}{@{}l}{\textit{EEG foundation models}} \\
\biot{}&0.6862 \(\pm\) 0.0041&0.6295 \(\pm\) 0.0113&0.7091 \(\pm\) 0.0147 \\
\labram{}-Base&0.7286 \(\pm\) 0.0101&0.6812 \(\pm\) 0.0073&0.7554 \(\pm\) 0.0024 \\
\reve{}-Base&0.7401 \(\pm\) 0.0075&0.6982 \(\pm\) 0.0078&0.7638 \(\pm\) 0.0074 \\
\midrule
\multicolumn{4}{@{}l}{\textit{Vision models}} \\
EfficientNet-B0&\bestcell{0.7539\pm0.0058}&\secondcell{0.7009\pm0.0059}&\secondcell{0.7651\pm0.0037} \\
ConvNeXt-Tiny&\secondcell{0.7536\pm0.0022}&\bestcell{0.7055\pm0.0028}&\bestcell{0.7691\pm0.0019} \\
ViT-Small&0.7452 \(\pm\) 0.0035&0.6982 \(\pm\) 0.0030&0.7631 \(\pm\) 0.0021 \\
\detailend\end{table}

\section{Foundation-model reruns: matched pipeline and published protocols}
\label{app:foundation-rerun}

To provide a more comprehensive comparison with EEG foundation models, we
report two additional evaluations under separate protocols. Dataset--method
pairs without a completed result are marked \texttt{--}.

\subsection{Matched-pipeline evaluation with inherited foundation-model components}
\label{app:foundation-matched}

We use the officially released CBraMod and REVE-Base pretrained weights together
with their corresponding preprocessing and input-construction conventions,
and train the models within our downstream evaluation framework. Dataset
partitions, seed sets, metrics, checkpoint selection, and final test evaluation
follow the matched pipeline. We tune the learning rates, schedules,
EMA decay, and other optimization settings for each model and dataset to
promote stable convergence.
The resulting comparison is reported in Table~\ref{tab:foundation-reruns}.

\begin{table*}[tbp]
\centering\scriptsize
\caption{Matched-pipeline evaluation of CBraMod, REVE-Base, and vision backbones across 12 EEG datasets. The table uses the released foundation-model weights and corresponding preprocessing conventions with the matched downstream evaluation protocol.}
\label{tab:foundation-reruns}
\begin{tabular}{@{}llccc@{}}
\toprule
\textbf{Dataset} & \textbf{Method} & \textbf{BA} & \textbf{Selection metric} & \textbf{Secondary metric} \\
\midrule
CHB-MIT & CBraMod (matched) & 0.7334 \(\pm 0.0489\) & 0.4008 \(\pm 0.0501\) & 0.8859 \(\pm 0.0171\) \\
CHB-MIT & REVE-Base (matched) & 0.7001 \(\pm 0.0180\) & 0.4426 \(\pm 0.0138\) & 0.8891 \(\pm 0.0067\) \\
CHB-MIT & EfficientNet-B0 & 0.6796 \(\pm 0.0218\) & 0.4297 \(\pm 0.0127\) & 0.8860 \(\pm 0.0136\) \\
CHB-MIT & ConvNeXt-Tiny & \textbf{0.7705 \(\pm 0.0196\)} & 0.4940 \(\pm 0.0089\) & \textbf{0.9189 \(\pm 0.0080\)} \\
CHB-MIT & ViT-Small & 0.7243 \(\pm 0.0257\) & \textbf{0.4987 \(\pm 0.0086\)} & 0.9161 \(\pm 0.0087\) \\
\midrule
TUAB & CBraMod (matched) & 0.8114 \(\pm 0.0021\) & 0.8944 \(\pm 0.0045\) & 0.8875 \(\pm 0.0046\) \\
TUAB & REVE-Base (matched) & 0.8236 \(\pm 0.0045\) & 0.8913 \(\pm 0.0048\) & 0.8954 \(\pm 0.0031\) \\
TUAB & EfficientNet-B0 & \textbf{0.8244 \(\pm 0.0068\)} & \textbf{0.9053 \(\pm 0.0021\)} & \textbf{0.8991 \(\pm 0.0029\)} \\
TUAB & ConvNeXt-Tiny & 0.8237 \(\pm 0.0043\) & 0.9043 \(\pm 0.0040\) & 0.8973 \(\pm 0.0037\) \\
TUAB & ViT-Small & 0.8201 \(\pm 0.0026\) & 0.9051 \(\pm 0.0016\) & 0.8962 \(\pm 0.0025\) \\
\midrule
TUEV & CBraMod (matched) & 0.6014 \(\pm 0.0322\) & 0.6296 \(\pm 0.0361\) & 0.8066 \(\pm 0.0178\) \\
TUEV & REVE-Base (matched) & 0.6723 \(\pm 0.0106\) & 0.7145 \(\pm 0.0174\) & 0.8502 \(\pm 0.0087\) \\
TUEV & EfficientNet-B0 & 0.6330 \(\pm 0.0158\) & 0.7307 \(\pm 0.0136\) & 0.8536 \(\pm 0.0059\) \\
TUEV & ConvNeXt-Tiny & \textbf{0.7279 \(\pm 0.0104\)} & \textbf{0.7665 \(\pm 0.0110\)} & \textbf{0.8755 \(\pm 0.0053\)} \\
TUEV & ViT-Small & 0.7176 \(\pm 0.0093\) & 0.7552 \(\pm 0.0139\) & 0.8710 \(\pm 0.0069\) \\
\midrule
ISRUC & CBraMod (matched) & 0.7661 \(\pm 0.0044\) & 0.7397 \(\pm 0.0055\) & 0.7946 \(\pm 0.0053\) \\
ISRUC & REVE-Base (matched) & 0.8030 \(\pm 0.0040\) & 0.7785 \(\pm 0.0050\) & 0.8257 \(\pm 0.0040\) \\
ISRUC & EfficientNet-B0 & 0.8018 \(\pm 0.0021\) & 0.7699 \(\pm 0.0009\) & 0.8187 \(\pm 0.0007\) \\
ISRUC & ConvNeXt-Tiny & 0.8092 \(\pm 0.0021\) & 0.7853 \(\pm 0.0015\) & 0.8323 \(\pm 0.0017\) \\
ISRUC & ViT-Small & \textbf{0.8140 \(\pm 0.0026\)} & \textbf{0.7866 \(\pm 0.0029\)} & \textbf{0.8347 \(\pm 0.0022\)} \\
\midrule
HMC & CBraMod (matched) & 0.7299 \(\pm 0.0033\) & 0.6767 \(\pm 0.0027\) & 0.7476 \(\pm 0.0025\) \\
HMC & REVE-Base (matched) & 0.7344 \(\pm 0.0053\) & 0.6822 \(\pm 0.0059\) & 0.7493 \(\pm 0.0042\) \\
HMC & EfficientNet-B0 & \textbf{0.7539 \(\pm 0.0058\)} & 0.7009 \(\pm 0.0059\) & 0.7651 \(\pm 0.0037\) \\
HMC & ConvNeXt-Tiny & 0.7536 \(\pm 0.0022\) & \textbf{0.7055 \(\pm 0.0028\)} & \textbf{0.7691 \(\pm 0.0019\)} \\
HMC & ViT-Small & 0.7452 \(\pm 0.0035\) & 0.6982 \(\pm 0.0030\) & 0.7631 \(\pm 0.0021\) \\
\midrule
FACED & CBraMod (matched) & 0.5553 \(\pm 0.0045\) & 0.4971 \(\pm 0.0052\) & 0.5568 \(\pm 0.0046\) \\
FACED & REVE-Base (matched) & 0.5064 \(\pm 0.0291\) & 0.4434 \(\pm 0.0322\) & 0.5074 \(\pm 0.0281\) \\
FACED & EfficientNet-B0 & 0.5494 \(\pm 0.0106\) & 0.4941 \(\pm 0.0115\) & 0.5573 \(\pm 0.0092\) \\
FACED & ConvNeXt-Tiny & \textbf{0.6491 \(\pm 0.0179\)} & \textbf{0.6038 \(\pm 0.0199\)} & \textbf{0.6504 \(\pm 0.0174\)} \\
FACED & ViT-Small & 0.5474 \(\pm 0.0124\) & 0.4878 \(\pm 0.0141\) & 0.5458 \(\pm 0.0122\) \\
\midrule
SEED-V & CBraMod (matched) & 0.3809 \(\pm 0.0043\) & 0.2302 \(\pm 0.0051\) & 0.3884 \(\pm 0.0040\) \\
SEED-V & REVE-Base (matched) & \textbf{0.4133 \(\pm 0.0070\)} & \textbf{0.2672 \(\pm 0.0086\)} & \textbf{0.4199 \(\pm 0.0072\)} \\
SEED-V & EfficientNet-B0 & 0.3823 \(\pm 0.0097\) & 0.2258 \(\pm 0.0129\) & 0.3825 \(\pm 0.0108\) \\
SEED-V & ConvNeXt-Tiny & 0.3804 \(\pm 0.0050\) & 0.2304 \(\pm 0.0068\) & 0.3901 \(\pm 0.0052\) \\
SEED-V & ViT-Small & 0.3917 \(\pm 0.0036\) & 0.2424 \(\pm 0.0041\) & 0.3999 \(\pm 0.0031\) \\
\midrule
PhysioNet-MI & CBraMod (matched) & 0.6257 \(\pm 0.0022\) & 0.5009 \(\pm 0.0029\) & 0.6256 \(\pm 0.0024\) \\
PhysioNet-MI & REVE-Base (matched) & \textbf{0.6897 \(\pm 0.0068\)} & \textbf{0.5863 \(\pm 0.0091\)} & \textbf{0.6908 \(\pm 0.0076\)} \\
PhysioNet-MI & EfficientNet-B0 & 0.6528 \(\pm 0.0095\) & 0.5370 \(\pm 0.0126\) & 0.6518 \(\pm 0.0090\) \\
PhysioNet-MI & ConvNeXt-Tiny & 0.6545 \(\pm 0.0025\) & 0.5393 \(\pm 0.0033\) & 0.6551 \(\pm 0.0026\) \\
PhysioNet-MI & ViT-Small & 0.6357 \(\pm 0.0037\) & 0.5143 \(\pm 0.0050\) & 0.6369 \(\pm 0.0038\) \\
\midrule
SHU-MI & CBraMod (matched) & 0.6301 \(\pm 0.0018\) & \textbf{0.7090 \(\pm 0.0055\)} & 0.6988 \(\pm 0.0055\) \\
SHU-MI & REVE-Base (matched) & 0.6292 \(\pm 0.0268\) & 0.7011 \(\pm 0.0466\) & \textbf{0.7025 \(\pm 0.0393\)} \\
SHU-MI & EfficientNet-B0 & 0.6213 \(\pm 0.0069\) & 0.6898 \(\pm 0.0111\) & 0.6880 \(\pm 0.0095\) \\
SHU-MI & ConvNeXt-Tiny & \textbf{0.6315 \(\pm 0.0069\)} & 0.6886 \(\pm 0.0135\) & 0.6976 \(\pm 0.0079\) \\
SHU-MI & ViT-Small & 0.6261 \(\pm 0.0137\) & 0.7078 \(\pm 0.0126\) & 0.7016 \(\pm 0.0220\) \\
\midrule
BCIC2020-3 & CBraMod (matched) & 0.5917 \(\pm 0.0130\) & 0.4897 \(\pm 0.0162\) & 0.5912 \(\pm 0.0130\) \\
BCIC2020-3 & REVE-Base (matched) & 0.6157 \(\pm 0.0536\) & 0.5197 \(\pm 0.0670\) & 0.6156 \(\pm 0.0535\) \\
BCIC2020-3 & EfficientNet-B0 & \textbf{0.6592 \(\pm 0.0102\)} & \textbf{0.5740 \(\pm 0.0127\)} & \textbf{0.6594 \(\pm 0.0104\)} \\
BCIC2020-3 & ConvNeXt-Tiny & 0.6219 \(\pm 0.0047\) & 0.5273 \(\pm 0.0058\) & 0.6221 \(\pm 0.0047\) \\
BCIC2020-3 & ViT-Small & 0.6541 \(\pm 0.0122\) & 0.5677 \(\pm 0.0152\) & 0.6541 \(\pm 0.0122\) \\
\midrule
Mumtaz2016 & CBraMod (matched) & 0.8843 \(\pm 0.0065\) & 0.9603 \(\pm 0.0073\) & 0.9583 \(\pm 0.0071\) \\
Mumtaz2016 & REVE-Base (matched) & 0.9049 \(\pm 0.0036\) & 0.9862 \(\pm 0.0056\) & 0.9830 \(\pm 0.0070\) \\
Mumtaz2016 & EfficientNet-B0 & \textbf{0.9208 \(\pm 0.0099\)} & 0.9807 \(\pm 0.0115\) & 0.9768 \(\pm 0.0214\) \\
Mumtaz2016 & ConvNeXt-Tiny & 0.9089 \(\pm 0.0063\) & \textbf{0.9874 \(\pm 0.0076\)} & 0.9841 \(\pm 0.0115\) \\
Mumtaz2016 & ViT-Small & 0.9062 \(\pm 0.0109\) & 0.9871 \(\pm 0.0030\) & \textbf{0.9855 \(\pm 0.0038\)} \\
\midrule
MentalArithmetic & CBraMod (matched) & 0.7156 \(\pm 0.0525\) & 0.5887 \(\pm 0.0502\) & 0.8392 \(\pm 0.0371\) \\
MentalArithmetic & REVE-Base (matched) & 0.6726 \(\pm 0.0316\) & 0.6181 \(\pm 0.0553\) & 0.7188 \(\pm 0.0808\) \\
MentalArithmetic & EfficientNet-B0 & 0.7507 \(\pm 0.0777\) & \textbf{0.7878 \(\pm 0.0584\)} & \textbf{0.8683 \(\pm 0.0511\)} \\
MentalArithmetic & ConvNeXt-Tiny & \textbf{0.7635 \(\pm 0.0446\)} & 0.7480 \(\pm 0.0270\) & 0.8668 \(\pm 0.0223\) \\
MentalArithmetic & ViT-Small & 0.7594 \(\pm 0.0402\) & 0.7476 \(\pm 0.0330\) & 0.8577 \(\pm 0.0251\) \\
\bottomrule
\end{tabular}
\tablenote{The secondary metric is ROC-AUC for binary tasks and weighted F1 for multiclass tasks. Bold is assigned independently within each dataset and metric across the five methods under the matched pipeline.}\end{table*}

Under this matched-pipeline evaluation, ConvNeXt-Tiny has a higher mean BA
than REVE-Base on 10 of 12 datasets and a higher mean selection metric on 9 of
12. REVE-Base remains stronger on PhysioNet-MI, SEED-V, and SHU-MI for the
selection metric.

\subsection{Published-protocol reproductions}
\label{app:foundation-official}

We also report reproductions using the models' released code and their
corresponding published protocols. CBraMod has results for
CHB-MIT, TUAB, TUEV, ISRUC, FACED, SEED-V, SHU-MI, PhysioNet-MI,
BCIC2020-3, Mumtaz2016, and MentalArithmetic. REVE-Base has results for
ISRUC, FACED, HMC, PhysioNet-MI, BCIC2020-3, Mumtaz2016, and
MentalArithmetic.
The available results are reported in Table~\ref{tab:official-reproductions}.

\begin{table*}[tbp]
\centering\scriptsize
\caption{Released-code reproductions under published protocols (available aggregate results).}
\label{tab:official-reproductions}
\begin{tabular}{@{}llccc@{}}
\toprule
\textbf{Dataset} & \textbf{Method} & \textbf{BA} & \textbf{PR-AUC / $\kappa$} & \textbf{ROC-AUC / F1} \\
\midrule
CHB-MIT & CBraMod (official) & 0.6313 $\pm$ 0.0784 & 0.3725 $\pm$ 0.0857 & 0.8863 $\pm$ 0.0211 \\
CHB-MIT & REVE-Base (official) & -- & -- & -- \\
\midrule
TUAB & CBraMod (official) & 0.7975 $\pm$ 0.0100 & 0.8768 $\pm$ 0.0052 & 0.8687 $\pm$ 0.0092 \\
TUAB & REVE-Base (official) & -- & -- & -- \\
\midrule
TUEV & CBraMod (official) & 0.6430 $\pm$ 0.0087 & 0.6388 $\pm$ 0.0208 & 0.8114 $\pm$ 0.0072 \\
TUEV & REVE-Base (official) & -- & -- & -- \\
\midrule
ISRUC & CBraMod (official) & 0.7718 $\pm$ 0.0023 & 0.7419 $\pm$ 0.0065 & 0.7988 $\pm$ 0.0040 \\
ISRUC & REVE-Base (official) & 0.7775 $\pm$ 0.0128 & 0.7409 $\pm$ 0.0104 & 0.7911 $\pm$ 0.0160 \\
\midrule
FACED & CBraMod (official) & 0.5698 $\pm$ 0.0118 & 0.5137 $\pm$ 0.0135 & 0.5744 $\pm$ 0.0112 \\
FACED & REVE-Base (official) & 0.5825 $\pm$ 0.0104 & 0.5265 $\pm$ 0.0121 & 0.5809 $\pm$ 0.0101 \\
\midrule
HMC & CBraMod (official) & -- & -- & -- \\
HMC & REVE-Base (official) & 0.7294 $\pm$ 0.0089 & 0.6765 $\pm$ 0.0120 & 0.7424 $\pm$ 0.0094 \\
\midrule
SEED-V & CBraMod (official) & 0.3966 $\pm$ 0.0049 & 0.2527 $\pm$ 0.0061 & 0.4060 $\pm$ 0.0044 \\
SEED-V & REVE-Base (official) & -- & -- & -- \\
\midrule
SHU-MI & CBraMod (official) & 0.6207 $\pm$ 0.0099 & 0.6961 $\pm$ 0.0113 & 0.6863 $\pm$ 0.0130 \\
SHU-MI & REVE-Base (official) & -- & -- & -- \\
\midrule
PhysioNet-MI & CBraMod (official) & 0.6316 $\pm$ 0.0070 & 0.5088 $\pm$ 0.0093 & 0.6329 $\pm$ 0.0071 \\
PhysioNet-MI & REVE-Base (official) & 0.6225 $\pm$ 0.0148 & 0.4967 $\pm$ 0.0198 & 0.6211 $\pm$ 0.0167 \\
\midrule
BCIC2020-3 & CBraMod (official) & 0.6187 $\pm$ 0.0183 & 0.5233 $\pm$ 0.0228 & 0.6185 $\pm$ 0.0180 \\
BCIC2020-3 & REVE-Base (official) & 0.5549 $\pm$ 0.0062 & 0.4437 $\pm$ 0.0078 & 0.5548 $\pm$ 0.0063 \\
\midrule
Mumtaz2016 & CBraMod (official) & 0.9109 $\pm$ 0.0258 & 0.9824 $\pm$ 0.0076 & 0.9817 $\pm$ 0.0078 \\
Mumtaz2016 & REVE-Base (official) & 0.9110 $\pm$ 0.0148 & 0.9911 $\pm$ 0.0070 & 0.9897 $\pm$ 0.0083 \\
\midrule
MentalArithmetic & CBraMod (official, avgpool) & 0.7083 $\pm$ 0.0487 & 0.6522 $\pm$ 0.0329 & 0.8207 $\pm$ 0.0348 \\
MentalArithmetic & REVE-Base (official) & 0.7137 $\pm$ 0.0727 & 0.7454 $\pm$ 0.0466 & 0.8725 $\pm$ 0.0257 \\
\bottomrule
\end{tabular}
\tablenote{Values are aggregate results obtained with each model's released code under its published evaluation protocol. Binary tasks report PR-AUC and ROC-AUC; multiclass tasks report $\kappa$ and weighted F1. The CBraMod TUAB/TUEV rows follow their published preprocessing convention. REVE has no corresponding result for TUAB/TUEV; HMC follows its published preprocessing convention. -- denotes unavailable results. This table uses a different protocol from the matched pipeline above.}
\end{table*}

\section{Ablation studies}
\label{app:ablations}
This section follows the four control families introduced in
Section~\ref{sec:experiments}. Matched initialization compares each pretrained
backbone with the same architecture from random initialization. Linear probing
updates only a prediction head. The input-interface controls
contain two comparisons: fixed-geometry layout control replaces temporal folding
with a contiguous reshape, and adapted frontend comparison evaluates EEGiT-style
and EEGViT-style interfaces under the shared ViT-Small pipeline. Fold-factor
sensitivity evaluates alternative values of $P$.

Matched initialization improves the selection metric in 33 of the 36
dataset--backbone comparisons and balanced accuracy in 32. Fixed-geometry
layout favors folding in all 27 selection-metric cases and in 24 of 27
balanced-accuracy cases. In the ablation tables, $\Delta$ compares the first
condition with the second in percentage points, and F1 denotes weighted F1.

\subsection{Matched initialization ablation}\label{app:pretraining-full-generated}\label{app:complete-ablations}

\begin{table}[tbp]\centering\scriptsize\setlength{\tabcolsep}{3pt}\caption{EfficientNet-B0 matched-initialization ablation.}\label{tab:app-init-effnet}\begin{tabular}{@{}l l c c c@{}}\toprule Dataset & Metric & Pretrained & Random & $\Delta$ \\ \midrule
\multirow{3}{*}{CHB-MIT} & BA & 0.6796 \(\pm\) 0.0218 & 0.7311 \(\pm\) 0.0301 & -5.15 \\
 & PR-AUC & 0.4297 \(\pm\) 0.0127 & 0.3502 \(\pm\) 0.0846 & +7.95 \\
 & ROC-AUC & 0.8860 \(\pm\) 0.0136 & 0.8782 \(\pm\) 0.0321 & +0.78 \\
\cmidrule(lr){1-5}
\multirow{3}{*}{TUAB} & BA & 0.8244 \(\pm\) 0.0068 & 0.8275 \(\pm\) 0.0022 & -0.32 \\
 & PR-AUC & 0.9053 \(\pm\) 0.0021 & 0.9146 \(\pm\) 0.0024 & -0.93 \\
 & ROC-AUC & 0.8991 \(\pm\) 0.0029 & 0.9097 \(\pm\) 0.0031 & -1.06 \\
\cmidrule(lr){1-5}
\multirow{3}{*}{TUEV} & BA & 0.6330 \(\pm\) 0.0158 & 0.4909 \(\pm\) 0.0155 & +14.21 \\
 & $\kappa$ & 0.7307 \(\pm\) 0.0136 & 0.5817 \(\pm\) 0.0117 & +14.91 \\
 & F1 & 0.8536 \(\pm\) 0.0059 & 0.7818 \(\pm\) 0.0055 & +7.18 \\
\cmidrule(lr){1-5}
\multirow{3}{*}{ISRUC} & BA & 0.8018 \(\pm\) 0.0021 & 0.7984 \(\pm\) 0.0023 & +0.34 \\
 & $\kappa$ & 0.7699 \(\pm\) 0.0009 & 0.7733 \(\pm\) 0.0025 & -0.34 \\
 & F1 & 0.8187 \(\pm\) 0.0007 & 0.8237 \(\pm\) 0.0019 & -0.50 \\
\cmidrule(lr){1-5}
\multirow{3}{*}{HMC} & BA & 0.7539 \(\pm\) 0.0058 & 0.7414 \(\pm\) 0.0025 & +1.25 \\
 & $\kappa$ & 0.7009 \(\pm\) 0.0059 & 0.6942 \(\pm\) 0.0025 & +0.68 \\
 & F1 & 0.7651 \(\pm\) 0.0037 & 0.7609 \(\pm\) 0.0023 & +0.42 \\
\cmidrule(lr){1-5}
\multirow{3}{*}{FACED} & BA & 0.5494 \(\pm\) 0.0106 & 0.2891 \(\pm\) 0.0480 & +26.02 \\
 & $\kappa$ & 0.4941 \(\pm\) 0.0115 & 0.2016 \(\pm\) 0.0546 & +29.25 \\
 & F1 & 0.5573 \(\pm\) 0.0092 & 0.2900 \(\pm\) 0.0498 & +26.74 \\
\cmidrule(lr){1-5}
\multirow{3}{*}{SEED-V} & BA & 0.3823 \(\pm\) 0.0097 & 0.3794 \(\pm\) 0.0043 & +0.29 \\
 & $\kappa$ & 0.2258 \(\pm\) 0.0129 & 0.2268 \(\pm\) 0.0053 & -0.10 \\
 & F1 & 0.3825 \(\pm\) 0.0108 & 0.3861 \(\pm\) 0.0040 & -0.35 \\
\cmidrule(lr){1-5}
\multirow{3}{*}{PhysioNet-MI} & BA & 0.6528 \(\pm\) 0.0095 & 0.5602 \(\pm\) 0.0296 & +9.25 \\
 & $\kappa$ & 0.5370 \(\pm\) 0.0126 & 0.4134 \(\pm\) 0.0396 & +12.36 \\
 & F1 & 0.6518 \(\pm\) 0.0090 & 0.5646 \(\pm\) 0.0349 & +8.72 \\
\cmidrule(lr){1-5}
\multirow{3}{*}{SHU-MI} & BA & 0.6213 \(\pm\) 0.0069 & 0.4991 \(\pm\) 0.0018 & +12.22 \\
 & PR-AUC & 0.6898 \(\pm\) 0.0111 & 0.5055 \(\pm\) 0.0082 & +18.43 \\
 & ROC-AUC & 0.6880 \(\pm\) 0.0095 & 0.4968 \(\pm\) 0.0066 & +19.12 \\
\cmidrule(lr){1-5}
\multirow{3}{*}{BCIC2020-3} & BA & 0.6592 \(\pm\) 0.0102 & 0.3472 \(\pm\) 0.0756 & +31.20 \\
 & $\kappa$ & 0.5740 \(\pm\) 0.0127 & 0.1840 \(\pm\) 0.0945 & +39.00 \\
 & F1 & 0.6594 \(\pm\) 0.0104 & 0.3205 \(\pm\) 0.1235 & +33.89 \\
\cmidrule(lr){1-5}
\multirow{3}{*}{Mumtaz2016} & BA & 0.9208 \(\pm\) 0.0099 & 0.9270 \(\pm\) 0.0074 & -0.62 \\
 & PR-AUC & 0.9807 \(\pm\) 0.0115 & 0.9726 \(\pm\) 0.0029 & +0.80 \\
 & ROC-AUC & 0.9768 \(\pm\) 0.0214 & 0.9785 \(\pm\) 0.0039 & -0.17 \\
\cmidrule(lr){1-5}
\multirow{3}{*}{MentalArithmetic} & BA & 0.7507 \(\pm\) 0.0777 & 0.4997 \(\pm\) 0.0010 & +25.10 \\
 & PR-AUC & 0.7878 \(\pm\) 0.0584 & 0.2860 \(\pm\) 0.0689 & +50.17 \\
 & ROC-AUC & 0.8683 \(\pm\) 0.0511 & 0.5094 \(\pm\) 0.0521 & +35.88 \\
\bottomrule\end{tabular}
\tablenote{$\Delta$ is the paired difference between the seed-matched means (pretrained minus random); the initialization tables use ten MentalArithmetic seeds and five seeds for other datasets, reported in percentage points.}
\end{table}

Negative entries occur in 11 of the 108 metric comparisons, all but one for
EfficientNet-B0: balanced accuracy on CHB-MIT, all three metrics on TUAB,
$\kappa$ and F1 on ISRUC and SEED-V, and balanced accuracy and ROC-AUC on
Mumtaz2016. The remaining entry is ViT-Small balanced accuracy on Mumtaz2016.
EfficientNet-B0 on TUAB is therefore the only comparison in which random
initialization is better on all three metrics. The largest selection-metric
gains appear on MentalArithmetic, FACED, and BCIC2020-3 (22--50 percentage
points), followed by TUEV (14.91--27.89 points across the three backbones),
SEED-V for ViT-Small (17.44), and PhysioNet-MI for ConvNeXt-Tiny (16.20).
Among positive selection-metric gains, the smallest occur on TUAB (0.59 for
ConvNeXt-Tiny and 0.81 for ViT-Small), on Mumtaz2016 (0.80 for
EfficientNet-B0, 1.39 for ConvNeXt-Tiny, and 1.26 for ViT-Small), and on HMC
for EfficientNet-B0 (0.68). Averaged over the 12 datasets, the
balanced-accuracy gain is 14.18 points for ConvNeXt-Tiny, 10.48 for ViT-Small,
and 9.49 for EfficientNet-B0, computed from the displayed table means. The two
DINOv3-initialized backbones therefore have larger mean gains, although
initialization source and architecture are not varied independently. The
direction of the effect is shared across backbones on most tasks, while its
magnitude varies by task and backbone. Overall, the result supports
transferable visual initialization across heterogeneous EEG tasks.

\subsection{Frozen transfer and linear probing}
\label{app:linear-probe}

For the frozen-transfer control, all backbone parameters are frozen and only
the dataset-specific linear prediction head is optimized. We evaluate
ConvNeXt-Tiny and ViT-Small across the same downstream datasets and the standard five-seed
protocol, with ten seeds for all MentalArithmetic results. EfficientNet-B0 is excluded
from this control because its batch-normalization layers introduce an
additional choice about whether running statistics are updated or frozen;
we omit it to keep the frozen-transfer comparison consistent across models.
Table~\ref{tab:linear-probe-ba-context} reports balanced accuracy for all 12
datasets together with the published non-pooling probe references.

Both probes exceed the published REVE probe on TUEV and HMC, and ConvNeXt-Tiny
also does so on MentalArithmetic, but their ranking remains task-dependent. ConvNeXt-Tiny is the stronger of the
two visual probes on CHB-MIT, TUAB, ISRUC, PhysioNet-MI, SHU-MI, and
MentalArithmetic, whereas ViT-Small is stronger on TUEV, HMC, FACED, SEED-V,
BCIC2020-3, and Mumtaz2016. The CBraMod TUAB probe reference (0.500) is at
chance and is therefore not an informative comparison. Both probes remain below the published REVE-Base reference on TUAB, ISRUC,
FACED, PhysioNet-MI, and BCIC2020-3. Updating the encoder is important for
the strongest cross-task performance.

\subsection{Fixed-geometry layout control}\label{app:fold-reshape}
SEED-V, PhysioNet-MI, and BCIC2020-3 use $P=1$, for which both layouts
coincide, and are therefore omitted. This control keeps the backbone, initialization, output dimensions, optimization
recipe, data split, checkpoint selection, and the standard five-seed protocol, with ten seeds for MentalArithmetic. Only the
mapping of samples to rows and columns changes: temporal folding uses
$X[c,wP+p]$, whereas the contiguous control groups consecutive chunks. Thus
both inputs contain exactly the same values, and $\Delta$ is temporal-folding
performance minus contiguous-reshape performance in percentage points. The full
results are grouped by backbone in Tables~\ref{tab:app-layout-effnet},
\ref{tab:app-layout-convnext}, and~\ref{tab:app-layout-vit}.

The folding control favors phase-interleaved ordering on the selection metric,
with the largest gains on FACED and MentalArithmetic. On Mumtaz2016, contiguous reshape has higher BA for ConvNeXt-Tiny and
ViT-Small, whereas folding has higher PR-AUC and ROC-AUC for all three backbones.
Both operators retain the same samples, so the comparison isolates sample
ordering. Its effects remain metric- and backbone-dependent.
\subsection{Adapted frontend comparison}
\label{app:interface-controls}
\begin{table}[tbp]\centering\scriptsize\setlength{\tabcolsep}{3pt}\caption{ConvNeXt-Tiny matched-initialization ablation.}\label{tab:app-init-convnext}\begin{tabular}{@{}l l c c c@{}}\toprule Dataset & Metric & Pretrained & Random & $\Delta$ \\ \midrule
\multirow{3}{*}{CHB-MIT} & BA & 0.7705 \(\pm\) 0.0196 & 0.7104 \(\pm\) 0.0278 & +6.00 \\
 & PR-AUC & 0.4940 \(\pm\) 0.0089 & 0.3701 \(\pm\) 0.0304 & +12.39 \\
 & ROC-AUC & 0.9189 \(\pm\) 0.0080 & 0.8697 \(\pm\) 0.0168 & +4.92 \\
\cmidrule(lr){1-5}
\multirow{3}{*}{TUAB} & BA & 0.8237 \(\pm\) 0.0043 & 0.8180 \(\pm\) 0.0041 & +0.57 \\
 & PR-AUC & 0.9043 \(\pm\) 0.0040 & 0.8984 \(\pm\) 0.0029 & +0.59 \\
 & ROC-AUC & 0.8973 \(\pm\) 0.0037 & 0.8950 \(\pm\) 0.0027 & +0.23 \\
\cmidrule(lr){1-5}
\multirow{3}{*}{TUEV} & BA & 0.7279 \(\pm\) 0.0104 & 0.4124 \(\pm\) 0.0105 & +31.56 \\
 & $\kappa$ & 0.7665 \(\pm\) 0.0110 & 0.4876 \(\pm\) 0.0095 & +27.89 \\
 & F1 & 0.8755 \(\pm\) 0.0053 & 0.7349 \(\pm\) 0.0037 & +14.05 \\
\cmidrule(lr){1-5}
\multirow{3}{*}{ISRUC} & BA & 0.8092 \(\pm\) 0.0021 & 0.6746 \(\pm\) 0.0251 & +13.46 \\
 & $\kappa$ & 0.7853 \(\pm\) 0.0015 & 0.6362 \(\pm\) 0.0283 & +14.91 \\
 & F1 & 0.8323 \(\pm\) 0.0017 & 0.7059 \(\pm\) 0.0236 & +12.64 \\
\cmidrule(lr){1-5}
\multirow{3}{*}{HMC} & BA & 0.7536 \(\pm\) 0.0022 & 0.7089 \(\pm\) 0.0015 & +4.47 \\
 & $\kappa$ & 0.7055 \(\pm\) 0.0028 & 0.6528 \(\pm\) 0.0022 & +5.27 \\
 & F1 & 0.7691 \(\pm\) 0.0019 & 0.7284 \(\pm\) 0.0018 & +4.07 \\
\cmidrule(lr){1-5}
\multirow{3}{*}{FACED} & BA & 0.6491 \(\pm\) 0.0179 & 0.3268 \(\pm\) 0.0066 & +32.24 \\
 & $\kappa$ & 0.6038 \(\pm\) 0.0199 & 0.2408 \(\pm\) 0.0071 & +36.30 \\
 & F1 & 0.6504 \(\pm\) 0.0174 & 0.3278 \(\pm\) 0.0063 & +32.26 \\
\cmidrule(lr){1-5}
\multirow{3}{*}{SEED-V} & BA & 0.3804 \(\pm\) 0.0050 & 0.3373 \(\pm\) 0.0426 & +4.30 \\
 & $\kappa$ & 0.2304 \(\pm\) 0.0068 & 0.1781 \(\pm\) 0.0554 & +5.23 \\
 & F1 & 0.3901 \(\pm\) 0.0052 & 0.3479 \(\pm\) 0.0460 & +4.22 \\
\cmidrule(lr){1-5}
\multirow{3}{*}{PhysioNet-MI} & BA & 0.6545 \(\pm\) 0.0025 & 0.5330 \(\pm\) 0.0066 & +12.14 \\
 & $\kappa$ & 0.5393 \(\pm\) 0.0033 & 0.3773 \(\pm\) 0.0088 & +16.20 \\
 & F1 & 0.6551 \(\pm\) 0.0026 & 0.5312 \(\pm\) 0.0068 & +12.39 \\
\cmidrule(lr){1-5}
\multirow{3}{*}{SHU-MI} & BA & 0.6315 \(\pm\) 0.0069 & 0.6185 \(\pm\) 0.0024 & +1.31 \\
 & PR-AUC & 0.6886 \(\pm\) 0.0135 & 0.6612 \(\pm\) 0.0027 & +2.74 \\
 & ROC-AUC & 0.6976 \(\pm\) 0.0079 & 0.6723 \(\pm\) 0.0044 & +2.53 \\
\cmidrule(lr){1-5}
\multirow{3}{*}{BCIC2020-3} & BA & 0.6219 \(\pm\) 0.0047 & 0.2595 \(\pm\) 0.0060 & +36.24 \\
 & $\kappa$ & 0.5273 \(\pm\) 0.0058 & 0.0743 \(\pm\) 0.0075 & +45.30 \\
 & F1 & 0.6221 \(\pm\) 0.0047 & 0.2587 \(\pm\) 0.0058 & +36.35 \\
\cmidrule(lr){1-5}
\multirow{3}{*}{Mumtaz2016} & BA & 0.9089 \(\pm\) 0.0063 & 0.8946 \(\pm\) 0.0047 & +1.43 \\
 & PR-AUC & 0.9874 \(\pm\) 0.0076 & 0.9734 \(\pm\) 0.0036 & +1.39 \\
 & ROC-AUC & 0.9841 \(\pm\) 0.0115 & 0.9695 \(\pm\) 0.0051 & +1.45 \\
\cmidrule(lr){1-5}
\multirow{3}{*}{MentalArithmetic} & BA & 0.7635 \(\pm\) 0.0446 & 0.4990 \(\pm\) 0.0307 & +26.46 \\
 & PR-AUC & 0.7480 \(\pm\) 0.0270 & 0.2658 \(\pm\) 0.0228 & +48.22 \\
 & ROC-AUC & 0.8668 \(\pm\) 0.0223 & 0.5081 \(\pm\) 0.0390 & +35.87 \\
\bottomrule\end{tabular}\end{table}
\begin{table}[tbp]\centering\scriptsize\setlength{\tabcolsep}{3pt}\caption{ViT-Small matched-initialization ablation.}\label{tab:app-init-vit}\begin{tabular}{@{}l l c c c@{}}\toprule Dataset & Metric & Pretrained & Random & $\Delta$ \\ \midrule
\multirow{3}{*}{CHB-MIT} & BA & 0.7243 \(\pm\) 0.0257 & 0.6618 \(\pm\) 0.0551 & +6.25 \\
 & PR-AUC & 0.4987 \(\pm\) 0.0086 & 0.4003 \(\pm\) 0.0233 & +9.84 \\
 & ROC-AUC & 0.9161 \(\pm\) 0.0087 & 0.8986 \(\pm\) 0.0065 & +1.75 \\
\cmidrule(lr){1-5}
\multirow{3}{*}{TUAB} & BA & 0.8201 \(\pm\) 0.0026 & 0.8149 \(\pm\) 0.0028 & +0.52 \\
 & PR-AUC & 0.9051 \(\pm\) 0.0016 & 0.8971 \(\pm\) 0.0019 & +0.81 \\
 & ROC-AUC & 0.8962 \(\pm\) 0.0025 & 0.8955 \(\pm\) 0.0014 & +0.08 \\
\cmidrule(lr){1-5}
\multirow{3}{*}{TUEV} & BA & 0.7176 \(\pm\) 0.0093 & 0.4962 \(\pm\) 0.0220 & +22.14 \\
 & $\kappa$ & 0.7552 \(\pm\) 0.0139 & 0.5224 \(\pm\) 0.0180 & +23.28 \\
 & F1 & 0.8710 \(\pm\) 0.0069 & 0.7526 \(\pm\) 0.0084 & +11.84 \\
\cmidrule(lr){1-5}
\multirow{3}{*}{ISRUC} & BA & 0.8140 \(\pm\) 0.0026 & 0.7663 \(\pm\) 0.0039 & +4.77 \\
 & $\kappa$ & 0.7866 \(\pm\) 0.0029 & 0.7357 \(\pm\) 0.0046 & +5.09 \\
 & F1 & 0.8347 \(\pm\) 0.0022 & 0.7944 \(\pm\) 0.0040 & +4.03 \\
\cmidrule(lr){1-5}
\multirow{3}{*}{HMC} & BA & 0.7452 \(\pm\) 0.0035 & 0.6715 \(\pm\) 0.0033 & +7.38 \\
 & $\kappa$ & 0.6982 \(\pm\) 0.0030 & 0.6168 \(\pm\) 0.0042 & +8.14 \\
 & F1 & 0.7631 \(\pm\) 0.0021 & 0.6995 \(\pm\) 0.0029 & +6.36 \\
\cmidrule(lr){1-5}
\multirow{3}{*}{FACED} & BA & 0.5474 \(\pm\) 0.0124 & 0.3520 \(\pm\) 0.0192 & +19.54 \\
 & $\kappa$ & 0.4878 \(\pm\) 0.0141 & 0.2704 \(\pm\) 0.0214 & +21.74 \\
 & F1 & 0.5458 \(\pm\) 0.0122 & 0.3545 \(\pm\) 0.0187 & +19.14 \\
\cmidrule(lr){1-5}
\multirow{3}{*}{SEED-V} & BA & 0.3917 \(\pm\) 0.0036 & 0.2532 \(\pm\) 0.0024 & +13.84 \\
 & $\kappa$ & 0.2424 \(\pm\) 0.0041 & 0.0680 \(\pm\) 0.0025 & +17.44 \\
 & F1 & 0.3999 \(\pm\) 0.0031 & 0.2607 \(\pm\) 0.0024 & +13.91 \\
\cmidrule(lr){1-5}
\multirow{3}{*}{PhysioNet-MI} & BA & 0.6357 \(\pm\) 0.0037 & 0.5739 \(\pm\) 0.0087 & +6.19 \\
 & $\kappa$ & 0.5143 \(\pm\) 0.0050 & 0.4317 \(\pm\) 0.0117 & +8.25 \\
 & F1 & 0.6369 \(\pm\) 0.0038 & 0.5751 \(\pm\) 0.0086 & +6.18 \\
\cmidrule(lr){1-5}
\multirow{3}{*}{SHU-MI} & BA & 0.6261 \(\pm\) 0.0137 & 0.5749 \(\pm\) 0.0132 & +5.12 \\
 & PR-AUC & 0.7078 \(\pm\) 0.0126 & 0.6318 \(\pm\) 0.0194 & +7.59 \\
 & ROC-AUC & 0.7016 \(\pm\) 0.0220 & 0.6062 \(\pm\) 0.0268 & +9.54 \\
\cmidrule(lr){1-5}
\multirow{3}{*}{BCIC2020-3} & BA & 0.6541 \(\pm\) 0.0122 & 0.4669 \(\pm\) 0.0115 & +18.72 \\
 & $\kappa$ & 0.5677 \(\pm\) 0.0152 & 0.3337 \(\pm\) 0.0143 & +23.40 \\
 & F1 & 0.6541 \(\pm\) 0.0122 & 0.4665 \(\pm\) 0.0115 & +18.76 \\
\cmidrule(lr){1-5}
\multirow{3}{*}{Mumtaz2016} & BA & 0.9062 \(\pm\) 0.0109 & 0.9112 \(\pm\) 0.0031 & -0.50 \\
 & PR-AUC & 0.9871 \(\pm\) 0.0030 & 0.9745 \(\pm\) 0.0024 & +1.26 \\
 & ROC-AUC & 0.9855 \(\pm\) 0.0038 & 0.9699 \(\pm\) 0.0033 & +1.56 \\
\cmidrule(lr){1-5}
\multirow{3}{*}{MentalArithmetic} & BA & 0.7594 \(\pm\) 0.0402 & 0.5413 \(\pm\) 0.0346 & +21.81 \\
 & PR-AUC & 0.7476 \(\pm\) 0.0330 & 0.3787 \(\pm\) 0.0327 & +36.89 \\
 & ROC-AUC & 0.8577 \(\pm\) 0.0251 & 0.6631 \(\pm\) 0.0240 & +19.47 \\
\bottomrule\end{tabular}\end{table}
\begin{table}[tbp]\centering\scriptsize\setlength{\tabcolsep}{3pt}\caption{EfficientNet-B0 fixed-geometry layout ablation.}\label{tab:app-layout-effnet}\begin{tabular}{@{}l l c c c@{}}\toprule Dataset & Metric & Temporal fold & Chunk reshape & $\Delta$ \\ \midrule
\multirow{3}{*}{CHB-MIT} & BA & 0.6796 \(\pm\) 0.0218 & 0.6983 \(\pm\) 0.0334 & -1.87 \\
 & PR-AUC & 0.4297 \(\pm\) 0.0127 & 0.3891 \(\pm\) 0.0420 & +4.06 \\
 & ROC-AUC & 0.8860 \(\pm\) 0.0136 & 0.8733 \(\pm\) 0.0489 & +1.27 \\
\cmidrule(lr){1-5}
\multirow{3}{*}{TUAB} & BA & 0.8244 \(\pm\) 0.0068 & 0.8161 \(\pm\) 0.0019 & +0.82 \\
 & PR-AUC & 0.9053 \(\pm\) 0.0021 & 0.8960 \(\pm\) 0.0032 & +0.93 \\
 & ROC-AUC & 0.8991 \(\pm\) 0.0029 & 0.8888 \(\pm\) 0.0019 & +1.02 \\
\cmidrule(lr){1-5}
\multirow{3}{*}{TUEV} & BA & 0.6330 \(\pm\) 0.0158 & 0.5578 \(\pm\) 0.0197 & +7.52 \\
 & $\kappa$ & 0.7307 \(\pm\) 0.0136 & 0.6613 \(\pm\) 0.0052 & +6.94 \\
 & F1 & 0.8536 \(\pm\) 0.0059 & 0.8162 \(\pm\) 0.0050 & +3.74 \\
\cmidrule(lr){1-5}
\multirow{3}{*}{ISRUC} & BA & 0.8018 \(\pm\) 0.0021 & 0.7731 \(\pm\) 0.0037 & +2.86 \\
 & $\kappa$ & 0.7699 \(\pm\) 0.0009 & 0.7443 \(\pm\) 0.0036 & +2.56 \\
 & F1 & 0.8187 \(\pm\) 0.0007 & 0.7984 \(\pm\) 0.0034 & +2.04 \\
\cmidrule(lr){1-5}
\multirow{3}{*}{HMC} & BA & 0.7539 \(\pm\) 0.0058 & 0.7053 \(\pm\) 0.0036 & +4.86 \\
 & $\kappa$ & 0.7009 \(\pm\) 0.0059 & 0.6369 \(\pm\) 0.0044 & +6.40 \\
 & F1 & 0.7651 \(\pm\) 0.0037 & 0.7149 \(\pm\) 0.0041 & +5.02 \\
\cmidrule(lr){1-5}
\multirow{3}{*}{FACED} & BA & 0.5494 \(\pm\) 0.0106 & 0.4517 \(\pm\) 0.0218 & +9.76 \\
 & $\kappa$ & 0.4941 \(\pm\) 0.0115 & 0.3815 \(\pm\) 0.0242 & +11.26 \\
 & F1 & 0.5573 \(\pm\) 0.0092 & 0.4538 \(\pm\) 0.0210 & +10.35 \\
\cmidrule(lr){1-5}
\multirow{3}{*}{SHU-MI} & BA & 0.6213 \(\pm\) 0.0069 & 0.5760 \(\pm\) 0.0464 & +4.53 \\
 & PR-AUC & 0.6898 \(\pm\) 0.0111 & 0.6196 \(\pm\) 0.0724 & +7.01 \\
 & ROC-AUC & 0.6880 \(\pm\) 0.0095 & 0.6185 \(\pm\) 0.0707 & +6.96 \\
\cmidrule(lr){1-5}
\multirow{3}{*}{Mumtaz2016} & BA & 0.9208 \(\pm\) 0.0099 & 0.8578 \(\pm\) 0.0275 & +6.30 \\
 & PR-AUC & 0.9807 \(\pm\) 0.0115 & 0.9684 \(\pm\) 0.0054 & +1.23 \\
 & ROC-AUC & 0.9768 \(\pm\) 0.0214 & 0.9684 \(\pm\) 0.0044 & +0.84 \\
\cmidrule(lr){1-5}
\multirow{3}{*}{MentalArithmetic} & BA & 0.7507 \(\pm\) 0.0777 & 0.6090 \(\pm\) 0.0813 & +14.17 \\
 & PR-AUC & 0.7878 \(\pm\) 0.0584 & 0.5142 \(\pm\) 0.1411 & +27.36 \\
 & ROC-AUC & 0.8683 \(\pm\) 0.0511 & 0.6736 \(\pm\) 0.1309 & +19.47 \\
\bottomrule\end{tabular}\end{table}
\begin{table}[tbp]\centering\scriptsize\setlength{\tabcolsep}{3pt}\caption{ConvNeXt-Tiny fixed-geometry layout ablation.}\label{tab:app-layout-convnext}\begin{tabular}{@{}l l c c c@{}}\toprule Dataset & Metric & Temporal fold & Chunk reshape & $\Delta$ \\ \midrule
\multirow{3}{*}{CHB-MIT} & BA & 0.7705 \(\pm\) 0.0196 & 0.7558 \(\pm\) 0.0234 & +1.47 \\
 & PR-AUC & 0.4940 \(\pm\) 0.0089 & 0.4654 \(\pm\) 0.0199 & +2.86 \\
 & ROC-AUC & 0.9189 \(\pm\) 0.0080 & 0.9154 \(\pm\) 0.0055 & +0.34 \\
\cmidrule(lr){1-5}
\multirow{3}{*}{TUAB} & BA & 0.8237 \(\pm\) 0.0043 & 0.8110 \(\pm\) 0.0058 & +1.27 \\
 & PR-AUC & 0.9043 \(\pm\) 0.0040 & 0.8931 \(\pm\) 0.0038 & +1.11 \\
 & ROC-AUC & 0.8973 \(\pm\) 0.0037 & 0.8857 \(\pm\) 0.0033 & +1.16 \\
\cmidrule(lr){1-5}
\multirow{3}{*}{TUEV} & BA & 0.7279 \(\pm\) 0.0104 & 0.6786 \(\pm\) 0.0153 & +4.93 \\
 & $\kappa$ & 0.7665 \(\pm\) 0.0110 & 0.7142 \(\pm\) 0.0072 & +5.23 \\
 & F1 & 0.8755 \(\pm\) 0.0053 & 0.8496 \(\pm\) 0.0044 & +2.59 \\
\cmidrule(lr){1-5}
\multirow{3}{*}{ISRUC} & BA & 0.8092 \(\pm\) 0.0021 & 0.7925 \(\pm\) 0.0026 & +1.67 \\
 & $\kappa$ & 0.7853 \(\pm\) 0.0015 & 0.7659 \(\pm\) 0.0022 & +1.94 \\
 & F1 & 0.8323 \(\pm\) 0.0017 & 0.8174 \(\pm\) 0.0018 & +1.49 \\
\cmidrule(lr){1-5}
\multirow{3}{*}{HMC} & BA & 0.7536 \(\pm\) 0.0022 & 0.7220 \(\pm\) 0.0047 & +3.16 \\
 & $\kappa$ & 0.7055 \(\pm\) 0.0028 & 0.6666 \(\pm\) 0.0045 & +3.89 \\
 & F1 & 0.7691 \(\pm\) 0.0019 & 0.7389 \(\pm\) 0.0037 & +3.02 \\
\cmidrule(lr){1-5}
\multirow{3}{*}{FACED} & BA & 0.6491 \(\pm\) 0.0179 & 0.3138 \(\pm\) 0.1667 & +33.53 \\
 & $\kappa$ & 0.6038 \(\pm\) 0.0199 & 0.2268 \(\pm\) 0.1865 & +37.70 \\
 & F1 & 0.6504 \(\pm\) 0.0174 & 0.2840 \(\pm\) 0.2036 & +36.65 \\
\cmidrule(lr){1-5}
\multirow{3}{*}{SHU-MI} & BA & 0.6315 \(\pm\) 0.0069 & 0.5804 \(\pm\) 0.0659 & +5.11 \\
 & PR-AUC & 0.6886 \(\pm\) 0.0135 & 0.6594 \(\pm\) 0.0555 & +2.92 \\
 & ROC-AUC & 0.6976 \(\pm\) 0.0079 & 0.6613 \(\pm\) 0.0543 & +3.63 \\
\cmidrule(lr){1-5}
\multirow{3}{*}{Mumtaz2016} & BA & 0.9089 \(\pm\) 0.0063 & 0.9166 \(\pm\) 0.0123 & -0.77 \\
 & PR-AUC & 0.9874 \(\pm\) 0.0076 & 0.9789 \(\pm\) 0.0043 & +0.84 \\
 & ROC-AUC & 0.9841 \(\pm\) 0.0115 & 0.9782 \(\pm\) 0.0043 & +0.59 \\
\cmidrule(lr){1-5}
\multirow{3}{*}{MentalArithmetic} & BA & 0.7635 \(\pm\) 0.0446 & 0.6667 \(\pm\) 0.0346 & +9.69 \\
 & PR-AUC & 0.7480 \(\pm\) 0.0270 & 0.5838 \(\pm\) 0.0681 & +16.42 \\
 & ROC-AUC & 0.8668 \(\pm\) 0.0223 & 0.7686 \(\pm\) 0.0385 & +9.83 \\
\bottomrule\end{tabular}\end{table}
\begin{table}[tbp]\centering\scriptsize\setlength{\tabcolsep}{3pt}\caption{ViT-Small fixed-geometry layout ablation.}\label{tab:app-layout-vit}\begin{tabular}{@{}l l c c c@{}}\toprule Dataset & Metric & Temporal fold & Chunk reshape & $\Delta$ \\ \midrule
\multirow{3}{*}{CHB-MIT} & BA & 0.7243 \(\pm\) 0.0257 & 0.7074 \(\pm\) 0.0200 & +1.69 \\
 & PR-AUC & 0.4987 \(\pm\) 0.0086 & 0.4530 \(\pm\) 0.0433 & +4.58 \\
 & ROC-AUC & 0.9161 \(\pm\) 0.0087 & 0.9176 \(\pm\) 0.0163 & -0.16 \\
\cmidrule(lr){1-5}
\multirow{3}{*}{TUAB} & BA & 0.8201 \(\pm\) 0.0026 & 0.8108 \(\pm\) 0.0020 & +0.92 \\
 & PR-AUC & 0.9051 \(\pm\) 0.0016 & 0.8965 \(\pm\) 0.0014 & +0.87 \\
 & ROC-AUC & 0.8962 \(\pm\) 0.0025 & 0.8869 \(\pm\) 0.0016 & +0.93 \\
\cmidrule(lr){1-5}
\multirow{3}{*}{TUEV} & BA & 0.7176 \(\pm\) 0.0093 & 0.6590 \(\pm\) 0.0046 & +5.86 \\
 & $\kappa$ & 0.7552 \(\pm\) 0.0139 & 0.7004 \(\pm\) 0.0108 & +5.48 \\
 & F1 & 0.8710 \(\pm\) 0.0069 & 0.8423 \(\pm\) 0.0058 & +2.87 \\
\cmidrule(lr){1-5}
\multirow{3}{*}{ISRUC} & BA & 0.8140 \(\pm\) 0.0026 & 0.7762 \(\pm\) 0.0038 & +3.77 \\
 & $\kappa$ & 0.7866 \(\pm\) 0.0029 & 0.7476 \(\pm\) 0.0042 & +3.90 \\
 & F1 & 0.8347 \(\pm\) 0.0022 & 0.8029 \(\pm\) 0.0033 & +3.18 \\
\cmidrule(lr){1-5}
\multirow{3}{*}{HMC} & BA & 0.7452 \(\pm\) 0.0035 & 0.6721 \(\pm\) 0.0046 & +7.31 \\
 & $\kappa$ & 0.6982 \(\pm\) 0.0030 & 0.6123 \(\pm\) 0.0042 & +8.59 \\
 & F1 & 0.7631 \(\pm\) 0.0021 & 0.6955 \(\pm\) 0.0038 & +6.77 \\
\cmidrule(lr){1-5}
\multirow{3}{*}{FACED} & BA & 0.5474 \(\pm\) 0.0124 & 0.4963 \(\pm\) 0.0041 & +5.11 \\
 & $\kappa$ & 0.4878 \(\pm\) 0.0141 & 0.4314 \(\pm\) 0.0048 & +5.65 \\
 & F1 & 0.5458 \(\pm\) 0.0122 & 0.4954 \(\pm\) 0.0045 & +5.04 \\
\cmidrule(lr){1-5}
\multirow{3}{*}{SHU-MI} & BA & 0.6261 \(\pm\) 0.0137 & 0.5800 \(\pm\) 0.0581 & +4.61 \\
 & PR-AUC & 0.7078 \(\pm\) 0.0126 & 0.6268 \(\pm\) 0.0850 & +8.10 \\
 & ROC-AUC & 0.7016 \(\pm\) 0.0220 & 0.6218 \(\pm\) 0.0887 & +7.98 \\
\cmidrule(lr){1-5}
\multirow{3}{*}{Mumtaz2016} & BA & 0.9062 \(\pm\) 0.0109 & 0.9148 \(\pm\) 0.0043 & -0.86 \\
 & PR-AUC & 0.9871 \(\pm\) 0.0030 & 0.9774 \(\pm\) 0.0044 & +0.98 \\
 & ROC-AUC & 0.9855 \(\pm\) 0.0038 & 0.9784 \(\pm\) 0.0025 & +0.71 \\
\cmidrule(lr){1-5}
\multirow{3}{*}{MentalArithmetic} & BA & 0.7594 \(\pm\) 0.0402 & 0.6920 \(\pm\) 0.0287 & +6.74 \\
 & PR-AUC & 0.7476 \(\pm\) 0.0330 & 0.6586 \(\pm\) 0.1283 & +8.90 \\
 & ROC-AUC & 0.8577 \(\pm\) 0.0251 & 0.8275 \(\pm\) 0.0489 & +3.02 \\
\bottomrule\end{tabular}\end{table}
\begin{table}[tbp]
\centering\scriptsize
\setlength{\tabcolsep}{2pt}
\caption{Frozen linear-probe comparison (balanced accuracy). Reference columns use the same non-pooling choice as the main-text table.}
\label{tab:linear-probe-ba-context}
\resizebox{\linewidth}{!}{%
\begin{tabular}{@{}lcccc@{}}\toprule
Dataset & CBraMod$^\dagger$ & REVE$^\dagger$ & ConvNeXt-T & ViT-S \\ \midrule
CHB-MIT & -- & -- & 0.6873 \(\pm\) 0.0474 & 0.6680 \(\pm\) 0.0075 \\
TUAB & 0.500 \(\pm\) 0.000 & 0.809 \(\pm\) 0.004 & 0.7907 \(\pm\) 0.0028 & 0.7727 \(\pm\) 0.0014 \\
TUEV & 0.482 \(\pm\) 0.037 & 0.508 \(\pm\) 0.073 & 0.5421 \(\pm\) 0.0060 & 0.5455 \(\pm\) 0.0019 \\
ISRUC & 0.430 \(\pm\) 0.043 & 0.662 \(\pm\) 0.030 & 0.6454 \(\pm\) 0.0009 & 0.6394 \(\pm\) 0.0007 \\
HMC & 0.538 \(\pm\) 0.009 & 0.604 \(\pm\) 0.008 & 0.6226 \(\pm\) 0.0015 & 0.6359 \(\pm\) 0.0011 \\
FACED & 0.261 \(\pm\) 0.013 & 0.422 \(\pm\) 0.028 & 0.2807 \(\pm\) 0.0037 & 0.3478 \(\pm\) 0.0043 \\
SEED-V & -- & -- & 0.2815 \(\pm\) 0.0031 & 0.3017 \(\pm\) 0.0011 \\
PhysioNet-MI & 0.531 \(\pm\) 0.015 & 0.510 \(\pm\) 0.012 & 0.4083 \(\pm\) 0.0046 & 0.3504 \(\pm\) 0.0032 \\
SHU-MI & -- & -- & 0.5196 \(\pm\) 0.0033 & 0.5052 \(\pm\) 0.0022 \\
BCIC2020-3 & 0.374 \(\pm\) 0.007 & 0.390 \(\pm\) 0.017 & 0.2325 \(\pm\) 0.0048 & 0.3144 \(\pm\) 0.0109 \\
Mumtaz2016 & 0.876 \(\pm\) 0.001 & 0.882 \(\pm\) 0.001 & 0.8757 \(\pm\) 0.0008 & 0.8824 \(\pm\) 0.0010 \\
MentalArithmetic & 0.605 \(\pm\) 0.020 & 0.740 \(\pm\) 0.073 & 0.7604 \(\pm\) 0.0275 & 0.6132 \(\pm\) 0.0526 \\
\bottomrule\end{tabular}%
}
\tablenote{$^\dagger$Published non-pooling linear-probe columns from Table 4 of \citet{elouahidi2025reve}, including their CBraMod reproduction. Missing entries are unreported.}
\end{table}

These controls instantiate the published EEGiT and EEGViT interface designs
(the latter introduced in ViT2EEG) within a shared DINOv3 ViT-Small downstream
pipeline~\citep{zhou2026eegit,yang2023vit2eeg}. All three frontends use the
dataset-specific ViT optimization recipe and classifier readout, with
validation-only checkpoint selection.

The EEGiT-style adaptation retains its channel-wise normalization and regional
bilinear interpolation before concatenation. Available montage groups are
retained; unnamed inputs use fixed positional groups. The EEGViT-style adaptation
retains its temporal and grouped spatial convolutional tokenizer, interface
specific padding, BatchNorm, and positional handling, with the tokenizer scaled
to the shared 384-dimensional encoder width. Its new tokenizer is randomly
initialized as specified by the adaptation. FACED uses the corresponding
flatten readout with padding to the shared classifier width. Table~\ref{tab:interface-controls-full}
reports the complete comparison under shared ViT-Small recipes.

\begin{table*}[tbp]
\centering\footnotesize
\setlength{\tabcolsep}{3pt}
\caption{Adapted EEG-to-vision frontends across 12 datasets. Each cell lists three
test metrics in the indicated order. Bold marks the highest mean for each metric among the three
frontends under shared ViT-Small recipes.}
\label{tab:interface-controls-full}
\begin{tabular*}{\textwidth}{@{\extracolsep{\fill}}llccc@{}}\toprule
\textbf{Dataset} & \textbf{Metrics} & \textbf{Ours (ViT-S)} & \textbf{EEGiT-style (adapted)} & \textbf{EEGViT-style (adapted)} \\ \midrule
CHB-MIT & \shortstack[l]{BA\\PR-AUC\\ROC-AUC} & \shortstack[l]{0.7243 \(\pm\) 0.0257\\0.4987 \(\pm\) 0.0086\\0.9161 \(\pm\) 0.0087} & \shortstack[l]{\bestcell{0.7957\pm0.0168}\\\bestcell{0.5160\pm0.0128}\\\bestcell{0.9273\pm0.0073}} & \shortstack[l]{0.6882 \(\pm\) 0.0231\\0.4406 \(\pm\) 0.0127\\0.9154 \(\pm\) 0.0113} \\
\midrule
TUAB & \shortstack[l]{BA\\PR-AUC\\ROC-AUC} & \shortstack[l]{\bestcell{0.8201\pm0.0026}\\0.9051 \(\pm\) 0.0016\\0.8962 \(\pm\) 0.0025} & \shortstack[l]{0.8168 \(\pm\) 0.0016\\0.9026 \(\pm\) 0.0017\\0.8933 \(\pm\) 0.0019} & \shortstack[l]{0.8143 \(\pm\) 0.0050\\\bestcell{0.9052\pm0.0026}\\\bestcell{0.8998\pm0.0025}} \\
\midrule
TUEV & \shortstack[l]{BA\\$\kappa$\\F1} & \shortstack[l]{\bestcell{0.7176\pm0.0093}\\\bestcell{0.7552\pm0.0139}\\\bestcell{0.8710\pm0.0069}} & \shortstack[l]{0.6673 \(\pm\) 0.0036\\0.7239 \(\pm\) 0.0076\\0.8539 \(\pm\) 0.0045} & \shortstack[l]{0.5919 \(\pm\) 0.0206\\0.6589 \(\pm\) 0.0154\\0.8150 \(\pm\) 0.0065} \\
\midrule
ISRUC & \shortstack[l]{BA\\$\kappa$\\F1} & \shortstack[l]{\bestcell{0.8140\pm0.0026}\\\bestcell{0.7866\pm0.0029}\\\bestcell{0.8347\pm0.0022}} & \shortstack[l]{0.7230 \(\pm\) 0.0054\\0.6894 \(\pm\) 0.0048\\0.7584 \(\pm\) 0.0042} & \shortstack[l]{0.8046 \(\pm\) 0.0031\\0.7771 \(\pm\) 0.0030\\0.8273 \(\pm\) 0.0026} \\
\midrule
HMC & \shortstack[l]{BA\\$\kappa$\\F1} & \shortstack[l]{\bestcell{0.7452\pm0.0035}\\0.6982 \(\pm\) 0.0030\\0.7631 \(\pm\) 0.0021} & \shortstack[l]{0.6221 \(\pm\) 0.0042\\0.5587 \(\pm\) 0.0037\\0.6565 \(\pm\) 0.0030} & \shortstack[l]{0.7449 \(\pm\) 0.0049\\\bestcell{0.7063\pm0.0055}\\\bestcell{0.7703\pm0.0042}} \\
\midrule
FACED & \shortstack[l]{BA\\$\kappa$\\F1} & \shortstack[l]{\bestcell{0.5474\pm0.0124}\\\bestcell{0.4878\pm0.0141}\\\bestcell{0.5458\pm0.0122}} & \shortstack[l]{0.5209 \(\pm\) 0.0096\\0.4581 \(\pm\) 0.0114\\0.5200 \(\pm\) 0.0102} & \shortstack[l]{0.4492 \(\pm\) 0.0199\\0.3779 \(\pm\) 0.0221\\0.4492 \(\pm\) 0.0202} \\
\midrule
SEED-V & \shortstack[l]{BA\\$\kappa$\\F1} & \shortstack[l]{\bestcell{0.3917\pm0.0036}\\\bestcell{0.2424\pm0.0041}\\\bestcell{0.3999\pm0.0031}} & \shortstack[l]{0.3756 \(\pm\) 0.0037\\0.2219 \(\pm\) 0.0046\\0.3828 \(\pm\) 0.0039} & \shortstack[l]{0.3024 \(\pm\) 0.0191\\0.1287 \(\pm\) 0.0241\\0.3079 \(\pm\) 0.0188} \\
\midrule
PhysioNet-MI & \shortstack[l]{BA\\$\kappa$\\F1} & \shortstack[l]{\bestcell{0.6357\pm0.0037}\\\bestcell{0.5143\pm0.0050}\\\bestcell{0.6369\pm0.0038}} & \shortstack[l]{0.6108 \(\pm\) 0.0060\\0.4809 \(\pm\) 0.0080\\0.6131 \(\pm\) 0.0063} & \shortstack[l]{0.5578 \(\pm\) 0.0297\\0.4103 \(\pm\) 0.0396\\0.5633 \(\pm\) 0.0282} \\
\midrule
SHU-MI & \shortstack[l]{BA\\PR-AUC\\ROC-AUC} & \shortstack[l]{0.6261 \(\pm\) 0.0137\\\bestcell{0.7078\pm0.0126}\\\bestcell{0.7016\pm0.0220}} & \shortstack[l]{\bestcell{0.6303\pm0.0184}\\0.7049 \(\pm\) 0.0119\\0.6981 \(\pm\) 0.0121} & \shortstack[l]{0.4999 \(\pm\) 0.0002\\0.5041 \(\pm\) 0.0073\\0.5092 \(\pm\) 0.0091} \\
\midrule
BCIC2020-3 & \shortstack[l]{BA\\$\kappa$\\F1} & \shortstack[l]{\bestcell{0.6541\pm0.0122}\\\bestcell{0.5677\pm0.0152}\\\bestcell{0.6541\pm0.0122}} & \shortstack[l]{0.6259 \(\pm\) 0.0059\\0.5323 \(\pm\) 0.0073\\0.6258 \(\pm\) 0.0059} & \shortstack[l]{0.5840 \(\pm\) 0.0258\\0.4800 \(\pm\) 0.0323\\0.5839 \(\pm\) 0.0259} \\
\midrule
Mumtaz2016 & \shortstack[l]{BA\\PR-AUC\\ROC-AUC} & \shortstack[l]{0.9062 \(\pm\) 0.0109\\\bestcell{0.9871\pm0.0030}\\\bestcell{0.9855\pm0.0038}} & \shortstack[l]{\bestcell{0.9269\pm0.0081}\\0.9869 \(\pm\) 0.0034\\0.9846 \(\pm\) 0.0039} & \shortstack[l]{0.9126 \(\pm\) 0.0099\\0.9784 \(\pm\) 0.0020\\0.9752 \(\pm\) 0.0026} \\
\midrule
MentalArithmetic & \shortstack[l]{BA\\PR-AUC\\ROC-AUC} & \shortstack[l]{\bestcell{0.7444\pm0.0285}\\\bestcell{0.7522\pm0.0307}\\\bestcell{0.8617\pm0.0139}} & \shortstack[l]{0.6285 \(\pm\) 0.0288\\0.6104 \(\pm\) 0.0593\\0.7652 \(\pm\) 0.0269} & \shortstack[l]{0.5000 \(\pm\) 0.0000\\0.3311 \(\pm\) 0.0646\\0.5950 \(\pm\) 0.0627} \\
\bottomrule\end{tabular*}
\tablenote{All three frontends use the same five seeds (42--46). The Ours (ViT-S) MentalArithmetic row therefore reports the five-seed subset of the ten-seed main record (Table~\ref{tab:detail-mental}).}
\end{table*}

Our interface has higher mean selection metrics than EEGiT-style on 11/12
datasets and EEGViT-style on 10/12, exceeding both on 9/12. CHB-MIT favors EEGiT-style;
HMC favors EEGViT-style on $\kappa$ and F1, and TUAB's PR-AUC is essentially tied.
Mumtaz2016 favors EEGiT-style on BA while the AUC differences between our
interface and EEGiT-style are small. PhysioNet-MI, SEED-V and BCIC2020-3 use
$P=1$, so their comparisons do not involve a change in folded geometry.
The EEGViT-style adaptation did not converge on SHU-MI and MentalArithmetic:
its balanced accuracy stays at chance (0.50) on both, so these two rows
reflect an optimization failure of the adapted tokenizer under the shared
recipe rather than a meaningful ranking.

\subsection{Fold-factor sensitivity}
\label{app:p-ablation}

To examine whether the preferred fold factor is task- and backbone-dependent,
we run controlled sweeps on six datasets. CHB-MIT, TUEV, and MentalArithmetic
use $P\in\{1,2,4,8\}$; ISRUC uses the feasible factors $P\in\{4,8,12\}$;
and SEED-V and PhysioNet-MI use $P\in\{1,2,4\}$. All other training settings,
data splits and checkpoint-selection protocol are held fixed within each backbone. Each row reports the test metrics of
the checkpoint selected using the dataset's validation selection metric.
The default rows ($P=4$ for the first three datasets, $P=12$ for
ISRUC, and $P=1$ for SEED-V and PhysioNet-MI) are the main-result runs; the
remaining rows are separate runs under the same protocol. Bold and underlined
values are the best and second-best values within each backbone and metric,
respectively.

\begin{table*}[t]
\centering
\caption{CHB-MIT fold-factor ablation (BA / PR-AUC / ROC-AUC; mean $\pm$ SD).}
\label{tab:p-ablation-chb}
\scriptsize
\setlength{\tabcolsep}{3pt}
\renewcommand{\arraystretch}{1.12}
\begin{tabular*}{\textwidth}{@{\extracolsep{\fill}}lccccc@{}}
\toprule
\textbf{Backbone} & \textbf{$P$} & \textbf{Folded shape} & \textbf{BA} & \textbf{PR-AUC} & \textbf{ROC-AUC} \\
\midrule
EfficientNet-B0 & 1 & $16\times2000$ & 0.6809 \(\pm\) 0.0565 & \secondcell{0.4315\pm0.0825} & 0.8711 \(\pm\) 0.0853 \\
 & 2 & $32\times1000$ & \bestcell{0.7619\pm0.0209} & \bestcell{0.4909\pm0.0086} & \bestcell{0.9109\pm0.0086} \\
 & 4 & $64\times500$ & 0.6796 \(\pm\) 0.0218 & 0.4297 \(\pm\) 0.0127 & \secondcell{0.8860\pm0.0136} \\
 & 8 & $128\times250$ & \secondcell{0.6912\pm0.0386} & 0.4081 \(\pm\) 0.0597 & 0.8523 \(\pm\) 0.0554 \\
\midrule
ConvNeXt-Tiny & 1 & $16\times2000$ & 0.7553 \(\pm\) 0.0445 & \bestcell{0.5187\pm0.0039} & 0.9165 \(\pm\) 0.0034 \\
 & 2 & $32\times1000$ & \bestcell{0.7804\pm0.0920} & \secondcell{0.5127\pm0.0307} & \secondcell{0.9166\pm0.0043} \\
 & 4 & $64\times500$ & \secondcell{0.7705\pm0.0196} & 0.4940 \(\pm\) 0.0089 & \bestcell{0.9189\pm0.0080} \\
 & 8 & $128\times250$ & 0.7436 \(\pm\) 0.0410 & 0.4640 \(\pm\) 0.0391 & 0.9075 \(\pm\) 0.0027 \\
\midrule
ViT-Small & 1 & $16\times2000$ & 0.6843 \(\pm\) 0.0319 & 0.3482 \(\pm\) 0.0336 & 0.9084 \(\pm\) 0.0167 \\
 & 2 & $32\times1000$ & 0.6716 \(\pm\) 0.0130 & 0.4301 \(\pm\) 0.0246 & 0.9043 \(\pm\) 0.0106 \\
 & 4 & $64\times500$ & \secondcell{0.7243\pm0.0257} & \bestcell{0.4987\pm0.0086} & \bestcell{0.9161\pm0.0087} \\
 & 8 & $128\times250$ & \bestcell{0.7537\pm0.0219} & \secondcell{0.4592\pm0.0236} & \secondcell{0.9144\pm0.0041} \\
\bottomrule
\end{tabular*}
\tablenote{Each row is a separate five-seed run; the $P=4$ row matches the
finalized CHB-MIT recipe. The selection metric is PR-AUC.}
\end{table*}

\begin{table*}[t]
\centering
\caption{TUEV fold-factor ablation (BA / $\kappa$ / F1; mean $\pm$ SD).}
\label{tab:p-ablation-tuev}
\scriptsize
\setlength{\tabcolsep}{3pt}
\renewcommand{\arraystretch}{1.12}
\begin{tabular*}{\textwidth}{@{\extracolsep{\fill}}lccccc@{}}
\toprule
\textbf{Backbone} & \textbf{$P$} & \textbf{Folded shape} & \textbf{BA} & \textbf{$\kappa$} & \textbf{F1} \\
\midrule
EfficientNet-B0 & 1 & $16\times1000$ & 0.4757 \(\pm\) 0.0140 & 0.6575 \(\pm\) 0.0230 & 0.8055 \(\pm\) 0.0086 \\
 & 2 & $32\times500$ & 0.5595 \(\pm\) 0.0400 & \secondcell{0.6702\pm0.0141} & 0.8195 \(\pm\) 0.0092 \\
 & 4 & $64\times250$ & \bestcell{0.6330\pm0.0158} & \bestcell{0.7307\pm0.0136} & \bestcell{0.8536\pm0.0059} \\
 & 8 & $128\times125$ & \secondcell{0.6015\pm0.0341} & 0.6647 \(\pm\) 0.0251 & \secondcell{0.8247\pm0.0132} \\
\midrule
ConvNeXt-Tiny & 1 & $16\times1000$ & 0.6449 \(\pm\) 0.0206 & 0.7233 \(\pm\) 0.0126 & 0.8508 \(\pm\) 0.0083 \\
 & 2 & $32\times500$ & 0.6952 \(\pm\) 0.0091 & 0.7583 \(\pm\) 0.0234 & 0.8717 \(\pm\) 0.0111 \\
 & 4 & $64\times250$ & \secondcell{0.7279\pm0.0104} & \secondcell{0.7665\pm0.0110} & \secondcell{0.8755\pm0.0053} \\
 & 8 & $128\times125$ & \bestcell{0.7296\pm0.0058} & \bestcell{0.7697\pm0.0080} & \bestcell{0.8773\pm0.0040} \\
\midrule
ViT-Small & 1 & $16\times1000$ & 0.6256 \(\pm\) 0.0213 & 0.6964 \(\pm\) 0.0237 & 0.8345 \(\pm\) 0.0140 \\
 & 2 & $32\times500$ & 0.6807 \(\pm\) 0.0168 & 0.7225 \(\pm\) 0.0195 & 0.8529 \(\pm\) 0.0108 \\
 & 4 & $64\times250$ & \secondcell{0.7176\pm0.0093} & \bestcell{0.7552\pm0.0139} & \bestcell{0.8710\pm0.0069} \\
 & 8 & $128\times125$ & \bestcell{0.7273\pm0.0098} & \secondcell{0.7449\pm0.0223} & \secondcell{0.8669\pm0.0107} \\
\bottomrule
\end{tabular*}
\tablenote{Each row is a separate five-seed run; the $P=4$ row matches the
finalized TUEV recipe. The selection metric is $\kappa$.}
\end{table*}

\begin{table*}[t]
\centering
\caption{MentalArithmetic fold-factor ablation (BA / PR-AUC / ROC-AUC; mean $\pm$ SD).}
\label{tab:p-ablation-mental}
\scriptsize
\setlength{\tabcolsep}{3pt}
\renewcommand{\arraystretch}{1.12}
\begin{tabular*}{\textwidth}{@{\extracolsep{\fill}}lccccc@{}}
\toprule
\textbf{Backbone} & \textbf{$P$} & \textbf{Folded shape} & \textbf{BA} & \textbf{PR-AUC} & \textbf{ROC-AUC} \\
\midrule
EfficientNet-B0 & 1 & $20\times1000$ & 0.5167 \(\pm\) 0.0931 & 0.3488 \(\pm\) 0.1037 & 0.5776 \(\pm\) 0.1544 \\
 & 2 & $40\times500$ & 0.6295 \(\pm\) 0.0800 & \secondcell{0.5746\pm0.0737} & \secondcell{0.7465\pm0.0425} \\
 & 4 & $80\times250$ & \bestcell{0.7507\pm0.0777} & \bestcell{0.7878\pm0.0584} & \bestcell{0.8683\pm0.0511} \\
 & 8 & $160\times125$ & \secondcell{0.6635\pm0.0454} & 0.5531 \(\pm\) 0.0725 & 0.7263 \(\pm\) 0.0565 \\
\midrule
ConvNeXt-Tiny & 1 & $20\times1000$ & \secondcell{0.7917\pm0.0879} & \bestcell{0.8624\pm0.0234} & \bestcell{0.9524\pm0.0118} \\
 & 2 & $40\times500$ & \bestcell{0.8368\pm0.0804} & \secondcell{0.8459\pm0.0542} & \secondcell{0.9440\pm0.0388} \\
 & 4 & $80\times250$ & 0.7635 \(\pm\) 0.0446 & 0.7480 \(\pm\) 0.0270 & 0.8668 \(\pm\) 0.0223 \\
 & 8 & $160\times125$ & 0.6406 \(\pm\) 0.0334 & 0.5233 \(\pm\) 0.0684 & 0.7073 \(\pm\) 0.0430 \\
\midrule
ViT-Small & 1 & $20\times1000$ & 0.7323 \(\pm\) 0.0850 & 0.7154 \(\pm\) 0.1381 & \secondcell{0.8651\pm0.0554} \\
 & 2 & $40\times500$ & \bestcell{0.7861\pm0.0646} & \bestcell{0.7872\pm0.0682} & \bestcell{0.9001\pm0.0372} \\
 & 4 & $80\times250$ & \secondcell{0.7594\pm0.0402} & \secondcell{0.7476\pm0.0330} & 0.8577 \(\pm\) 0.0251 \\
 & 8 & $160\times125$ & 0.6819 \(\pm\) 0.0419 & 0.5817 \(\pm\) 0.0563 & 0.7706 \(\pm\) 0.0351 \\
\bottomrule
\end{tabular*}
\tablenote{Each row is a separate ten-seed run (seeds 42--51). The selection metric is PR-AUC.}
\end{table*}

\begin{table*}[t]
\centering
\caption{ISRUC fold-factor ablation (BA / $\kappa$ / F1; mean $\pm$ SD).}
\label{tab:p-ablation-isruc}
\scriptsize
\setlength{\tabcolsep}{3pt}
\renewcommand{\arraystretch}{1.12}
\begin{tabular*}{\textwidth}{@{\extracolsep{\fill}}lccccc@{}}
\toprule
\textbf{Backbone} & \textbf{$P$} & \textbf{Folded shape} & \textbf{BA} & \textbf{$\kappa$} & \textbf{F1} \\
\midrule
EfficientNet-B0 & 4 & $24\times1500$ & \secondcell{0.8108\pm0.0015} & \secondcell{0.7808\pm0.0024} & \secondcell{0.8282\pm0.0020} \\
 & 8 & $48\times750$ & \bestcell{0.8119\pm0.0019} & \bestcell{0.7821\pm0.0039} & \bestcell{0.8294\pm0.0028} \\
 & 12 & $72\times500$ & 0.8018 \(\pm\) 0.0021 & 0.7699 \(\pm\) 0.0009 & 0.8187 \(\pm\) 0.0007 \\
\cmidrule(lr){1-6}
ConvNeXt-Tiny & 4 & $24\times1500$ & \secondcell{0.8119\pm0.0019} & \secondcell{0.7867\pm0.0022} & \secondcell{0.8329\pm0.0017} \\
 & 8 & $48\times750$ & \bestcell{0.8164\pm0.0019} & \bestcell{0.7903\pm0.0020} & \bestcell{0.8369\pm0.0016} \\
 & 12 & $72\times500$ & 0.8092 \(\pm\) 0.0021 & 0.7853 \(\pm\) 0.0015 & 0.8323 \(\pm\) 0.0017 \\
\cmidrule(lr){1-6}
ViT-Small & 4 & $24\times1500$ & \secondcell{0.8148\pm0.0029} & \secondcell{0.7880\pm0.0034} & 0.8340 \(\pm\) 0.0027 \\
 & 8 & $48\times750$ & \bestcell{0.8173\pm0.0017} & \bestcell{0.7935\pm0.0017} & \bestcell{0.8390\pm0.0015} \\
 & 12 & $72\times500$ & 0.8140 \(\pm\) 0.0026 & 0.7866 \(\pm\) 0.0029 & \secondcell{0.8347\pm0.0022} \\
\bottomrule
\end{tabular*}
\tablenote{The selection metric is $\kappa$. The $P=12$ row is the main-result run;
$P=4$ and $P=8$ are additional runs under the same protocol.}
\end{table*}

\begin{table*}[t]
\centering
\caption{SEED-V fold-factor ablation (BA / $\kappa$ / F1; mean $\pm$ SD).}
\label{tab:p-ablation-seedv}
\scriptsize
\setlength{\tabcolsep}{3pt}
\renewcommand{\arraystretch}{1.12}
\begin{tabular*}{\textwidth}{@{\extracolsep{\fill}}lccccc@{}}
\toprule
\textbf{Backbone} & \textbf{$P$} & \textbf{Folded shape} & \textbf{BA} & \textbf{$\kappa$} & \textbf{F1} \\
\midrule
EfficientNet-B0 & 1 & $62\times200$ & 0.3823 \(\pm\) 0.0097 & 0.2258 \(\pm\) 0.0129 & 0.3825 \(\pm\) 0.0108 \\
 & 2 & $124\times100$ & \secondcell{0.3861\pm0.0060} & \secondcell{0.2346\pm0.0071} & \secondcell{0.3942\pm0.0058} \\
 & 4 & $248\times50$ & \bestcell{0.3993\pm0.0076} & \bestcell{0.2515\pm0.0089} & \bestcell{0.4069\pm0.0071} \\
\cmidrule(lr){1-6}
ConvNeXt-Tiny & 1 & $62\times200$ & 0.3804 \(\pm\) 0.0050 & 0.2304 \(\pm\) 0.0068 & 0.3901 \(\pm\) 0.0052 \\
 & 2 & $124\times100$ & \secondcell{0.3927\pm0.0072} & \secondcell{0.2450\pm0.0093} & \secondcell{0.4015\pm0.0071} \\
 & 4 & $248\times50$ & \bestcell{0.4061\pm0.0042} & \bestcell{0.2613\pm0.0054} & \bestcell{0.4155\pm0.0041} \\
\cmidrule(lr){1-6}
ViT-Small & 1 & $62\times200$ & \bestcell{0.3917\pm0.0036} & \bestcell{0.2424\pm0.0041} & \bestcell{0.3999\pm0.0031} \\
 & 2 & $124\times100$ & \secondcell{0.3876\pm0.0022} & \secondcell{0.2361\pm0.0028} & \secondcell{0.3943\pm0.0025} \\
 & 4 & $248\times50$ & 0.3845 \(\pm\) 0.0048 & 0.2346 \(\pm\) 0.0061 & 0.3935 \(\pm\) 0.0049 \\
\bottomrule
\end{tabular*}
\tablenote{The selection metric is $\kappa$. The $P=1$ row is the main-result run;
$P=2$ and $P=4$ are additional runs under the same protocol.}
\end{table*}

\begin{table*}[t]
\centering
\caption{PhysioNet-MI fold-factor ablation (BA / $\kappa$ / F1; mean $\pm$ SD).}
\label{tab:p-ablation-physionet}
\scriptsize
\setlength{\tabcolsep}{3pt}
\renewcommand{\arraystretch}{1.12}
\begin{tabular*}{\textwidth}{@{\extracolsep{\fill}}lccccc@{}}
\toprule
\textbf{Backbone} & \textbf{$P$} & \textbf{Folded shape} & \textbf{BA} & \textbf{$\kappa$} & \textbf{F1} \\
\midrule
EfficientNet-B0 & 1 & $64\times800$ & \bestcell{0.6528\pm0.0095} & \bestcell{0.5370\pm0.0126} & \bestcell{0.6518\pm0.0090} \\
 & 2 & $128\times400$ & \secondcell{0.6458\pm0.0040} & \secondcell{0.5278\pm0.0053} & \secondcell{0.6451\pm0.0043} \\
 & 4 & $256\times200$ & 0.6300 \(\pm\) 0.0093 & 0.5066 \(\pm\) 0.0124 & 0.6281 \(\pm\) 0.0095 \\
\cmidrule(lr){1-6}
ConvNeXt-Tiny & 1 & $64\times800$ & \bestcell{0.6545\pm0.0025} & \bestcell{0.5393\pm0.0033} & \bestcell{0.6551\pm0.0026} \\
 & 2 & $128\times400$ & \secondcell{0.6416\pm0.0078} & \secondcell{0.5221\pm0.0104} & \secondcell{0.6428\pm0.0082} \\
 & 4 & $256\times200$ & 0.6410 \(\pm\) 0.0135 & 0.5212 \(\pm\) 0.0180 & 0.6411 \(\pm\) 0.0132 \\
\cmidrule(lr){1-6}
ViT-Small & 1 & $64\times800$ & \bestcell{0.6357\pm0.0037} & \bestcell{0.5143\pm0.0050} & \bestcell{0.6369\pm0.0038} \\
 & 2 & $128\times400$ & \secondcell{0.6222\pm0.0053} & \secondcell{0.4962\pm0.0071} & \secondcell{0.6247\pm0.0055} \\
 & 4 & $256\times200$ & 0.6187 \(\pm\) 0.0106 & 0.4915 \(\pm\) 0.0141 & 0.6206 \(\pm\) 0.0109 \\
\bottomrule
\end{tabular*}
\tablenote{The selection metric is $\kappa$. The $P=1$ row is the main-result run;
$P=2$ and $P=4$ are additional runs under the same protocol.}
\end{table*}

The sweeps confirm that the preferred factor is task- and backbone-dependent.
For the three datasets with the full four-factor grid, the
geometry-rule default $P=4$ is the best selection metric in four of nine
backbone--dataset sweeps and ranks in the top two in six of nine; across all
three reported metrics it ranks in the top two in 20 of 27 backbone--metric
cells. On MentalArithmetic, EfficientNet-B0 peaks at $P=4$ whereas ViT-Small
peaks at $P=2$ and ConvNeXt-Tiny at $P=1$ on PR-AUC. On CHB-MIT, PR-AUC is
best at $P=2$ for EfficientNet-B0, at $P=4$ for ViT-Small, and at $P=1$ for
ConvNeXt-Tiny; EfficientNet-B0 reaches a higher BA at $P=8$ than at $P=4$,
while its final test PR-AUC (the validation selection metric) is lower at
$P=8$ (0.4081 versus 0.4297). On TUEV, $\kappa$ and F1 are best at
$P=8$ for ConvNeXt-Tiny and at $P=4$ for ViT-Small, while EfficientNet-B0
peaks at $P=4$, the geometry-rule default.

The expanded sweeps show the same dependence without a universal winner. On
ISRUC, the tested $P=8$ exceeds the default $P=12$ mean $\kappa$ for all
three backbones, and $P=4$ is also above $P=12$ in $\kappa$ for all three. On
SEED-V, $P=4$ improves BA, $\kappa$, and F1 over $P=1$ for
EfficientNet-B0 and ConvNeXt-Tiny, whereas ViT-Small is strongest at $P=1$.
On PhysioNet-MI, the default $P=1$ is highest on all three metrics for all
three backbones among the tested factors. These are descriptive comparisons
of validation-selected checkpoints evaluated once on test, not a test-selected
recommendation; choosing $P$ per task would require validation-only tuning.
The geometry rule therefore serves as a reproducible default, not an optimum.

\newpage
\section{Model-family comparison}
\label{app:model-families}

This appendix separates the representational interface from model scale. All
three vision backbones receive the same folded EEG tensor, whereas the EEG
foundation models use their native patching and positional mechanisms.
Parameter and compute counts are measured with the released model
specifications and an explicit FLOP counter on a shared $32\times1000$ input
($P=4$ for the vision encoders), excluding task heads; attention fast paths are
disabled for reproducible accounting. Table~\ref{tab:model-scale} summarizes
the compared model families. Folding itself adds no learned parameters or
arithmetic operations, but requires $O(CT)$ memory movement.

\begin{table*}[tbp]
\centering
\caption{Compared encoders, input representations, and computational scale.}
\label{tab:model-scale}
\scriptsize
\begin{tabularx}{\textwidth}{@{}l l X X l l l@{}}
\toprule
\textbf{Model} & \textbf{Family} & \textbf{Input representation} & \textbf{Pretraining source} & \textbf{Downstream use} & \textbf{Parameters} & \textbf{Compute} \\
\midrule
EEG-Vision--EfficientNet-B0 & CNN & Phase-interleaved folded raw EEG & ImageNet & Full fine-tuning & 4.01M & 0.247 GFLOPs \\
EEG-Vision--ConvNeXt-Tiny & CNN & Phase-interleaved folded raw EEG & DINOv3 & Full fine-tuning & 27.82M & 2.903 GFLOPs \\
EEG-Vision--ViT-Small & Transformer & Phase-interleaved folded raw EEG & DINOv3 & Full fine-tuning & 21.39M & 3.000 GFLOPs \\
CBraMod & EEG foundation model & Raw EEG patches with FFT magnitude & TUH EEG & Reference/matched full FT & 4.92M & 0.79 GFLOPs \\
REVE-Base & EEG foundation model & Raw waveform patches & 92 EEG datasets & Reference/matched full FT & 69.19M & 11.07 GFLOPs \\
\bottomrule
\end{tabularx}
\tablenote{Parameter and compute counts refer to the encoder at a shared $32\times1000$ input; the task-specific prediction head is excluded. FLOPs count one multiply--add as one operation. The three EEG-Vision models use the phase-interleaved folding interface described in Section~\ref{sec:method}. CBraMod and REVE-Base are included as EEG-foundation-model references in the two evaluation protocols described in Appendix~\ref{app:foundation-rerun}. The CBraMod paper reports approximately 4.0M parameters, whereas the released checkpoint contains 4.92M parameters.}
\end{table*}

\section{Training recipes and pretrained checkpoints}
\label{app:recipes}

Table~\ref{tab:recipes} lists the finalized training recipe for each
dataset--backbone pair. The three backbones use different learning rates,
heads, epoch budgets, EMA values, and augmentation policies. For each
backbone, we first use a shared hyperparameter configuration across datasets.
When a dataset does not converge reliably with this configuration, we adjust
selected optimization parameters, such as the learning rate, training
schedule, or EMA decay.

Augmentation codes are Bal for balanced sampling, Mir for channel mirroring,
Roll for temporal rolling, and Amp for amplitude scaling. A dash denotes that
the corresponding augmentation is disabled.

All runs use AdamW, label smoothing of 0.1, dropout of 0.1, bfloat16 mixed
precision, and validation-based checkpoint selection.

\begin{table*}[tbp]
\centering
\caption{Finalized dataset--backbone training recipes.}
\label{tab:recipes}
\scriptsize
\begin{tabularx}{\textwidth}{@{}l l l c l r c c c c l@{}}
\toprule
\textbf{Dataset} & \textbf{Backbone} & \textbf{Init.} & \textbf{$P$} & \textbf{Agg.} & \textbf{LR} & \textbf{Ep.} & \textbf{WD} & \textbf{BS} & \textbf{EMA} & \textbf{Aug.} \\
\midrule
CHB-MIT & EffNet-B0 & IN & 4 & GAP & $10^{-3}$ & 10 & $5\times10^{-4}$ & 32 & 0.995 & Bal \\
TUAB & EffNet-B0 & IN & 4 & GAP & $10^{-3}$ & 10 & $5\times10^{-4}$ & 32 & 0.995 & Mir,Roll,Amp \\
TUEV & EffNet-B0 & IN & 4 & GAP & $10^{-3}$ & 10 & $5\times10^{-4}$ & 32 & 0.995 & -- \\
ISRUC & EffNet-B0 & IN & 12 & GAP & $10^{-3}$ & 15 & $5\times10^{-4}$ & 16 & 0.995 & Mir,Roll \\
HMC & EffNet-B0 & IN & 16 & GAP & $10^{-3}$ & 30 & $5\times10^{-4}$ & 32 & 0.995 & -- \\
FACED & EffNet-B0 & IN & 2 & Flatten & $10^{-3}$ & 50 & $5\times10^{-4}$ & 32 & 0.995 & -- \\
SEED-V & EffNet-B0 & IN & 1 & GAP & $10^{-3}$ & 50 & $5\times10^{-4}$ & 32 & 0.995 & -- \\
PhysioNet-MI & EffNet-B0 & IN & 1 & GAP & $2\times10^{-3}$ & 30 & $5\times10^{-4}$ & 32 & 0.995 & -- \\
SHU-MI & EffNet-B0 & IN & 2 & GAP & $2\times10^{-3}$ & 10 & $5\times10^{-4}$ & 32 & 0.995 & -- \\
BCIC2020-3 & EffNet-B0 & IN & 1 & GAP & $10^{-3}$ & 30 & $5\times10^{-4}$ & 32 & 0.995 & Roll \\
Mumtaz2016 & EffNet-B0 & IN & 4 & GAP & $10^{-3}$ & 10 & $5\times10^{-4}$ & 32 & 0.995 & Amp \\
MentalArithmetic & EffNet-B0 & IN & 4 & GAP & $10^{-3}$ & 50 & $5\times10^{-4}$ & 64 & 0.995 & Mir,Roll \\
CHB-MIT & ConvNeXt-T & DINOv3 & 4 & GAP & $10^{-4}$ & 30 & $5\times10^{-4}$ & 32 & 0.999 & Bal \\
TUAB & ConvNeXt-T & DINOv3 & 4 & Flatten & $10^{-4}$ & 10 & $5\times10^{-4}$ & 32 & 0.995 & -- \\
TUEV & ConvNeXt-T & DINOv3 & 4 & GAP & $10^{-4}$ & 10 & $5\times10^{-4}$ & 32 & 0.995 & -- \\
ISRUC & ConvNeXt-T & DINOv3 & 12 & GAP & $10^{-4}$ & 15 & $5\times10^{-4}$ & 16 & 0.995 & Mir,Roll \\
HMC & ConvNeXt-T & DINOv3 & 16 & GAP & $10^{-4}$ & 30 & $5\times10^{-4}$ & 32 & 0.995 & -- \\
FACED & ConvNeXt-T & DINOv3 & 2 & Flatten & $10^{-4}$ & 50 & $5\times10^{-4}$ & 32 & 0.995 & -- \\
SEED-V & ConvNeXt-T & DINOv3 & 1 & Flatten & $10^{-4}$ & 50 & $5\times10^{-4}$ & 32 & 0.995 & -- \\
PhysioNet-MI & ConvNeXt-T & DINOv3 & 1 & Flatten & $10^{-4}$ & 30 & $5\times10^{-4}$ & 32 & 0.995 & -- \\
SHU-MI & ConvNeXt-T & DINOv3 & 2 & Flatten & $10^{-4}$ & 10 & $5\times10^{-4}$ & 32 & 0.995 & -- \\
BCIC2020-3 & ConvNeXt-T & DINOv3 & 1 & Flatten & $10^{-5}$ & 70 & $5\times10^{-4}$ & 32 & 0.995 & Roll \\
Mumtaz2016 & ConvNeXt-T & DINOv3 & 4 & GAP & $10^{-4}$ & 10 & $5\times10^{-4}$ & 32 & 0.995 & Amp \\
MentalArithmetic & ConvNeXt-T & DINOv3 & 4 & Flatten & $10^{-4}$ & 30 & $5\times10^{-4}$ & 64 & 0.999 & Mir,Roll \\
CHB-MIT & ViT-S & DINOv3 & 4 & CLS & $5\times10^{-4}$ & 30 & $10^{-2}$ & 32 & 0.995 & Bal \\
TUAB & ViT-S & DINOv3 & 4 & CLS & $5\times10^{-4}$ & 10 & $10^{-2}$ & 32 & 0.995 & Mir,Roll,Amp \\
TUEV & ViT-S & DINOv3 & 4 & CLS & $5\times10^{-4}$ & 10 & $10^{-2}$ & 32 & 0.995 & -- \\
ISRUC & ViT-S & DINOv3 & 12 & CLS & $5\times10^{-4}$ & 15 & $10^{-2}$ & 16 & 0.995 & Mir,Roll \\
HMC & ViT-S & DINOv3 & 16 & CLS & $5\times10^{-4}$ & 30 & $10^{-2}$ & 32 & 0.995 & -- \\
FACED & ViT-S & DINOv3 & 2 & Flatten & $5\times10^{-4}$ & 50 & $10^{-2}$ & 32 & 0.995 & -- \\
SEED-V & ViT-S & DINOv3 & 1 & Flatten & $10^{-4}$ & 50 & $10^{-2}$ & 32 & 0.995 & -- \\
PhysioNet-MI & ViT-S & DINOv3 & 1 & CLS & $5\times10^{-4}$ & 30 & $10^{-2}$ & 32 & 0.995 & -- \\
SHU-MI & ViT-S & DINOv3 & 2 & CLS & $5\times10^{-4}$ & 10 & $10^{-2}$ & 32 & 0.995 & -- \\
BCIC2020-3 & ViT-S & DINOv3 & 1 & Flatten & $10^{-4}$ & 30 & $10^{-2}$ & 32 & 0.995 & Roll \\
Mumtaz2016 & ViT-S & DINOv3 & 4 & CLS & $5\times10^{-4}$ & 10 & $10^{-2}$ & 32 & 0.995 & Amp \\
MentalArithmetic & ViT-S & DINOv3 & 4 & CLS & $5\times10^{-4}$ & 50 & $10^{-2}$ & 64 & 0.999 & Mir,Roll \\
\bottomrule
\end{tabularx}
\tablenote{IN denotes ImageNet initialization and DINOv3 denotes the DINOv3 LVD-1689M checkpoint. Agg. is the fixed global-average-pooling (GAP), flatten, or CLS-token aggregation used by the vision head. Bal uses the configured negative-sampling ratio (10 where enabled); Mir uses probability 0.5; Roll uses probability 1.0 with maximum fraction 0.5, except ISRUC and MentalArithmetic (probability 0.5, maximum fraction 0.25); Amp uses probability 1.0 with log-uniform scale $[0.5,2.0]$. The table lists only active augmentation types.}
\end{table*}

\subsection{timm input-channel adaptation}
\label{app:timm-input-adaptation}

All vision backbones are instantiated through the timm compatibility layer with
\texttt{timm.create\_model(backbone\_name, pretrained=..., in\_chans=1)}.
The folded EEG tensor is therefore passed as a single-channel input. For
backbones whose pretrained visual stem expects three channels, timm adapts the
first convolution or patch-embedding projection by summing the pretrained RGB
filters into one input channel. Random-initialization controls use the same
single-channel model construction with \texttt{pretrained=False}.

\newpage
\subsection{Readout aggregation}
\label{app:readout}

The ``Agg.'' column specifies how the backbone features are converted into the
task prediction. GAP denotes global average pooling, Flatten denotes spatial
flattening followed by a fully connected head, and CLS denotes the class token
used by ViT-Small. The selected aggregation is fixed before evaluation.
We use the Flatten readout for datasets where the default readout does not
converge reliably. This choice follows the corresponding downstream readout
designs in CBraMod and REVE~\citep{wang2025cbramod,elouahidi2025reve}; the
REVE study also reports more reliable convergence with flatten-based readouts
for the relevant input geometries~\citep{elouahidi2025reve}.

\subsection{Pretrained checkpoints}
\label{app:checkpoints}

EfficientNet-B0 uses the ImageNet-1k checkpoint
\texttt{efficientnet\_b0}. ConvNeXt-Tiny and ViT-Small use
\texttt{convnext\_tiny.dinov3\_lvd1689m} and
\texttt{vit\_small\_patch16\_dinov3.lvd1689m}, respectively. These checkpoints
are the public DINOv3 LVD-1689M weights distributed through timm's Hugging Face
integration~\citep{simeoni2025dinov3}.

\section{Data and reproducibility statement}
\label{app:data}

\paragraph{Data ethics and consent.}
All experiments use previously released public EEG datasets. We collected no
new human-subject data and accessed no personally identifiable information;
ethical approval and consent procedures therefore follow the original dataset
providers' published documentation and terms of use.

\paragraph{Reproducibility.}
An anonymized code package, \texttt{code\_zip}, is included with the
supplementary material. It contains the model implementation, preprocessing
scripts, training configurations, and evaluation code. Upon
acceptance, we will release the code publicly together with the corresponding
reproduction materials. The experiments use
TUAB v3.0.1 and TUEV v2.0.1. The CHB-MIT manifest follows the subject split
of the \cbramod{} benchmark protocol~\citep{wang2025cbramod}; the remaining
manifests follow the fixed subject- or trial-level partitions of the \cbramod{}
and \reve{} benchmark protocols~\citep{wang2025cbramod,elouahidi2025reve},
with HMC using the \reve{} partition~\citep{elouahidi2025reve,alvarez2022hmc}.

\end{document}